\documentclass[11pt]{article}

\usepackage[T1]{fontenc}
\usepackage{lmodern}
\usepackage[utf8]{inputenc}
\usepackage{amsmath,amssymb,amsthm}
\usepackage{mathtools}
\usepackage{bm}
\usepackage{booktabs}
\usepackage{tabularx}
\usepackage{multirow}
\usepackage{graphicx}
\usepackage{xcolor}
\usepackage{tcolorbox}
\usepackage{tikz}
\usetikzlibrary{arrows.meta,positioning,calc}
\usepackage{enumitem}
\usepackage{natbib}
\usepackage{geometry}
\usepackage{array}
\usepackage{hyperref}
\usepackage{orcidlink}

\newtheorem{theorem}{Theorem}[section]
\newtheorem{proposition}[theorem]{Proposition}
\newtheorem{corollary}[theorem]{Corollary}
\newtheorem{lemma}[theorem]{Lemma}
\theoremstyle{definition}
\newtheorem{definition}[theorem]{Definition}
\newtheorem{assumption}[theorem]{Assumption}
\newtheorem{hypothesis}{Hypothesis}

\theoremstyle{remark}
\newtheorem{remark}[theorem]{Remark}
\newtheorem{example}[theorem]{Example}

\newcommand{\gm}{\mathcal{G}_{\mathcal{M}}}
\newcommand{\Th}{\Theta}
\newcommand{\Da}{\mathcal{D}}
\newcommand{\Ac}{\mathcal{A}}
\newcommand{\In}{\mathcal{I}}
\newcommand{\St}{\mathcal{S}}
\newcommand{\X}{\mathcal{X}}
\newcommand{\Y}{\mathcal{Y}}
\newcommand{\R}{\mathbb{R}}
\newcommand{\Hil}{\mathcal{H}}
\newcommand{\cvec}{\mathbf{c}}
\newcommand{\norm}[1]{\left\|#1\right\|}
\newcommand{\ip}[2]{\left\langle #1,#2\right\rangle}
\newcommand{\KL}{\mathrm{KL}}
\newcommand{\E}{\mathbb{E}}
\newcommand{\Var}{\mathrm{Var}}
\newcommand{\lmin}{\lambda_{\min}}
\newcommand{\pos}[1]{\left(#1\right)_{+}}
\newcommand{\scopeline}[2]{\par\smallskip\noindent{\small\textit{Holds under:} #1\par\noindent\textit{Fails when:} #2\par}\smallskip}
\DeclareMathOperator*{\argmax}{arg\,max}
\DeclareMathOperator{\rng}{range}
\DeclareMathOperator{\nul}{null}

\tcbuselibrary{skins,breakable}
\tcbset{
  thesisbox/.style={
    enhanced,colback=blue!4,colframe=blue!45!black,
    fonttitle=\bfseries,title=#1,breakable
  },
  predbox/.style={
    enhanced,colback=green!4,colframe=green!40!black,
    fonttitle=\bfseries\small,title=#1,breakable,left=4pt,right=4pt
  },
  conjbox/.style={
    enhanced,colback=orange!5,colframe=orange!55!black,
    fonttitle=\bfseries\small,title=#1,breakable,left=4pt,right=4pt
  },
  defnbox/.style={
    enhanced,colback=gray!5,colframe=gray!50!black,
    fonttitle=\bfseries\small,title=#1,breakable,left=4pt,right=4pt
  }
}

\hypersetup{colorlinks=true,linkcolor=blue!60!black,
  citecolor=green!40!black,urlcolor=teal,  pdftitle={A Coupled-Graph Theory of Foundation-Model Post-Training: Composition, Self-Training, and Inference},
  pdfauthor={Tahir Qasim Syed and Behraj Khan},
  pdfkeywords={post-training, foundation models, training order, recursive self-improvement, self-training, reinforcement learning with verifiable rewards, KL regularisation, catastrophic forgetting, looped transformers, test-time compute, coupled graph}}

\usepackage{needspace}
\begin{document}

\title{\textbf{A Coupled-Graph Theory of\\
Foundation-Model Post-Training:\\
Composition, Self-Training, and Inference}}

\author{%
Tahir Qasim Syed\,\orcidlink{0000-0003-0638-9689}\textsuperscript{1}
\qquad Behraj Khan\,\orcidlink{0000-0003-0985-9543}\textsuperscript{2}\\[6pt]
\small\textsuperscript{1}Department of Computer Science, Institute of Business Administration (IBA), Karachi, Pakistan\\
\small\textsuperscript{2}St.\ John's University, New York, USA\\[4pt]
\small\texttt{tahirqsyed@gmail.com}}

\date{}
\maketitle
\thispagestyle{empty}

\begin{abstract}
The order of two fine-tuning stages can change a model's predictions.
When a model generates its own training data, each update also changes
the distribution that drives the next one. We represent these dependencies
in a graph whose interventions read and write four components of a deployed
system: parameters, data, activation interventions, and inference configuration.
We use this representation to analyse composition, self-training, and inference.
For two short training stages, a Lie bracket determines the leading change in
logits under order reversal. In the linearised squared-loss regime with a
common interpolating solution, we derive the order gap at every training
horizon and express forgetting through the cross-task tangent kernel.
Under exact imitation, repeated filtering reweights the base distribution
by successive powers of the acceptance probability. We bound how much
a rare output can gain in probability and distinguish this from preservation
of support. For a local quadratic model with zero within-round curvature,
we derive a spectral threshold for stability under a fixed KL anchor.
The threshold is invariant to a full-row-rank inner computation when
the state-space Fisher information and feedback Jacobian are held fixed.
For inference, we derive a selective retrieval rule, an information bound
on closed-book search, and a break-even deployment volume for trading
training cost against per-query compute. We classify twenty-two interventions
and propose twelve testable predictions. Numerical checks illustrate selected
identities. Empirical tests on foundation models are left to future work.
\end{abstract}

\section{Introduction}
\label{sec:intro}

When Shakespeare's plays migrate from stage to screen, from the Globe's bare thrust stage to the intimacy of a television close-up, something happens that cannot be captured by saying that a version of the
text has been produced.
The medium is not a passive relay.
It reshapes what the performance is: who speaks when, what the audience
attends to, which silences land as meaningful, which gestures read as
excess~\citep{wyver2014trimmings,calbi2013spectral}.
Recording the stage production gave results that were technically
faithful and aesthetically inert.
The successful television adaptations treated the staging itself as
material; \citet{wyver2014trimmings} calls them \emph{doubled
adaptations}, screen adaptations of a staging that was already an
adaptation of the text.
Adaptation theorists argue that the identity of a work is not given in
advance and then instantiated in different media, but is constituted by the systems through which it
passes~\citep{iyengar2023adaptation}.
An adaptation is repetition with variation, judged by how it works in its
new context and not by fidelity to its
source~\citep{hutcheon2006adaptation,sanders2006adaptation}.

We open with this observation as a structural analogy whose precision
the paper makes good on.
The same constitutive relationship holds between a pre-trained
foundation model and the interventions that determine its deployed
behaviour.
The checkpoint $\theta_0$ is not a fixed substrate on which post-training
acts like a coat of paint.
It is a starting point, and the path that post-training traces from it
depends on three things.
They are the order in which interventions are applied
(Section~\ref{sec:projection}), the loops through which the model trains on data it helped produce
(Sections~\ref{sec:data}--\ref{sec:dynamics}), and what computation at inference adds to what the weights contain
(Sections~\ref{sec:augmentation}--\ref{sec:compute}).
Change the order and the result is a different model, and not only a better or worse one: Olivier's and Branagh's
films of \emph{Hamlet} are two works that share a text rather than two
copies of one work.

Everything that happens after pre-training (supervised and
instruction fine-tuning~\citep{ouyang2022training}, preference
optimisation~\citep{rafailov2023direct}, parameter-efficient
adaptation~\citep{hu2022lora}, training on model-generated
data~\citep{zelikman2022star,yuan2023scaling}, reinforcement learning
against verifiers~\citep{guo2025deepseek}, activation
steering~\citep{turner2023activation,zou2023repeng},
retrieval~\citep{lewis2020retrieval}, and inference-time
search~\citep{snell2024scaling}) constitutes a \emph{post-training
continuum} whose function is to \emph{rearrange} capability for the
context of deployment.
The interventions surveyed in this paper are the compositional moves
available to that rearrangement.
The question we ask is whether making the \emph{structure of those moves}
explicit adds precision that the current vocabulary, for all its
practical value, leaves unused.

\paragraph{The pipeline account and its natural limits.}
The pipeline model of post-training (pre-train, fine-tune with
supervised objectives, align with reinforcement learning from human
feedback, deploy) was the correct description when those were the only
moves available.
It remains so for the restricted problem to which it was fitted.
It is also how the subject is taught.
Current graduate courses present post-training as an ordered list of
training stages after pre-training: instruction or supervised
fine-tuning, then optimisation for human preferences, and, since 2025,
reinforcement learning with verifiable rewards
\citep{stanfordcs336,stanfordcs224r,princetoncos484,cmu07280}.

The continuum has grown, and the pipeline model has been asked to carry
conceptual weight it was not designed for.
Low-rank adaptation, prefix and prompt tuning, direct preference
optimisation, Kahneman--Tversky optimisation, SimPO, self-play
fine-tuning, rejection-sampling fine-tuning, bootstrapped
self-improvement, constitutional AI, retrieval-augmented generation,
chain-of-thought orchestration, process reward models, representation
engineering, and inference-time scaling joined the repertoire first.
Since 2025 it has gained reinforcement learning with verifiable rewards,
the distillation of reasoning traces, reinforcement learning at test
time, and models that write their own fine-tuning data
\citep{guo2025deepseek,zuo2025ttrl,zweiger2025seal}.
Each entry raises compositional questions.
Where does it stand relative to the others?
Does its position in the order matter, and why?
Does it couple back to interventions that nominally precede it?
Does it change components that the pipeline treats as fixed?

A sequential vocabulary can represent a fixed ordering of stages; it
cannot easily represent why the ordering matters, and it cannot represent
cycles.
This follows from the structure of a sequence and cannot be repaired within it.
Three questions in particular have no formal home in it.

\begin{enumerate}[leftmargin=*,itemsep=2pt]
  \item \textbf{Composition.} What does a single intervention do to the
        model, and if two are applied, how much does their order change
        the deployed behaviour, and which order is better? The pipeline
        prescribes an order; it does not quantify the cost of departing from it.
  \item \textbf{Self-training.} Rejection sampling, STaR, self-play,
        constitutional AI, iterated RLHF, and reinforcement learning
        against a verifier train on data that the current model helped
        produce. The objective is then a fixed-point problem, which an
        acyclic description cannot contain, and whether the loop
        converges, drifts, or diverges is a property of the loop, not of
        any single stage.
  \item \textbf{Inference.} Retrieval, search, and verifier-guided
        reasoning spend compute on every query rather than once, and leave
        the weights unchanged. The pipeline places them after training; it
        does not say what they can add that the weights and the store do
        not already contain, or when their cost should be moved into the
        weights.
\end{enumerate}

These are structural rather than empirical gaps.
A description that leaves the topology of the training system implicit
cannot say which failure modes that topology produces.
It therefore cannot guide the design of pipelines, the diagnosis of capability gaps, or the
choice of an order before it is tried.

\paragraph{A more efficient arrangement for the same methods.}
The goal is not to discard the pipeline vocabulary.
It is to propose a complementary arrangement that organises the same
interventions more precisely and with greater predictive reach.
We describe a deployed system by a state with four components (parameters~$\Th$, data~$\Da$, activation interventions~$\Ac$, inference configuration~$\In$) and each intervention by a map that reads some
components and writes others (Section~\ref{sec:graph}).
The dependency graph of these maps is the \emph{coupled operator graph}
$\gm$.
Composition of maps answers the order question.
Cycles in $\gm$ are the self-training loops, and the Jacobian of a loop
map decides their stability.
Maps that write only $\In$ are the inference-side
interventions, bounded by what the weights and the store contain.
A pipeline is one path through $\gm$.

The framework's first value is organisational.
When a practitioner asks ``should I train the adapter before or after the
prefix?'', ``does it matter whether preference optimisation is anchored to
the base model or to the last checkpoint?'', ``why did self-training
improve one benchmark and damage another?'', or ``when is retrieval worth
its cost, and when should search be distilled into the weights?'', the
pipeline's answer is to try it and see.
The coupled graph's answers are a Lie bracket of two training vector
fields, an identity for the effective penalty, a likelihood-ratio
condition on the verifier, and a threshold rule with a break-even
deployment volume.
These are answers of the kind that support design before experiment.

\paragraph{Timeliness.}
The structure this paper formalises has been approached during 2025--26
from several directions at once, each reaching one part of it.
The Lie bracket has been proposed and tested as a predictor of training
order~\citep{rukhovich2025commute,sweeney2026geometry}, read out through
the logits~\citep{sweeney2026commutator}, set against the noise of
recipe comparisons~\citep{chen2026freerecipe}, and extended to certified
regret for orderings of many updates~\citep{kelbel2026regret}.
Iterated alignment and self-rewarding have been analysed as dynamical
systems in policy space~\citep{chen2026sampling,fu2026selfrewarding}, and
recursive self-training as a degenerating
one~\citep{zenil2026limits}.
Post-training has been argued to be structured intervention rather than a
sequence of stages~\citep{zhao2026unified}.
Recursive self-improvement acquired surveys, roadmaps, and formal
frameworks between July and November
2026~\citep{chen2026rsi,ren2026selfimprovements,tang2026gai,pu2026trustworthy,liu2026roadmap},
and looped models four surveys between October and December
2026~\citep{azizi2026looped,le2026looped,lu2026loopedsurvey,shi2026looped}.
Each of these works covers one loop (self-training, verification, or looped depth) or one quantity (order, forgetting, or sharpening), as Table~\ref{tab:positioning} shows.
None of the works in the table contains the combination this paper
supplies: one read/write state model over parameters, data, activations,
and inference in which (a)~the boundary of the projection description is
exact (Propositions~\ref{prop:kernelproj}, \ref{prop:iproj},
and~\ref{prop:movingtarget}); (b)~in the kernel regime, the order gap has
a closed form at every horizon (Proposition~\ref{prop:horizon});
(c)~the threshold of an anchored loop is invariant to inner computation
under a KL anchor and not under a parameter-space anchor
(Proposition~\ref{prop:innerloop}); and (d)~one information ceiling
covers retrieval, search, looped depth, and closed-book self-improvement
(Proposition~\ref{prop:ceiling}, Remark~\ref{rem:closedbook}).
The vocabulary for self-improving and looped systems is being fixed now,
largely by taxonomies.
We adopt that vocabulary wherever it is precise enough, and
Section~\ref{sec:graph:terms} maps our formal terms onto it.
A state model in which these loops are the same kind of object, with
proofs of what each can and cannot add, is most useful before that terminology is fixed.
The concurrent results above show that its
separate pieces are being found independently.

\begin{table*}[tp]
\centering
\caption{Positioning against the closest prior and concurrent work.}
\label{tab:positioning}
\scriptsize
\setlength{\tabcolsep}{4pt}
\renewcommand{\arraystretch}{1.15}
\begin{tabularx}{\textwidth}{>{\raggedright\arraybackslash}p{3.3cm}>{\raggedright\arraybackslash}X>{\raggedright\arraybackslash}X}
\toprule
\textbf{Work} & \textbf{What it establishes} & \textbf{Relation to this paper}\\
\midrule
\citet{zhao2026unified} & post-training as structured intervention on behaviour, organised by trajectory provenance and by functional roles & same thesis, stated conceptually; we supply the state model and proofs, and their roles map onto information-adding edges (Remark~\ref{rem:closedbook}), tilts (Lemma~\ref{lem:tilt}, Corollary~\ref{cor:amplification}), and anchoring and distillation (Theorem~\ref{thm:kl}, row~18) \\
\citet{kolbeinsson2025composable} & order sensitivity measured for editing, compression, and unlearning & the bracket is a mechanism for the training interventions among them; compression lies outside it \\
\citet{rukhovich2025commute}; \citet{sweeney2026geometry} & the Lie-bracket criterion for training order, tested across domain adaptation, instruction tuning, and DPO & attributed (Section~\ref{sec:projection:noncommute}); we add the preconditioner for adapters, the logit-space form, and the closed form at every horizon (Proposition~\ref{prop:horizon}) \\
\citet{sweeney2026commutator}; \citet{chen2026freerecipe}; \citet{kelbel2026regret} & the order effect read out through the logits and localised to few tokens; recipe comparisons limited by their own noise, with order accuracy decaying with training budget; certified regret for orderings of many updates, reducing to the bracket at leading order & concurrent work on the same quantity; the decay with budget is the horizon dependence that Proposition~\ref{prop:horizon} gives in closed form in the kernel regime, and the regime boundary that the protocol of P2 asks for \\
\citet{evron2022catastrophic} & sequential linear regression as alternating projections, with exact forgetting & attributed; we add the identification with tangent features of post-training data and the adapter case (Proposition~\ref{prop:horizon}(iv), Corollary~\ref{cor:alternate}) \\
\citet{huang2025sharpening}; \citet{ferbach2024curated} & self-improvement as sharpening; curated retraining as implicit preference optimisation & attributed; we add the exact iterate $\pi_t\propto\pi_0w^t$, the entropy counterexample, the amplification bound, and the condition for filtering to be a retraction (Proposition~\ref{prop:movingtarget}(iii)) \\
\citet{song2025mind}; \citet{jain2026cliff} & a generation--verification gap governs self-improvement; self-selection lags generation & Corollary~\ref{cor:verifier} is the per-prompt likelihood-ratio form; prediction P7 \\
\citet{chen2026sampling}; \citet{fu2026selfrewarding} & in policy space, anchoring stabilises iterative alignment; self-rewarding contracts & Theorem~\ref{thm:kl} gives the parameter-space threshold with a Fisher anchor; Proposition~\ref{prop:innerloop} its invariance to inner computation \\
\citet{zenil2026limits} & recursive self-training degenerates when exogenous signal vanishes & a different regime (finite samples, vanishing grounding), reconciled in Remark~\ref{rem:collapse}; Proposition~\ref{prop:ceiling} bounds closed-book loops \\
\citet{ding2026collective} & collapse of label-free RLVR as a collective instability of prompts sharing parameters & outside our per-prompt results; named as the coupling a multi-prompt Theorem~\ref{thm:kl} must contain (Section~\ref{sec:limitations}) \\
\citet{schaul2024boundless}; \citet{chen2026rsi} & conditions for closed-system self-improvement; a verification hierarchy; bounded versus open-ended improvement & formal counterparts in Corollaries~\ref{cor:verifier} and~\ref{cor:amplification} and Proposition~\ref{prop:movingtarget} \\
\citet{ren2026selfimprovements}; \citet{tang2026gai}; \citet{pu2026trustworthy}; \citet{liu2026roadmap} & self-improvement as an update operator, an evaluation--improvement cycle, or a staged process; taxonomies and roadmaps & their object is the improvement loop; here it is one component of three, in a state model that also covers composition and inference \\
\citet{lu2026verification}; \citet{scrivens2026information} & limits of verification and of safety gates for self-improving systems & complementary: they bound what acceptance can certify; Corollary~\ref{cor:verifier} states what acceptance does to the policy \\
\citet{labovich2026stability}; \citet{movahedi2026fixed} & fixed-point stability of looped architectures & timescale~(1) of Remark~\ref{rem:timescales}; Proposition~\ref{prop:innerloop} connects it to the self-training loop \\
Surveys of looped models~\citep{azizi2026looped,le2026looped,lu2026loopedsurvey,shi2026looped,zhu2025latent} & organise the looped and latent-reasoning literature & placed at timescale~(1), under Proposition~\ref{prop:ceiling}, and as row~21 \\
\bottomrule
\end{tabularx}
\end{table*}

\paragraph{Scope and intent.}
This is a position-plus-method paper: an argument that the pipeline
vocabulary leaves the structure of post-training underspecified, and a
formal proposal that adds to that vocabulary rather than replacing it.
The primary contribution is structural: a read/write state model in
which post-training is a dynamical system with three components: composition, self-training, and inference.
In it, recursive self-improvement and looped computation are instances
rather than exceptions.
The secondary contribution is taxonomic: twenty-two interventions placed
in that model and read against their literature.
Empirical validation is deliberately deferred.
Every claim is labelled with a status, and every prediction has a falsifier and a protocol (Section~\ref{sec:predictions}).
A companion study would begin with P5 and P12, which test the two
quantities most specific to this paper.
The first is feasible on an adapter subspace (Remark~\ref{rem:estimate}),
the second from the empirical tangent kernel of a small model
(Proposition~\ref{prop:horizon}).

\paragraph{What this paper does not claim.}
It does not claim the bracket criterion for training order, which is
due to \citet{rukhovich2025commute} and \citet{sweeney2026geometry}, nor
the sharpening view of self-improvement~\citep{huang2025sharpening}.
It does not claim that recursive self-improvement is impossible or
bounded in general.
The information ceiling (Proposition~\ref{prop:ceiling}) applies to
closed-book loops only, and the degeneration result of
\citet{zenil2026limits} concerns a finite-sample regime that the present
results do not cover (Remark~\ref{rem:collapse}).
It does not offer a taxonomy of self-improving systems to compete with
those of \citet{ren2026selfimprovements}, \citet{tang2026gai},
\citet{pu2026trustworthy}, and \citet{liu2026roadmap}; its taxonomy
serves the state model.
It does not bound what a verifier or a safety gate can certify, which is
the question of \citet{lu2026verification} and
\citet{scrivens2026information}; it states what acceptance does to the
policy.
Its stability results are local and in parameter space, whereas
\citet{chen2026sampling} and \citet{fu2026selfrewarding} analyse the
dynamics in policy space, and none of its results covers agentic or
multi-agent systems.
The empirical evidence discussed below comes from published work.
The accompanying numerical checks concern finite-dimensional identities.

\paragraph{Claim status.}
A framework paper invites over-reading, so each claim is assigned one of four
labels.
A \emph{Proposition} or \emph{Theorem} is proved under stated
assumptions (proofs in Appendix~\ref{app:proofs}).
A \emph{Prediction} (P1--P12) is derived from a result and has a stated
falsifier.
A \emph{Hypothesis} (H1) is an empirical regularity we adopt but do not
derive.
A \emph{Conjecture} (C1--C3) is neither derived nor yet testable in
quantitative form.
We report no new training runs on foundation models.
Where a result has a precedent in the literature we say so, at the
result and collectively in Table~\ref{tab:positioning}.
Several of the propositions are elementary, and their value lies in being stated in one common framework.
Appendix~\ref{app:claims} lists every formal result with its regime and
its closest precedent.

\paragraph{Contributions.}
They are grouped by the framework and its three components.

\needspace{5\baselineskip}\noindent\textit{Framework.}\nopagebreak
\begin{enumerate}[leftmargin=*,itemsep=2pt,label=\arabic*.]
  \item A state-space definition of the coupled operator graph, its
        edges, four feedback cycles, and two self-loops
        (Section~\ref{sec:graph}).
  \item A taxonomy that places twenty-two interventions (sixteen established, six introduced since 2025) by what they read,
        what they write, and whether their data is endogenous, and that
        partitions them by component (Section~\ref{sec:continuum},
        Appendix~\ref{app:defns}).
\end{enumerate}
\needspace{5\baselineskip}\noindent\textit{Composition.}\nopagebreak
\begin{enumerate}[leftmargin=*,itemsep=2pt,label=\arabic*.,resume]
  \item An exact account of where post-training is a projection: an
        orthogonal projection in the tangent-kernel geometry for
        converged training in the kernel regime, including first-order
        LoRA (Proposition~\ref{prop:kernelproj}), and an information
        projection of the reference for KL-anchored objectives
        (Lemma~\ref{lem:tilt}, Proposition~\ref{prop:iproj}), with
        trust-region erosion under re-anchoring
        (Corollary~\ref{cor:erosion}) and bounded amplification of rare
        outputs (Corollary~\ref{cor:amplification}).
  \item An order-gap result: the leading-order difference between two
        orders of composition is a Lie bracket, with a computable
        criterion for the preferred order
        (Proposition~\ref{prop:noncommute}, Corollary~\ref{cor:order});
        the criterion has precedents, which we attribute. In the kernel
        regime the gap has a closed form at every horizon, whose limits
        are the bracket and the commutator of two projections, with an
        exact forgetting formula and convergence of alternation to joint
        training (Proposition~\ref{prop:horizon},
        Corollary~\ref{cor:alternate}).
\end{enumerate}
\needspace{5\baselineskip}\noindent\textit{Self-training.}\nopagebreak
\begin{enumerate}[leftmargin=*,itemsep=2pt,label=\arabic*.,resume]
  \item Iterated rejection sampling and reinforcement learning against a
        verifier as exponential tilts (Proposition~\ref{prop:filter}),
        with a verifier likelihood-ratio threshold
        (Corollary~\ref{cor:verifier}), and a characterisation of when an
        intervention stops being a retraction
        (Proposition~\ref{prop:movingtarget},
        Table~\ref{tab:projection}).
  \item A separation of two failure modes that are often conflated:
        open-loop proxy error (Proposition~\ref{prop:proxy}) and
        closed-loop instability (Theorem~\ref{thm:kl}).
The KL-anchored threshold is unchanged by inner, looped computation,
while the threshold under a parameter-space anchor is not
(Proposition~\ref{prop:innerloop}).
\end{enumerate}
\needspace{5\baselineskip}\noindent\textit{Inference.}\nopagebreak
\begin{enumerate}[leftmargin=*,itemsep=2pt,label=\arabic*.,resume]
  \item A decision-theoretic rule for selective retrieval
        (Proposition~\ref{prop:voi}) and an information ceiling for
        closed-book inference-time compute
        (Proposition~\ref{prop:ceiling}).
  \item A compute-interaction vector with explicit units and an
        amortisation identity (Section~\ref{sec:compute}).
\end{enumerate}
\needspace{5\baselineskip}\noindent\textit{Consequences.}\nopagebreak
\begin{enumerate}[leftmargin=*,itemsep=2pt,label=\arabic*.,resume]
  \item Twelve predictions with falsifiers, three conjectures
        (Section~\ref{sec:predictions}), a review of the literature on each
        intervention through the graph (Section~\ref{sec:taxonomy}), and seven
        open problems (Section~\ref{sec:agenda}, Appendix~\ref{app:oq}).
\end{enumerate}

\paragraph{Paper organisation.}
Section~\ref{sec:capability_shift} gives background.
Section~\ref{sec:precision} identifies three structural properties the
pipeline idiom leaves underspecified, one for each component, and
Section~\ref{sec:thesis} states the coupled-graph thesis.
Sections~\ref{sec:graph}--\ref{sec:continuum} define the coupled graph
and place twenty-two interventions in it.
The three components follow: composition (Section~\ref{sec:projection}),
self-training (Sections~\ref{sec:data}--\ref{sec:dynamics}), and inference
(Sections~\ref{sec:augmentation}--\ref{sec:compute}).
Sections~\ref{sec:predictions}--\ref{sec:scaling} derive consequences and
read the literature through them.
Sections~\ref{sec:related}--\ref{sec:conclusion} situate, delimit, and
conclude.
Appendices give proofs (\ref{app:proofs}), extended open problems
(\ref{app:oq}), intervention definitions (\ref{app:defns}), and a
glossary (\ref{app:glossary}).

\section{Background: Adaptation Has Left the Training Loop}
\label{sec:capability_shift}

Classical machine learning located adaptation in training.
A model acquired statistical regularities by optimising its parameters,
and inference expressed what the parameters encoded.
Transfer learning and fine-tuning of pre-trained language
representations~\citep{howard2018ulmfit,peters2018deep,radford2018improving,devlin2019bert,raffel2020t5}
extended this picture without changing it: training remained the place
where the system changed.

Foundation models, Transformers~\citep{vaswani2017attention}
pre-trained at
scale~\citep{radford2019language,brown2020language,openai2023gpt4,dubey2024llama3,team2024gemma2,liu2024deepseekv3}, have moved adaptation outward.
In-context learning was the first sign: behaviour changes with the prompt and not the weights.
What the demonstrations contribute is
largely their format, input distribution, and label space rather than
the correctness of their labels~\citep{min2022rethinking}.
Instruction tuning and preference optimisation determine how pre-trained
capability is expressed~\citep{ouyang2022training,rafailov2023direct}.
Retrieval changes the information available at inference.
Reasoning-time computation spends additional effort on hard inputs.
Test-time adaptation modifies behaviour in response to the deployment
distribution~\citep{wang2021tent}.
We distinguish four levels by where adaptation occurs:
\begin{equation}
  \underbrace{\text{acquisition}}_{\text{pre-training}}
  \;\longrightarrow\;
  \underbrace{\text{specification}}_{\text{fine-tuning, preferences}}
  \;\longrightarrow\;
  \underbrace{\text{orchestration}}_{\text{retrieval, tools, search}}
  \;\longrightarrow\;
  \underbrace{\text{adaptation}}_{\text{deployment feedback}}.
  \label{eq:lifecycle}
\end{equation}
The levels in~\eqref{eq:lifecycle} are not stages executed once in
order.
Deployment feedback produces training data; search outputs are distilled
into weights; retrieval stores are rebuilt from logs.
The object to be explained is therefore the behaviour that results from
several adaptive mechanisms acting on one another, and the state-space model of Section~\ref{sec:graph} is built to represent it.

\paragraph{Scaling regimes.}
Three empirical regularities constrain the continuum and are used in
Section~\ref{sec:compute}.
Pre-training loss follows a joint law in parameters $N$ and tokens $D$;
we use the additive form fitted by \citet{hoffmann2022training},
\begin{equation}
  L(N,D) \;=\; E + \frac{A}{N^{\alpha}} + \frac{B}{D^{\beta}},
  \label{eq:pl}
\end{equation}
which refines the earlier analysis of \citet{kaplan2020scaling}.
Two refinements bear on post-training.
Returns to repeated data decay
after a few epochs~\citep{muennighoff2023scaling}, and the benefit of
pre-training for a downstream task can be measured as effective data
transferred, which itself follows a power law~\citep{hernandez2021transfer}.
Fine-tuning returns saturate quickly in data volume:
\citet{yuan2023scaling} report a log-linear relation between supervised
data amount and accuracy, with smaller gains for better pre-trained
models, and \citet{zhou2023lima} obtain strong instruction following from
1{,}000 curated examples.
Inference-time compute substitutes for pre-training only in part.
\citet{snell2024scaling} find that test-time search lets a small model
outperform one roughly fourteen times larger on problems where the small
model already has non-trivial success.
On harder problems, and as the ratio of inference to pre-training tokens grows, additional
pre-training is preferable.
A single scalar for ``the fraction of compute spent after pre-training''
cannot hold three regimes with different functional forms and different
units; Section~\ref{sec:compute} replaces it with a vector.

\paragraph{Reference treatments.}
For the objects this paper builds on we rely on surveys and course
material and do not re-derive them.
Foundation models as a class are surveyed by
\citet{bommasani2021opportunities}.
Post-training as a whole is surveyed by \citet{tie2025survey};
parameter-efficient fine-tuning by \citet{han2024peft} and
\citet{zhang2025peft}; retrieval augmentation by \citet{gao2023rag}.
The standard teaching sequence (pre-training, scaling laws, data,
then supervised fine-tuning, preference optimisation, and reinforcement
learning) is that of \citet{stanfordcs336}, with post-training
lectures of the same shape in
\citet{stanfordcs224r,princetoncos484,cmu07280}.
We take the set of methods and its conventional ordering from these sources;
what we add is a structural interpretation of it.

\paragraph{Since 2025.}
Two developments have changed the repertoire.
Reinforcement learning against automatically checkable rewards became
the standard route to reasoning models~\citep{guo2025deepseek}, and
adaptation moved into inference itself, with models updated on
unlabelled test inputs~\citep{zuo2025ttrl} or on data they write for
themselves~\citep{zweiger2025seal}.
A comprehensive survey now organises post-training under five paradigms: fine-tuning, alignment, reasoning, efficiency, and integration and
adaptation~\citep{tie2025survey}.
That organisation is by purpose.
Ours is by structure: what each intervention reads and writes, and which
loops it closes.
The two are complementary; the results below rest on the structural one.

\section[Structural Precision: Three Properties the Pipeline Idiom Leaves Underspecified]{Structural Precision: Three Properties the Pipeline\\
Idiom Leaves Underspecified}
\label{sec:precision}

The pipeline idiom has served the field well and will continue to do so.
Describing post-training as an ordered sequence of stages gave a shared
vocabulary while basic methods were being established, and it still
structures how practitioners reason about system design.
This section does not call it into question.
Its aim is narrower: to identify three structural properties of the
continuum that the idiom was not designed to formalise, and to say what
formalising each requires.
There is one for each component of the theory: composition
(Section~\ref{sec:precision:noncommutativity}), self-training
(Section~\ref{sec:precision:endogeneity}), and inference
(Section~\ref{sec:precision:regimes}).
The framework extends the pipeline account and keeps its conclusions where they apply.

\subsection{Composition Is Order-Sensitive and the Gap Is Computable}
\label{sec:precision:noncommutativity}

The pipeline idiom acknowledges that order matters; that is why it
prescribes one.
It gives no account of why order matters and no estimate of what a
departure costs.

The why is not obvious.
If two methods both move the model toward a target behaviour, one might
expect either order to arrive at the same place.
It does not, because the second stage is trained on the model the first
stage produced.
Each stage follows a vector field on parameter space, and two vector
fields commute only when their Lie bracket vanishes.
For gradient-based stages the bracket is built from each objective's
Hessian applied to the other's gradient
(Proposition~\ref{prop:noncommute}), so it can be evaluated with
Hessian--vector products at the starting point, before either stage is
run.
Its inner product with the gradient of an evaluation loss says which
order is better (Corollary~\ref{cor:order}).
At the other extreme, when both stages are trained to convergence in the
kernel regime, the same gap becomes the commutator of two projections.
Full fine-tuning then forgets the first task for some starting point if
and only if the two projections fail to commute
(Proposition~\ref{prop:horizon}).

That order matters in practice is no longer anecdotal.
\citet{kolbeinsson2025composable} compose knowledge editing, compression,
and unlearning in several hundred combinations and report that the
success of a composition depends on the order of application.
Their study measures the effect; the bracket is a candidate explanation
for its size.

\subsection{Self-Training Makes Training Data Endogenous}
\label{sec:precision:endogeneity}

The pipeline idiom treats the training set as an input: determined before
and independently of the model, prepared once, held fixed.
This was approximately true for early supervised fine-tuning.
It is false for a growing share of the repertoire.

Rejection-sampling fine-tuning~\citep{yuan2023scaling} samples from a
fine-tuned model and keeps correct reasoning paths.
STaR~\citep{zelikman2022star} keeps the rationales that reach the
labelled answer.
Self-play fine-tuning~\citep{chen2024self} uses the previous iterate's
outputs as negatives.
Constitutional AI~\citep{bai2022constitutional} trains on the model's own
revisions.
Iterated RLHF retrains the reward model on comparisons of the current
policy's samples~\citep{wolf2025iterated}.
Reinforcement learning with verifiable rewards scores the current
policy's samples with a checker~\citep{guo2025deepseek}, and at test time
with the model's own majority vote~\citep{zuo2025ttrl}.

In each case the training measure is a function $\mu(\theta)$ of the
parameters being trained.
Empirical risk minimisation becomes the fixed-point
problem~\eqref{eq:endogenous}, and convergence is a property of the
fixed-point dynamics.
A directed acyclic graph cannot represent this; the cycles are not
anomalies but the defining feature of the most active part of the
continuum.
Section~\ref{sec:data} shows that in an idealised limit all of these
procedures are exponential tilts of the starting policy, and
Section~\ref{sec:dynamics} gives a stability condition.

\subsection{Inference Compute Has Different Laws and Different Units}
\label{sec:precision:regimes}

The most common first-order description of the boundary between
pre-training and post-training is a scalar $\tau\in[0,1]$, the fraction
of total compute spent after pre-training.
It is a useful handle for deciding \emph{whether} to do more
post-training.
It is not useful for reasoning about \emph{how} the regimes interact,
because it collapses three different structures into one coordinate.

Pre-training loss follows the joint law~\eqref{eq:pl} in parameters and
tokens.
Fine-tuning returns saturate roughly logarithmically in data and depend
on the quality of the base model.
Inference-time compute substitutes for pre-training on some prompts and
not on others, and its cost recurs with every query.
A quantity paid once and a quantity paid on every query cannot be added
without a deployment volume to convert between them, so no scalar can
represent the trade.
Section~\ref{sec:compute} replaces $\tau$ with a vector whose coordinates
keep their units, and derives the break-even volume at which moving
capability from inference into weights pays.

\paragraph{What the operator graph adds.}
The pipeline idiom is the right vocabulary for prescribing an order of
stages and for communicating it.
The coupled graph is the vocabulary for explaining why the order matters
(a bracket) and for quantifying the cost of departing from it (the bracket's norm).
It is also the vocabulary for analysing what happens when the data is not fixed (a loop map), and for accounting for computation that is paid per query rather than once (a vector
with units).
These are successive levels of resolution applied to the same system.

\section{The Coupled-Graph Thesis}
\label{sec:thesis}

The three properties share a structure: each becomes visible when the
continuum is treated as a system of \emph{interacting maps} and stays
hidden when it is treated as a sequence of \emph{stages}.

\begin{tcolorbox}[thesisbox={Thesis: Post-Training as a Coupled Graph}]
A deployed foundation model is a \emph{coupled system}~$\gm$: a
directed interaction graph over four nodes: parameters~$\Th$,
data~$\Da$, activation interventions~$\Ac$, and inference configuration~$\In$.
Its edges record which component each
intervention writes as a function of which others.
The model's deployed behaviour is determined by how interventions compose, by
the cycles through which the model trains on data it helped produce, and
by what inference adds to what the weights contain.
\end{tcolorbox}

Three commitments underlie the thesis.
Each replaces a word of the conventional vocabulary with one that has more formal content.

\paragraph{Operator.}
The unit of analysis is a map on a state space
(Definition~\ref{def:intervention}).
A stage is a phase of a process, defined by what happens during it and by
its position in time.
An operator is defined by its action and has algebraic properties:
whether it is idempotent, whether it commutes with another, what its
derivative is.
Proposition~\ref{prop:noncommute} and Theorem~\ref{thm:kl} cannot be
stated in the stage vocabulary, which has no notion of a bracket or a
spectral radius.
Interventions are nonlinear; linear-operator language applies to their
derivatives (Remark~\ref{rem:linear}).

\paragraph{Coupled.}
Read sets cross components, so no node can be analysed alone.
RLHF couples $\Th$, $\Da$, and $\In$ through the reward-model loop.
Constitutional AI couples $\Th$ and $\Da$ through critique and revision.
Test-time reinforcement learning couples $\In$ and $\Th$ directly.
A sequential vocabulary can annotate feedback as a special case; the
operator graph makes dependence the default and treats independence as the special case.

\paragraph{Graph.}
The dependency structure is cyclic.
The RLHF loop is not an anomaly in an otherwise acyclic system; it is the
representative case of a structure shared by most methods introduced
since 2023.
Cyclic systems have fixed points and instabilities that acyclic ones
lack, and the continuum exhibits both (Section~\ref{sec:dynamics}).

\section{The Coupled Operator Graph}
\label{sec:graph}

\subsection{Why This Name}
\label{sec:graph:name}

A name is a theoretical commitment, and \emph{coupled operator graph}
makes the three commitments of Section~\ref{sec:thesis} at once: maps, not
stages; mutual dependence as the default; a topology that admits cycles.
The definitions below make each commitment exact.

The word \emph{operator} has other established meanings nearby, and
ours is neither of them.
Neural operators learn maps between function
spaces~\citep{kovachki2023neural,kovachki2024operator}; graph shift
operators are matrices that encode a graph's topology for signal
processing and message passing~\citep{ortega2018graph,dasoulas2021learning}.
In machine-learning systems software, an operator is also a node of a dataflow graph of tensor operations, a third sense distinct from ours.
Here an operator is a map on the system state of a deployed model, and
the graph records which state components each map reads and writes.
The title shortens the name to \emph{coupled graph}; the body keeps
\emph{operator} because the three commitments of Section~\ref{sec:thesis}
depend on it.

\subsection{Terms Used Here and in Concurrent Work}
\label{sec:graph:terms}

Recent work on self-improvement, training order, and looped models has
settled on a working vocabulary, and we use it wherever it is precise
enough.
Where a formal term of ours has no exact counterpart,
Table~\ref{tab:terms} gives the nearest one, so that each result can be
read in either vocabulary.
The correspondence is approximate where the common term is broader.

\begin{table}[htbp]
\centering
\caption{Terms used in this paper and their nearest counterparts in
recent work.}
\label{tab:terms}
\scriptsize
\renewcommand{\arraystretch}{1.12}
\begin{tabularx}{\columnwidth}{>{\raggedright\arraybackslash}p{3.6cm}>{\raggedright\arraybackslash}X>{\raggedright\arraybackslash}p{2.2cm}}
\toprule
\textbf{Here} & \textbf{Common term} & \textbf{Where}\\
\midrule
coupled operator graph $\gm$ & post-training pipeline or recipe, read as a dependency graph & Section~\ref{sec:graph}\\
intervention & post-training method, stage, or technique & Def.~\ref{def:intervention}\\
composition & training order, curriculum, recipe design & Section~\ref{sec:projection}\\
order gap & order effect; order sensitivity; commutator & Props~\ref{prop:noncommute}, \ref{prop:horizon}\\
residual on an earlier task & catastrophic forgetting & Prop.~\ref{prop:horizon}\\
self-training & self-improvement; recursive self-improvement (RSI); training on self-generated or synthetic data & Sections~\ref{sec:data}--\ref{sec:dynamics}\\
Cycle 1 ($\Th\to\Da\to\Th$) & self-improvement loop; generate, filter, train & Section~\ref{sec:graph:cycles}\\
Cycle 2 ($\Th\to\In\to\Da\to\Th$) & data flywheel; iterated RLHF & Section~\ref{sec:graph:cycles}\\
Cycle 4 ($\Th\to\In\to\Th$) & test-time training; test-time reinforcement learning & Section~\ref{sec:graph:cycles}\\
exponential tilt & reweighting by reward; sharpening & Lemma~\ref{lem:tilt}, Prop.~\ref{prop:filter}\\
anchor $\pi_0$ & reference model or reference policy & Thm~\ref{thm:kl}\\
re-anchoring (self-loop on $\Th$) & resetting or updating the reference model & Cor.~\ref{cor:erosion}\\
verifier likelihood ratio & generation--verification gap & Cor.~\ref{cor:verifier}\\
proxy trust region & reward over-optimisation; reward hacking & Prop.~\ref{prop:proxy}\\
feedback Jacobian $A$ & no standard term; sensitivity in performative prediction & Thm~\ref{thm:kl}\\
inner computation $Z$ & looped transformer; recurrent depth; latent reasoning & Prop.~\ref{prop:innerloop}\\
inference configuration $\kappa$ & test-time compute; inference-time scaling & Sections~\ref{sec:augmentation}--\ref{sec:compute}\\
closed-book & without tools or external feedback; intrinsic self-correction or self-refinement & Prop.~\ref{prop:ceiling}\\
scaffold self-modification (self-loop on $\In$) & self-modifying or self-referential agents & Section~\ref{sec:graph:cycles}\\
\bottomrule
\end{tabularx}
\end{table}

\subsection{System State and Behaviour}

Let $\X$ be the prompt space, $\Y$ the output space, and $P_\X$ the
deployment prompt distribution.

\begin{definition}[System state]
\label{def:state}
A \emph{system state} is a tuple
$s=(\theta,\mu,a,\kappa)\in\St=\Th\times\Da\times\Ac\times\In$, where
\begin{itemize}[leftmargin=*,itemsep=1pt]
  \item $\theta\in\Th$ collects all learned parameters: weights,
        adapters, and soft prompts;
  \item $\mu\in\Da$ is the data state: the training and preference
        measures on $\X\times\Y$ and any external store that the system
        can read at inference;
  \item $a\in\Ac$ is the activation-intervention state: steering
        vectors and other functions applied to hidden activations;
  \item $\kappa\in\In$ is the inference configuration: decoding and
        search procedure, retrieval policy, verifier, and budget.
\end{itemize}
The \emph{behaviour map} $B:\St\to\Pi$ sends a state to its deployed
policy $\pi_s(\cdot\mid x)$, a Markov kernel from $\X$ to $\Y$.
\end{definition}

Two states are behaviourally equivalent when $B(s)=B(s')$.
We measure behavioural change by
$D(\pi\,\|\,\pi')=\E_{x\sim P_\X}\KL\bigl(\pi(\cdot\mid x)\,\|\,\pi'(\cdot\mid x)\bigr)$
and, for local analysis, in the Hilbert space
$\Hil=L^2(P_\X;\R^{|\mathcal{V}|})$ of logit functions over a vocabulary
$\mathcal{V}$, writing $f_\theta\in\Hil$ for the logit function of the
network with parameters~$\theta$.

\begin{definition}[Intervention]
\label{def:intervention}
An \emph{intervention} is a map $T:\St\to\St$, possibly randomised.
Its \emph{write set} $W(T)\subseteq\{\Th,\Da,\Ac,\In\}$ contains the
components it changes; its \emph{read set} $R(T)$ contains the
components on which the new values depend.
An intervention is \emph{exogenous in data} if $\Da\notin W(T)$ and the
data it reads does not depend on~$\theta$; otherwise it is
\emph{endogenous}.
\end{definition}

\begin{definition}[Coupled operator graph]
\label{def:graph}
Given a set $\mathcal{T}$ of interventions, the \emph{coupled operator
graph} is $\gm=(\mathcal{V}_{\!g},\mathcal{E},\mathcal{T})$ with node set
$\mathcal{V}_{\!g}=\{\Th,\Da,\Ac,\In\}$ and a directed edge $u\to v$
whenever some $T\in\mathcal{T}$ has $u\in R(T)$ and $v\in W(T)$, with
$u\neq v$, or with $u=v$ when $T$ uses the current value of $v$ not only
as the starting point of its update but to construct the update itself: its reference, its target, or its code.
An edge $v\to v$ is a \emph{self-loop}; a training run that merely starts
from the current parameters induces none.
A \emph{pipeline} is a finite composition
$T_\sigma=T_k\circ\cdots\circ T_1$.
A \emph{loop} is the iteration $s_{t+1}=\Phi(s_t)$ of a composition
$\Phi$ whose traversed edges contain a directed cycle.
\end{definition}

\subsection{Node Semantics}
\label{sec:graph:nodes}

\paragraph{$\Th$: parameters.}
Interventions at $\Th$ change learned parameters.
They do so by different mechanisms (full-parameter gradient descent
for SFT, RLHF, DPO, KTO, SimPO, and reinforcement learning against a
verifier; a rank-constrained update for LoRA; trainable soft vectors for
prefix and prompt tuning), and all act through the same object.
Calling this node \emph{parameters} and not ``the fine-tuning stage''
makes the shared structure of superficially different methods visible and
introduces the geometry (gradients, Hessians, Fisher information) in which they can be compared.

\paragraph{$\Da$: data.}
This node departs furthest from the pipeline's assumptions.
In the pipeline account the training data is prepared before training
and held fixed.
The data constructors of Table~\ref{tab:interventions} make the training
measure a function of the current parameters.
The output of the constructor is the input of the next training round, and the parameters
that round produces condition the next construction.
This mutual dependence creates the return edge $\Th\to\Da$ and
turns convergence into a fixed-point question.
The node also holds any external store read at inference, because
logging and index construction write to it through the same edges.

\paragraph{$\Ac$: activation interventions.}
Interventions at $\Ac$ act on hidden activations at inference without
changing parameters.
Representation engineering~\citep{turner2023activation,zou2023repeng}
extracts directions associated with a concept from contrasting prompts
and adds a scaled direction during generation.
Because it leaves $\theta$ untouched, it composes with parameter
interventions differently from the way they compose with each other: it
is applied after them and can be removed without retraining.
This node has the fewest occupants at present and is the most likely to
grow as steerable directions become more reliably identifiable.

\paragraph{$\In$: inference configuration.}
Interventions at $\In$ change what is computed at inference without
changing parameters: retrieval~\citep{lewis2020retrieval}, selective
retrieval~\citep{asai2024selfrag,jiang2023flare}, chain-of-thought
prompting~\citep{wei2022chain}, verifier-guided
search~\citep{lightman2023prm}, and budget control of reasoning
length~\citep{muennighoff2025s1}.
All extend what the system does without changing what the model
\emph{is}, and all are bounded by what the parameters and the store
contain (Proposition~\ref{prop:ceiling}).
Since 2025 this node also \emph{originates} parameter updates: test-time
reinforcement learning and self-adapting models compute a training
signal during inference and apply it, which adds the edge $\In\to\Th$.

\subsection{Edges and Cycles}
\label{sec:graph:cycles}

Table~\ref{tab:edges} lists the elementary interventions that generate
the edges of $\gm$ (Figure~\ref{fig:graph}).

\begin{table}[htbp]
\centering
\caption{Elementary interventions and the edges they induce.}
\label{tab:edges}
\footnotesize
\renewcommand{\arraystretch}{1.2}
\begin{tabularx}{\columnwidth}{lllX}
\toprule
\textbf{Elementary intervention} & \textbf{Reads} & \textbf{Writes} & \textbf{Examples}\\
\midrule
Train                 & $\Da$            & $\Th$ & SFT, DPO, any adapter training \\
Generate / select     & $\Th$ (and $\In$)& $\Da$ & RFT, STaR, SPIN, CAI, RLHF sampling \\
Log                   & $\Th,\Ac,\In$    & $\Da$ & deployment logs, search traces \\
Extract directions    & $\Th,\Da$        & $\Ac$ & representation engineering \\
Build store / index   & $\Da$            & $\In$ & RAG corpus and retriever \\
Fit selector / verifier & $\Th,\Da$      & $\In$ & FLARE threshold, process reward model \\
Test-time update      & $\In,\Th$        & $\Th$ & TTRL, self-edits, test-time adaptation \\
Re-anchor reference   & $\Th$            & $\Th$ & iterated RLHF or DPO with the reference reset (self-loop) \\
Self-modify scaffold  & $\Th,\In$        & $\In$ & agents that rewrite their own tools and workflow (self-loop) \\
\bottomrule
\end{tabularx}
\end{table}

\begin{figure}[htbp]
\centering
\begin{tikzpicture}[
  every node/.style={font=\small},
  nbox/.style={draw,rounded corners,minimum width=1.5cm,
               minimum height=0.8cm,align=center},
  e/.style={-{Stealth[length=5pt]},thick},
  w/.style={-{Stealth[length=4pt]},gray!70,dashed},
  lab/.style={font=\scriptsize,inner sep=1.5pt,align=center}
]
\node[nbox,fill=blue!10]   (T) at (0,0)     {$\Th$\\[-2pt]\scriptsize parameters};
\node[nbox,fill=green!10]  (D) at (6.4,0)   {$\Da$\\[-2pt]\scriptsize data};
\node[nbox,fill=red!10]    (A) at (0,-3.8)  {$\Ac$\\[-2pt]\scriptsize activations};
\node[nbox,fill=orange!10] (I) at (6.4,-3.8){$\In$\\[-2pt]\scriptsize inference};

\draw[e] (D) to[bend right=14] node[lab,above]{train\\[-2pt]{\tiny SFT, DPO, RLVR}} (T);
\draw[e] (T) to[bend right=14] node[lab,below,pos=0.8]{generate / select\\[-2pt]{\tiny STaR, rejection sampling}} (D);
\draw[e] (D) to[bend left=16]  node[lab,right]{build store\\[-2pt]{\tiny RAG index}} (I);
\draw[e] (I) to[bend left=16]  node[lab,left]{log\\[-2pt]{\tiny query logs}} (D);
\draw[e] (T) -- node[lab,left]{extract\\[-2pt]{\tiny steering vectors}} (A);
\draw[e] (T) to[bend left=12] node[lab,pos=0.55,above,sloped]{fit selector} (I);
\draw[e] (I) to[bend left=12] node[lab,pos=0.66,below,sloped]{test-time update} (T);
\draw[w,{Stealth[length=4pt]}-{Stealth[length=4pt]}] (A) -- (D);
\draw[e] (T) to[out=160,in=200,looseness=6] node[lab,left]{re-anchor\\[-2pt]{\tiny reference reset}} (T);
\draw[e] (I) to[out=-20,in=20,looseness=6] node[lab,right]{self-modify\\[-2pt]{\tiny DGM}} (I);
\end{tikzpicture}
\caption{The coupled operator graph $\gm$.
An edge $u\to v$ means that some intervention writes $v$ as a function
of $u$ (Table~\ref{tab:edges}).
Dashed: the $\Da\leftrightarrow\Ac$ pair (contrast data for direction
extraction; logging of steered outputs).
The primary cycles are
$\Th\to\Da\to\Th$,
$\Th\to\In\to\Da\to\Th$,
$\In\to\Da\to\In$, and
$\Th\to\In\to\Th$; the self-loops are re-anchoring on $\Th$ and
scaffold self-modification on $\In$.
Small labels give example methods; for the two diagonal edges they are
process reward models and FLARE thresholds (fit selector) and TTRL and
SEAL (test-time update).
In common terms, cycle~1 is the self-improvement loop, cycle~2 the
deployment data flywheel, and cycle~4 test-time training
(Table~\ref{tab:terms}).}
\label{fig:graph}
\end{figure}

\paragraph{Cycle 1: self-generated data, the self-improvement loop ($\Th\to\Da\to\Th$).}
The current policy produces or filters the data on which it is next
trained.
Rejection-sampling fine-tuning, STaR, SPIN, the supervised phase of
constitutional AI, and reinforcement learning with verifiable rewards
traverse this cycle.
It is analysed in Section~\ref{sec:data}.

\paragraph{Cycle 2: deployment feedback, the data flywheel ($\Th\to\In\to\Da\to\Th$).}
Outputs generated under the deployed inference configuration are scored,
by humans or by a reward model, and the scores become training signal.
Iterated RLHF with refreshed comparisons traverses this cycle, as does
any system that distils reasoning or search traces into weights.
It is analysed in Section~\ref{sec:dynamics}.

\paragraph{Cycle 3: retrieval feedback ($\In\to\Da\to\In$).}
When generated text or query logs enter the store from which later
queries retrieve, the store's content depends on past inference.
\citet{chen2024spiral} simulate it for open-domain question answering:
as generated text accumulates in the corpus, retrievers rank it above
human-written text and retrieval quality declines over iterations.
The cycle has received less formal attention than the first two.

\paragraph{Cycle 4: test-time adaptation and training ($\Th\to\In\to\Th$).}
Inference outputs supply a training signal that is applied to the
parameters during deployment, without passing through a curated data
state.
Test-time reinforcement learning~\citep{zuo2025ttrl} and self-adapting
models~\citep{zweiger2025seal} traverse it, as does classical test-time
adaptation~\citep{wang2021tent}.
It is the shortest cycle between distinct nodes and the one with the
least opportunity for a check between generation and update.
Variants that reset the parameters after each query or batch are
anchored in the sense of Section~\ref{sec:dynamics}; continual variants are
re-anchored.

\paragraph{Self-loops ($\Th\to\Th$ and $\In\to\In$).}
Re-anchoring sets the reference of the next round to the current
parameters, so the target of the update is computed from the component
being updated (Corollary~\ref{cor:erosion},
Proposition~\ref{prop:movingtarget}).
Scaffold self-modification keeps the weights fixed and has the agent
rewrite the code around them.
The Darwin G\"odel Machine samples agents
from an archive, lets them modify their own tools and workflows, and
keeps variants that validate on coding benchmarks~\citep{zhang2025darwin}.
Its proposals are computed from the current inference configuration, a
self-loop on $\In$, and its only path to $\Th$ is the frozen model it
calls.
A self-loop is a cycle of length one, so the loop results of
Sections~\ref{sec:data}--\ref{sec:dynamics} apply to it; we number only the
four cycles between distinct nodes.

\begin{remark}[Loops at three timescales]
\label{rem:timescales}
Iteration occurs at three timescales, and only the slowest is an edge of
$\gm$.
(1)~Within a forward pass, a looped or recurrent-depth model applies a
shared block repeatedly~\citep{saunshi2025reasoning,geiping2025scaling,zhu2025ouro};
the iteration is part of the behaviour map $B$, and its fixed points are
a property of the architecture~\citep{labovich2026stability,movahedi2026fixed}.
(2)~Within an inference episode, search, self-refinement, and test-time
recursive thinking~\citep{zhuang2026trt} iterate on the context of one
query; this too is part of $B$, with its budget set by $\kappa$.
(3)~Across queries or training rounds, interventions iterate on the
state; these are the cycles and self-loops above.
Iterations at timescales~(1) and~(2) are closed-book whenever they read
nothing but $\theta$, the store, and the prompt, so
Proposition~\ref{prop:ceiling} bounds them.
Proposition~\ref{prop:innerloop} shows how timescale~(1) enters the
stability of timescale~(3).
\end{remark}

\begin{remark}[New components add nodes, and with them cycles]
\label{rem:newcycle}
Adding a writable resource, such as a code-execution sandbox, a persistent memory, or a second model, adds a state component, hence a node, hence
possibly cycles that did not exist before.
The failure modes of the enlarged system are therefore not obtained by
rescaling those of the smaller one.
This is a structural consequence of the model, and it is why agentic and multi-agent systems are outside the present scope
(Section~\ref{sec:limitations}).
\end{remark}

\begin{remark}[Linearisation]
\label{rem:linear}
Interventions are nonlinear.
Where $T$ is differentiable, its derivative $DT(s)$ is a bounded linear
operator on the tangent space at $s$, and the derivative of a
composition is the product of the derivatives.
Statements about commutators and spectral radii in
Sections~\ref{sec:projection}--\ref{sec:dynamics} concern these
linearisations and are local.
We make no global linearity claim.
\end{remark}

\section{A Taxonomy of Twenty-Two Interventions}
\label{sec:continuum}

Table~\ref{tab:interventions} places twenty-two interventions in $\gm$.
Rows 1--16 cover the methods of the pipeline literature; rows 17--22
were introduced or became standard in 2025.
The list is not exhaustive.
Distillation, quantisation, model editing, model merging, and continual
pre-training fit the same schema and are omitted for length.

Method names conflate three independent choices, and the table separates
them.
An \emph{objective} states what is optimised (cross-entropy on
demonstrations; a preference likelihood).
A \emph{parametrisation} states which coordinates of $\theta$ may move
(all weights; a low-rank factor; a prefix).
A \emph{data constructor} states where the training measure comes from.
LoRA is a parametrisation, DPO an objective, rejection sampling a data
constructor; a single training run uses one of each.
Operator-level definitions are in Appendix~\ref{app:defns}.

\begin{table*}[tp]
\centering
\caption{Twenty-two post-training interventions placed in $\gm$.
Kind: Obj = objective, Par = parametrisation, Con = data constructor,
Steer = activation steering, Inf = inference configuration.
Data: exo = exogenous, endo = endogenous (depends on the current
$\theta$).
Loop: the cycle, or self-loop, traversed when the procedure is iterated.}
\label{tab:interventions}
\scriptsize
\setlength{\tabcolsep}{4pt}
\renewcommand{\arraystretch}{1.12}
\begin{tabularx}{\textwidth}{cllllll>{\raggedright\arraybackslash}X}
\toprule
\textbf{\#} & \textbf{Intervention} & \textbf{Kind} & \textbf{Writes} &
\textbf{Reads} & \textbf{Data} & \textbf{Loop} & \textbf{Structural character}\\
\midrule
1  & SFT / IFT        & Obj   & $\Th$ & $\Da$        & exo  & none    & retraction onto stationary set of cross-entropy \\
2  & RLHF             & Obj   & $\Th$ & $\Da,\Th$    & endo & 1, 2    & exponential tilt of reference at temperature $\beta$ \\
3  & DPO              & Obj   & $\Th$ & $\Da$        & exo  & none    & same tilt, fitted from offline pairs \\
4  & KTO              & Obj   & $\Th$ & $\Da$        & exo  & none    & reference-anchored utility; unpaired labels \\
5  & SimPO            & Obj   & $\Th$ & $\Da$        & exo  & none    & reference-free margin; no anchor \\
6  & CAI              & Con+Obj & $\Da,\Th$ & $\Th$  & endo & 1       & self-critique constructs data, then training \\
7  & LoRA             & Par   & $\Th$ & $\Da$        & ---  & ---     & low-rank block of $\theta$ \\
8  & Prefix tuning    & Par   & $\Th$ & $\Da$        & ---  & ---     & per-layer soft activations \\
9  & Prompt tuning    & Par   & $\Th$ & $\Da$        & ---  & ---     & input-layer soft embeddings \\
\midrule
10 & RFT              & Con   & $\Da$ & $\Th$        & endo & 1       & filter samples by correctness or score \\
11 & SPIN             & Con+Obj & $\Da,\Th$ & $\Th$  & endo & 1       & previous iterate supplies negatives \\
12 & STaR             & Con   & $\Da$ & $\Th$        & endo & 1       & keep rationales reaching the correct answer \\
\midrule
13 & RepE             & Steer & $\Ac$ & $\Th,\Da$    & exo  & none    & additive shift along extracted directions \\
\midrule
14 & RAG              & Inf   & $\In$ & $\Da$        & exo  & 3 if logged & always retrieve; fuse by concatenation \\
15 & Self-RAG / FLARE & Inf   & $\In$ (+$\Th$) & $\Th,\Da$ & exo & 3 if logged & learned or confidence-based selector \\
16 & PRM-guided search& Inf   & $\In$ & $\Th,\Da$    & exo  & 2 if distilled & step-level verifier ranks trajectories \\
\midrule
17 & RL, verifiable rewards & Obj+Con & $\Da,\Th$ & $\Th$ & endo & 1 & tilt of the base policy toward verifier-accepted outputs \\
18 & Reasoning distillation & Con & $\Da$, student $\Th$ & teacher $\Th,\In$ & exo & 2 & teacher traces become student data; amortises inference \\
19 & Test-time RL     & Obj+Con & $\Th$ & $\In,\Th$ & endo & 4 & majority vote of own samples as reward \\
20 & Self-adapting models & Con+Obj & $\Da,\Th$ & $\Th,\In$ & endo & 1, 4 & learned constructor: the model writes its own updates \\
\midrule
21 & Retrofitted recurrence & Par & $\Th$, $\In$ (depth) & $\Da$ & exo & none & a pretrained block is looped and trained to use extra depth \\
22 & Scaffold self-modification & Inf & $\In$ & $\Th,\In$ & --- & $\In\to\In$ & the agent rewrites its own tools and workflow; weights frozen \\
\bottomrule
\end{tabularx}
\end{table*}

Three features of the table recur throughout the paper.
Rows 1--9 share a write set but differ in kind, so composing an objective
with a parametrisation is not an ordering question, whereas composing two
objectives or two parametrisations is (Section~\ref{sec:projection}).
Rows 2, 6, 10--12, 17, 19, and 20 are the endogenous-data rows; they are
the ones for which a fixed-point analysis is needed
(Sections~\ref{sec:data}--\ref{sec:dynamics}).
Rows 13--16 leave $\theta$ fixed and are bounded by what $\theta$ and the
store contain (Section~\ref{sec:augmentation}).
Rows 19 and 20 are the first in which an inference-side procedure writes
$\Th$; they are why the graph now has the edge $\In\to\Th$.
Row 21 is the first parametrisation that also changes inference compute,
and row 22 the first intervention whose loop is a self-loop on $\In$.
Each row is discussed against its literature in Section~\ref{sec:taxonomy}.
By component, rows 1, 3--5, and 7--9 bear mainly on composition; rows
2, 6, 10--12, 17, 19, and 20 on self-training; and rows 13--16, 18, 21,
and 22 on inference. Row~18 belongs there because reasoning distillation
moves inference-time computation into the weights, and row~21 because
retrofitting moves capability between parameters and depth
(Section~\ref{sec:compute}). Row~22 writes only $\In$ with the weights fixed;
by its self-loop it also falls under the loop analysis of
Sections~\ref{sec:data}--\ref{sec:dynamics}.

\section{Composition: Projections, Tilts, and the Order Gap}
\label{sec:projection}

This section is the first component of the theory: what a single
intervention does to the model as a map, and what happens when two are
chained.

\subsection{Where Post-Training Is a Projection}
\label{sec:projection:exact}

Post-training methods are often called projections onto a target set.
The description is exact in two regimes, approximate in a third, and
false in a fourth; the boundary between the last two is where the
feedback cycles of $\gm$ begin, although, as we show, not every cycle
crosses it.
We separate the weaker property from the stronger one.

\begin{definition}[Retraction and projection]
\label{def:projection}
An intervention $T$ is a \emph{retraction} if $T\circ T=T$.
It is a \emph{projection onto $C$ in the divergence $d$} if $T(s)$ is
the unique minimiser of $d(\cdot,s^\circ)$ over $C$, where $s^\circ$ is
the component that $T$ anchors to (the current parameters for a training run, the reference policy for a KL-regularised objective), $d(u,v)=0$ only if $u=v$, and $C$ does not depend on~$s$.
\end{definition}

A projection is a retraction: its output lies in $C$, and a point of $C$
is its own nearest point.
The converse fails, and so does idempotence itself in two familiar
cases.
Early-stopped training is not a retraction, and an intervention whose
target is computed from the current model need not be one
(Proposition~\ref{prop:movingtarget}).
Two regimes give the full projection property with an explicit
geometry.

\paragraph{Parameter-space training in the kernel regime.}

\begin{assumption}[Kernel regime]
\label{ass:kernel}
On a set of inputs containing the training inputs $X_a$ of intervention
$a$, the network equals its first-order expansion,
$f_\theta(x)=f_{\theta_0}(x)+J(x)(\theta-\theta_0)$ with $J(x)$
constant in $\theta$; $J_a$ stacks $J(x)$ over $x\in X_a$.
The loss is $L_a(\theta)=\tfrac12\norm{f_\theta(X_a)-Y_a}^2$, training is
the preconditioned flow $\dot\theta=-P_a\nabla L_a(\theta)$ with
$P_a\succeq0$ symmetric, and $K_a=J_aP_aJ_a^\top$ is invertible.
\end{assumption}

The linearisation is exact in the infinite-width
limit~\citep{jacot2018ntk,lee2019wide}.
For pre-trained language models it is an empirical description, which
\citet{malladi2023kernel} find to hold often for prompt-based
fine-tuning with SGD and Adam; \citet{jang2024lora} analyse LoRA under
it.
Invertibility of $K_a$ says that the trainable directions can fit the
targets; it holds generically when $\operatorname{rank}P_a$ is at least
the number of fitted outputs.
Write $H_a=J_a^\top J_a$, $G_a=P_aH_a$,
$Q_a=P_aJ_a^\top K_a^{-1}J_a$,
$b_a=Y_a-f_{\theta_0}(X_a)+J_a\theta_0$, and
$\mathcal{A}_a=\{\theta:J_a\theta=b_a\}$ for the parameters that fit the
data of~$a$.
Let $k_P(x,x')=J(x)PJ(x')^\top$ be the tangent kernel restricted to the
directions selected by $P$, and $\Hil_{k_P}$ its reproducing-kernel
Hilbert space.

\begin{proposition}[Training in the kernel regime is a projection]
\label{prop:kernelproj}
Under Assumption~\ref{ass:kernel}, for every starting point $\theta$:
\begin{enumerate}[leftmargin=*,itemsep=1pt,label=(\roman*)]
  \item the flow is
        \[
          \theta(\tau)=\theta-P_aJ_a^\top K_a^{-1}\bigl(I-e^{-\tau K_a}\bigr)
          (J_a\theta-b_a),
        \]
        and it converges to
        $\Pi_a(\theta)=\theta-P_aJ_a^\top K_a^{-1}(J_a\theta-b_a)$;
  \item $\Pi_a(\theta)$ is the unique minimiser of the $P_a$-metric
        distance to $\theta$ over $\mathcal{A}_a\cap(\theta+\rng P_a)$;
        in function space, $f_{\Pi_a(\theta)}$ is the orthogonal
        projection of $f_\theta$, in $\Hil_{k_{P_a}}$, onto the affine
        set of functions in $f_\theta+\Hil_{k_{P_a}}$ that fit the data
        of~$a$;
  \item $\Pi_a\circ\Pi_a=\Pi_a$, and $\Pi_a(\theta)=c+(I-Q_a)(\theta-c)$
        for every $c\in\mathcal{A}_a$, where $Q_a^2=Q_a$; when $P_a=I$,
        $Q_a$ is the orthogonal projector onto $\rng J_a^\top$ and $\Pi_a$
        is the Euclidean projection onto $\mathcal{A}_a$;
  \item stopped at a finite time $\tau>0$, training is not a retraction
        unless $\theta\in\mathcal{A}_a$: a second application multiplies
        the residual by $e^{-\tau K_a}$ again, so the map contracts
        toward $\mathcal{A}_a$ without reaching it;
  \item for LoRA on a weight matrix $W$, with update $BA$ initialised at
        $B=0$~\citep{hu2022lora}, the gradient with respect to $A$
        vanishes at $B=0$ and the first update of $W$ is
        $-\nabla_WL\,A_0^\top A_0$. LoRA with $A$ held at $A_0$ is
        therefore exactly the case $P_a:\,G\mapsto GA_0^\top A_0$, whose
        range is $\{DA_0\}$; in standard LoRA training this holds to
        first order, since $A$ first moves at second order.
\end{enumerate}
\end{proposition}
\scopeline{a linearised network trained to convergence with squared loss
and a preconditioned flow whose kernel is invertible
(Assumption~\ref{ass:kernel}).}{training stops early, which gives a
contraction and not a projection (part~(iv)); features move far from
initialisation; or the loss is cross-entropy away from the kernel
regime, for which the evidence covers prompt-based fine-tuning
only~\citep{malladi2023kernel}.}

Part~(ii) is the exact form of the statement that fine-tuning projects onto a target set.
The target is the set of models that fit the data,
the geometry is that of the tangent kernel restricted to the trainable
directions, and the parametrisation chooses the kernel.
Full fine-tuning, LoRA, prefix tuning, and prompt tuning differ only in
$P_a$, so in this regime they are projections onto the same set in
different geometries.
Two restrictions apply.
The loss must be squared: with cross-entropy and one-hot targets the
infimum is not attained, the flow has no finite limit, and the
projection description is an approximation whose quality is an
empirical question.
And the regime must hold: \citet{malladi2023kernel} report that it
often holds for prompt-based fine-tuning, and we know of no
corresponding evidence for long supervised runs or for reinforcement
learning.

\paragraph{Preference optimisation in KL geometry.}
The second regime concerns preference objectives.
Their natural geometry is that of the KL divergence, in which the target
is an information projection in the sense of
\citet{csiszar1975divergence}.

\begin{lemma}[KL-regularised optimisation is an exponential tilt]
\label{lem:tilt}
Fix a prompt $x$, a reference $\pi_0(\cdot\mid x)$, a bounded reward
$r(x,\cdot)$, and $\beta>0$.
The problem
$\max_{\pi}\;\E_{y\sim\pi}[r(x,y)]-\beta\,\KL\bigl(\pi\,\|\,\pi_0(\cdot\mid x)\bigr)$
has the unique solution
\begin{equation}
  \pi_\beta(y\mid x)=\frac{\pi_0(y\mid x)\,e^{r(x,y)/\beta}}{Z_\beta(x)},
  \qquad Z_\beta(x)=\E_{y\sim\pi_0}\bigl[e^{r(x,y)/\beta}\bigr].
  \label{eq:tilt}
\end{equation}
Along the family $\{\pi_\beta\}$, both $\E_{\pi_\beta}[r]$ and
$\KL(\pi_\beta\|\pi_0)$ are non-decreasing in $1/\beta$.
\end{lemma}

Equation~\eqref{eq:tilt} is the Gibbs variational principle.
It is the stated optimum of the RLHF objective and the starting point of
the DPO derivation~\citep{rafailov2023direct}; \citet{korbak2022rl} read
it as a Bayesian update of the reference.
The optimum is an information projection, exactly.

\begin{proposition}[Anchored preference optimisation is an information projection]
\label{prop:iproj}
In the setting of Lemma~\ref{lem:tilt}, let $m=\E_{\pi_\beta}[r]$ and
$\mathcal{L}_m=\{\pi\ll\pi_0:\E_\pi[r]=m\}$.
For every $\pi\in\mathcal{L}_m$,
\begin{equation}
  \KL(\pi\|\pi_0)=\KL(\pi\|\pi_\beta)+\KL(\pi_\beta\|\pi_0),
  \label{eq:pythagoras}
\end{equation}
so $\pi_\beta$ is the unique minimiser of $\KL(\cdot\|\pi_0)$ over
$\mathcal{L}_m$.
With the reference and reward fixed, the map that returns $\pi_\beta$
does not depend on the current policy and is a retraction.
\end{proposition}
\scopeline{the reward and the reference are fixed and each
KL-regularised objective is solved exactly.}{the reference is reset
each round (Corollary~\ref{cor:erosion}); the reward depends on the
current policy (Proposition~\ref{prop:movingtarget}); or the objective
is optimised approximately from samples.
Reference-free objectives such as SimPO are not information projections
relative to $\pi_0$.}

Equation~\eqref{eq:pythagoras} is Csisz\'ar's Pythagorean identity for a
linear family~\citep{csiszar1975divergence}; we state it because it is
the exact form of the projection claim for preference methods.
The target set is a level set of expected reward, and the anchor is the
reference, not the current model.
RLHF is therefore an information projection of the reference, and so is
DPO under the assumptions of its derivation (a Bradley--Terry preference
model with a realisable reward, on the support of the
data)~\citep{rafailov2023direct}.
KTO keeps the anchor but changes the utility, and whether its optimum is
an information projection is open (Section~\ref{sec:taxonomy}).
SimPO, which removes the reference~\citep{meng2024simpo}, has no anchor
and is not an information projection relative to $\pi_0$.
This distinction matters for stability (Section~\ref{sec:dynamics}).

\begin{corollary}[Trust-region erosion under re-anchoring (reference resets)]
\label{cor:erosion}
Suppose round $k=1,2,\dots$ solves the problem of Lemma~\ref{lem:tilt}
exactly with the same reward $r$ and penalty $\beta$, but with reference
$\pi_{k-1}$, the solution of the previous round.
Then $\pi_k\propto\pi_0\,e^{k r/\beta}$: $k$ re-anchored rounds equal one
anchored round with penalty $\beta/k$.
\end{corollary}

A penalty that is reset to the latest checkpoint constrains each step
and does not constrain the trajectory.
The identity is the familiar one for mirror-descent policy updates; we draw attention to its consequence for post-training practice.

\begin{corollary}[Bounded amplification: a limit on sharpening]
\label{cor:amplification}
Let $r(x,\cdot)$ take values in $[r_{\min},r_{\max}]$.
For every measurable $E\subseteq\Y$,
\[
  \pi_\beta(E\mid x)\;\le\;e^{(r_{\max}-r_{\min})/\beta}\,\pi_0(E\mid x),
\]
and $\pi_\beta(\cdot\mid x)$ has the same support as
$\pi_0(\cdot\mid x)$.
After $k$ re-anchored rounds the factor is
$e^{k(r_{\max}-r_{\min})/\beta}$.
\end{corollary}

A tilt reweights and does not create.
An output to which the reference assigns probability $\varepsilon$
receives at most $\varepsilon\,e^{(r_{\max}-r_{\min})/\beta}$ after
tilting.
With softmax policies every output has positive probability, so the
statement with content is the bound and not the equality of supports.
The corollary concerns the exact optimum in policy space, and parametric
training can depart from it.
Interventions that read new information, such as retrieval, distillation from another model, or interaction with an environment, are outside its scope.

\paragraph{When the target moves.}
Corollary~\ref{cor:erosion} shows a KL projection that is not a
retraction: each round projects the latest iterate rather than a fixed
reference.
The general statement is short.

\begin{proposition}[When a projection with a moving target is a retraction]
\label{prop:movingtarget}
Let $T(s)$ be the unique minimiser, in a divergence $d$ with $d(u,v)=0$
only if $u=v$, of $d(\cdot,s^\circ)$ over a closed set $C(s)$ that may
depend on the state.
\begin{enumerate}[leftmargin=*,itemsep=1pt,label=(\roman*)]
  \item If the anchor is the component that $T$ writes
        ($s^\circ\in W(T)$), then $T\circ T=T$ if and only if
        $T(s)\in C(T(s))$ for every $s$.
  \item If $C(s)$ depends only on components outside $W(T)$, then $T$ is
        a retraction, whatever the anchor.
  \item Under Assumption~\ref{ass:imitation}, one round of filtering,
        $\pi\mapsto\pi w/\E_\pi[w]$, is the information projection of
        $\pi$ onto a set $C(\pi)$. If $w\in\{0,1\}$, then $C$ is the set of
        distributions supported on accepted outputs, which does not depend
        on $\pi$, and filtering is a retraction. If $w>0$ is not
        $\pi$-almost surely constant, then
        $C(\pi)=\{q:\E_q[\log w]=\E_{T(\pi)}[\log w]\}$, the level rises
        strictly from round to round, and $T\circ T\neq T$ at $\pi$.
  \item A re-anchored KL round, $\pi\mapsto\pi e^{r/\beta}/Z$, satisfies
        $T\circ T\neq T$ at every $\pi$ on whose support $r$ is not
        almost surely constant.
\end{enumerate}
\end{proposition}

Read on $\gm$, part~(ii) says that an intervention can fail to be a
retraction only if its target depends on a component it writes.
That dependence arises in one of two ways.
Either the target is computed from data that the current parameters
generate, which is a cycle of $\gm$ returning to the intervention's
write set (cycles~1, 2, and~4), or the intervention reads its own output
as the anchor, which is re-anchoring, a self-loop on $\Th$.
In both cases the intervention lies on a cycle of $\gm$, possibly of
length one.
Part~(iii) shows that the first route is necessary and not sufficient.
Filtering with a deterministic verifier traverses cycle~1 and is still a
retraction after one round, consistent with
Proposition~\ref{prop:filter}(i), since $w^t=w$ when $w\in\{0,1\}$.
With a graded verifier the target moves and repetition keeps changing
the model.
The boundary of the projection view is therefore not the presence of
a cycle but the dependence of the target on what is written.
Beyond that boundary the right description is the fixed-point analysis
of Sections~\ref{sec:data}--\ref{sec:dynamics}, not a projection.
Table~\ref{tab:projection} places the twenty-two interventions accordingly.

\begin{table*}[tp]
\centering
\caption{Where post-training is a projection. ``Exact when'' refers to
the idealisations stated: Assumption~\ref{ass:kernel} for parameter-space
rows, Lemma~\ref{lem:tilt} for KL rows, Assumption~\ref{ass:imitation}
for filtering. Row numbers refer to Table~\ref{tab:interventions}. The last column lists where the projection description fails; it fails to be even a retraction only where the target moves (Proposition~\ref{prop:movingtarget}).}
\label{tab:projection}
\scriptsize
\setlength{\tabcolsep}{4pt}
\renewcommand{\arraystretch}{1.15}
\begin{tabularx}{\textwidth}{>{\raggedright\arraybackslash}p{2.6cm}>{\raggedright\arraybackslash}p{3.0cm}>{\raggedright\arraybackslash}p{3.1cm}>{\raggedright\arraybackslash}X>{\raggedright\arraybackslash}X}
\toprule
\textbf{Rows} & \textbf{Geometry} & \textbf{Target set} & \textbf{Exact when} & \textbf{Projection fails when}\\
\midrule
1 SFT; 18 distillation (student side) & tangent-kernel RKHS, $P=I$ (Prop.~\ref{prop:kernelproj}) & models that fit the data, $\mathcal{A}_a$ & linearised network, squared loss, trained to convergence & stopped early; cross-entropy (no attained minimum); outside the kernel regime \\
7 LoRA & restricted kernel, $P:G\mapsto GA_0^\top A_0$ & $\mathcal{A}_a$ within $\{DA_0\}$ & as row 1, with $A$ fixed; to first order otherwise & as row 1; $A$ moves at second order \\
8, 9 Prefix, prompt tuning & restricted kernel, $P$ = block selector & $\mathcal{A}_a$ within the block & as row 1 & as row 1 \\
2 RLHF; 17 RLVR with KL to a fixed reference & KL, projection of the reference (Prop.~\ref{prop:iproj}) & $\{\pi:\E_\pi[r]=m\}$ & fixed reward and reference, exact optimisation & reference reset each round (Cor.~\ref{cor:erosion}); reward refitted on own samples (cycle~2); KL term omitted \\
3 DPO & KL, projection of the reference & as row 2, reward implicit & Bradley--Terry, realisable reward, on the data support & finite data; misspecified preferences \\
4 KTO & anchored; geometry open & not established & --- & --- \\
5 SimPO & no anchor & none & --- & always: there is no reference to project \\
10 RFT; 12 STaR & KL, projection of the current policy (Prop.~\ref{prop:movingtarget}) & outputs the verifier accepts & binary verifier: retraction after one round & graded verifier: the level rises each round \\
6 CAI; 11 SPIN; 19 TTRL; 20 SEAL & none per round & built from the current model & SPIN's objective is optimal at the data distribution~\citep{chen2024self} & target moves with $\theta$; fixed-point analysis (Sections~\ref{sec:data}--\ref{sec:dynamics}) \\
13 RepE & Euclidean, activation space & complement of the steered direction & directional ablation $h\mapsto h-vv^\top h$, an orthogonal projection~\citep{arditi2024refusal} & additive steering $h\mapsto h+\alpha v$ is a translation \\
14--16 RAG, Self-RAG/FLARE, search & --- & --- & --- & always: they change $\kappa$ or read new information (Section~\ref{sec:augmentation}) \\
21 Retrofitted recurrence & restricted kernel of the looped block & as row 1 & as row 1 for its training; the loop count is set by $\kappa$ & as row 1 \\
22 Scaffold self-modification & none & built from the current agent & --- & proposals come from the current $\kappa$; with acceptance relative to the parent, the target moves \\
\bottomrule
\end{tabularx}
\end{table*}

\begin{remark}[Geometries not adopted]
\label{rem:geometries}
Two alternatives are not used.
First, a global model in which each intervention is a bounded linear
operator on $\Hil$ holds only for the linearisations of
Remark~\ref{rem:linear} and Assumption~\ref{ass:kernel}, so linear
statements are made only there.
Second, Wasserstein geometry for DPO-type objectives: these are derived
from the KL-regularised objective, and their exact optimum is the KL
projection of Proposition~\ref{prop:iproj}.
Optimal transport is instead the native geometry of methods built on it,
such as AOT.
AOT casts alignment as making the reward distribution of
preferred outputs stochastically dominate that of dispreferred ones, and solves it as a one-dimensional transport
problem~\citep{melnyk2024distributional}.
Whether such objectives are metric projections in a Wasserstein space is
open; we make no claim.
\end{remark}

\subsection{The Order Gap: Why Training Order Matters}
\label{sec:projection:noncommute}

Consider two training interventions $a$ and $b$ on
$\theta\in\R^p$.
Intervention $i\in\{a,b\}$ runs the preconditioned gradient flow
$\dot\theta=V_i(\theta):=-P_i\nabla L_i(\theta)$ for time $t_i$, where
$L_i$ is its objective and $P_i\succeq 0$ is a fixed symmetric matrix
that selects and scales the trainable coordinates (a block selector for
an adapter or a prefix; the identity for full fine-tuning).
Write $\Phi_i^{t}$ for the flow map,
$g_i=\nabla L_i(\theta_0)$, and $H_i=\nabla^2L_i(\theta_0)$.

\begin{proposition}[Order gap: the training-order effect]
\label{prop:noncommute}
Let $L_a,L_b$ be four times continuously differentiable near
$\theta_0$.
Then, as $s,t\to0$,
\begin{equation}
  \Phi_b^{t}\!\circ\Phi_a^{s}(\theta_0)-\Phi_a^{s}\!\circ\Phi_b^{t}(\theta_0)
  \;=\; st\,[V_a,V_b](\theta_0)+O\bigl(st(s+t)\bigr),
  \label{eq:bracket}
\end{equation}
where the Lie bracket is
\begin{equation}
  [V_a,V_b](\theta_0)\;=\;P_bH_bP_a\,g_a\;-\;P_aH_aP_b\,g_b .
  \label{eq:bracketform}
\end{equation}
If $\theta\mapsto f_\theta\in\Hil$ is twice continuously differentiable
with derivative $J_0$ at $\theta_0$, the behavioural gap satisfies
\[
  \norm{f_{ba}-f_{ab}}_{\Hil}
  = st\,\norm{J_0[V_a,V_b](\theta_0)}_{\Hil}+O\bigl(st(s+t)\bigr),
\]
where $\theta_{ba}=\Phi_b^{t}\!\circ\Phi_a^{s}(\theta_0)$ denotes the
parameters after applying $a$ then $b$, $\theta_{ab}$ the reverse, and
$f_{ba},f_{ab}$ the corresponding logit functions.
\end{proposition}
\scopeline{two short stages of smooth losses, to leading order in
$st$.}{stages are long enough for higher-order trajectory terms to
dominate.
Empirically, bracket-based order prediction on Llama-3.2-1B falls from
$93.0\%$ at one step per domain to $65.3\%$ at
fifty~\citep{sweeney2026geometry}.
Proposition~\ref{prop:horizon} gives the gap at every horizon in the
kernel regime.}

The same expansion holds for one gradient step of each intervention with
step sizes $s$ and $t$.
Three consequences follow directly from~\eqref{eq:bracketform}.

\begin{enumerate}[leftmargin=*,itemsep=2pt]
  \item \emph{The gap is bilinear in the two magnitudes.} Doubling the
        duration of either stage doubles the leading term. A gap
        proportional to one magnitude alone holds only with the other
        fixed.
  \item \emph{Same objective, disjoint blocks.} If $L_a=L_b=L$ and
        $P_a,P_b$ select disjoint blocks $u,v$, then
        $[V_a,V_b]=(-H_{uv}g_v,\;H_{vu}g_u)$: the gap is the
        cross-block curvature applied to the gradients.
        Two adapters commute to leading order exactly when this term
        vanishes, for instance when their blocks do not interact
        ($H_{uv}=0$) or at a joint stationary point.
  \item \emph{Weight-space addition commutes; sequential training does
        not.} Merging two independently trained updates by addition, as
        in task arithmetic~\citep{ilharco2023editing}, is
        order-independent by construction. The bracket measures how far
        sequential training departs from that baseline.
\end{enumerate}

Order sensitivity has been measured for other intervention types:
\citet{kolbeinsson2025composable} define an order-sensitivity metric and
find that the outcome of composing editing, compression, and unlearning
depends on the order of application.
Compression is not a gradient flow, so Proposition~\ref{prop:noncommute}
does not cover that study; it covers the training interventions of
Table~\ref{tab:interventions}.

The bracket as the leading-order description of training order is not
ours.
\citet{rukhovich2025commute} use the Lie bracket of gradient vector
fields to identify regions of parameter space where changing the order
of two training domains benefits a target loss.
\citet{sweeney2026geometry} derive the same bracket criterion and test
it as a predictor of transfer order across domain adaptation,
instruction tuning, and DPO.
Its accuracy decays with the number of steps per domain, which that
paper attributes to higher-order trajectory effects that a predictor
fixed at $\theta_0$ does not capture.
\citet{sweeney2026commutator} read the bracket out through the logits
as per-token scores whose sum is the predicted gap.
\citet{chen2026freerecipe} argue that a recipe comparison is informative
only when the outcomes it compares differ by more than the noise of the comparison.
\citet{kelbel2026regret} certify the regret of an
ordering of many updates, with a swap effect that reduces to the bracket
at leading order.
Proposition~\ref{prop:noncommute} adds the preconditioner $P_i$, which
covers adapters, and the logit-space form of the gap.
Proposition~\ref{prop:horizon} below adds the long-horizon limit in the
kernel regime.

\begin{example}[LoRA and prefix tuning]
\label{ex:lora-prefix}
LoRA perturbs the query and value maps of an attention layer by a
low-rank term, $W_Q\mapsto W_Q+B_QA_Q$~\citep{hu2022lora}.
Prefix tuning adds trainable key and value vectors at each
layer~\citep{li2021prefix}.
The attention score between a token $x_i$ and a prefix key $k$ is
$x_i^\top(W_Q+B_QA_Q)^\top k/\sqrt{d}$, which is bilinear in the LoRA
update and the prefix.
The cross-block Hessian $H_{uv}$ is therefore generically non-zero, and
by consequence~2 the two orders differ at order $st$.
\end{example}

\begin{corollary}[Preferred order]
\label{cor:order}
Let $L_\star$ be a twice continuously differentiable evaluation loss.
Under the assumptions of Proposition~\ref{prop:noncommute},
\[
  L_\star(\theta_{ba})-L_\star(\theta_{ab})
  = st\,\ip{\nabla L_\star(\theta_0)}{[V_a,V_b](\theta_0)}
  +O\bigl(st(s+t)\bigr).
\]
A negative inner product favours $a$ before $b$.
Its evaluation needs three gradients and two Hessian--vector products
and no training run.
\end{corollary}

\begin{remark}[Reachable set under combined parametrisations]
\label{rem:rank}
To first order, the functions reachable by training two blocks lie in
the sum of the two tangent subspaces $J_0P_a\R^p+J_0P_b\R^p$.
Its dimension is at most the sum of the two dimensions, with equality when
they intersect trivially.
Combining adapters therefore never yields more first-order capacity
than the sum of the parts.
This is linear algebra and is not listed as a prediction.
\end{remark}

\paragraph{From short stages to converged stages.}
In the kernel regime the gap has a closed form at every horizon, and the
bracket and the commutator of two projections are its two limits.

\begin{proposition}[Order gap at every horizon, and forgetting]
\label{prop:horizon}
Let $a$ and $b$ satisfy Assumption~\ref{ass:kernel} with a common
linearisation, and let $c\in\mathcal{A}_a\cap\mathcal{A}_b$, a parameter
that fits both data sets.
For all $s,t\ge0$,
\begin{equation}
  \theta_{ba}-\theta_{ab}
  =\bigl(e^{-tG_b}e^{-sG_a}-e^{-sG_a}e^{-tG_b}\bigr)(\theta_0-c).
  \label{eq:horizon}
\end{equation}
\begin{enumerate}[leftmargin=*,itemsep=1pt,label=(\roman*)]
  \item As $s,t\to0$ the gap is
        $st\,(G_bG_a-G_aG_b)(\theta_0-c)+O(st(s+t))$, which equals
        $st\,[V_a,V_b](\theta_0)$ of~\eqref{eq:bracketform} for these
        losses.
  \item As $s,t\to\infty$ the gap converges to
        $(Q_bQ_a-Q_aQ_b)(\theta_0-c)$, the commutator of the projections
        of Proposition~\ref{prop:kernelproj}.
  \item The two stages commute for all $s,t\ge0$ and all $\theta_0$ if
        and only if $G_aG_b=G_bG_a$. Commutation at convergence,
        $Q_aQ_b=Q_bQ_a$, is strictly weaker.
  \item After converged training on $a$ and then $b$, the residual on
        $a$ is
        \begin{equation}
          J_a\theta_{ba}-b_a=-J_aQ_b(I-Q_a)(\theta_0-c)
          =-\bigl(J_aP_bJ_b^\top\bigr)K_b^{-1}r_b,
          \label{eq:forgetting}
        \end{equation}
        where $r_b$ is the residual on $b$ after training on $a$ and
        $J_aP_bJ_b^\top$ is the cross-task tangent kernel. For full
        fine-tuning ($P_a=P_b=I$) the residual vanishes for every
        $\theta_0$ if and only if $Q_aQ_b=Q_bQ_a$.
\end{enumerate}
\end{proposition}

The proposition joins the two halves of the earlier projection view.
For short stages the order gap is the bracket of
Proposition~\ref{prop:noncommute}.
For converged stages it is the failure of two projections to commute,
and in full fine-tuning that failure is exactly what makes sequential
training forget.
Equation~\eqref{eq:forgetting} is computable before the second stage is
run, from the empirical tangent kernel between the two data sets.

\begin{corollary}[Alternation converges to joint training]
\label{cor:alternate}
Under Proposition~\ref{prop:horizon} with $P_a=P_b=I$, alternating
converged stages, $\theta_{k+1}=\Pi_b\Pi_a(\theta_k)$, converge to the
Euclidean projection of $\theta_0$ onto
$\mathcal{A}_a\cap\mathcal{A}_b$.
This is the limit of converged joint training on both data sets from
$\theta_0$.
The error operator satisfies
\[
  \bigl\|\bigl((I-Q_b)(I-Q_a)\bigr)^k-(I-Q_{ab})\bigr\|=c_{ab}^{\,2k-1},
\]
where $Q_{ab}$ is the orthogonal projector onto
$\rng J_a^\top+\rng J_b^\top$ and $c_{ab}$ is the cosine of the
Friedrichs angle between $\rng J_a^\top$ and $\rng J_b^\top$.
\end{corollary}

Convergence is von Neumann's alternating-projection
theorem~\citep{vonneumann1950functional}, and the rate with equality is
due to \citet{kayalar1988error}~\citep[see also][]{deutsch2001best}.
The angle between the null spaces, onto which the iteration projects,
equals the angle between the row spaces by Friedrichs angle
duality~\citep{bauschke2026friedrichs}.
\citet{evron2022catastrophic} use the correspondence between sequential
linear regression and alternating projections to obtain exact
expressions and worst-case bounds for forgetting.
What the corollary and Proposition~\ref{prop:horizon} add is the
identification of the angle and the forgetting term with the tangent features of two post-training data sets.
They also add the preconditioned case that covers adapters, and the
place of both in the same family as the
short-horizon bracket.

\paragraph{Scope.}
Proposition~\ref{prop:noncommute} is a short-horizon result.
Long training runs leave the regime in which the leading term dominates.
Proposition~\ref{prop:horizon} covers every horizon, but only under the
neural-tangent linearisation~\citep{jacot2018ntk,lee2019wide}, which is
exact only in the infinite-width limit and empirical
elsewhere~\citep{malladi2023kernel}.
Outside that regime we make no statement about the gap after many
epochs.

\section{Self-Training: Self-Generated Data as an Endogenous Operator}
\label{sec:data}

This section and the next form the second component.
We use \emph{self-training} for any intervention whose training data has
a distribution that depends on the current model: data the model
generates and a filter selects, as in rejection sampling, STaR, SPIN,
constitutional AI, and reinforcement learning against a verifier
(cycle~1); data gathered from the deployed model, as in iterated RLHF
(cycle~2); and the model's own votes at test time (cycle~4).
This is broader than the semi-supervised sense of the word, in which a
model is retrained on its own pseudo-labels, and contains it.

\subsection{Repeated Risk Minimisation on Model-Dependent Data}

In the pipeline account, data exists before training and does not change.
For the endogenous rows of Table~\ref{tab:interventions} the training
measure is a function $\mu(\theta)$ of the current parameters, and an
iterated procedure computes
\begin{equation}
  \theta_{t+1}\in\arg\min_{\theta}\;
  \E_{z\sim\mu(\theta_t)}\bigl[\ell(z;\theta)\bigr].
  \label{eq:endogenous}
\end{equation}
A fixed point of~\eqref{eq:endogenous} is a parameter that is optimal
for the data it induces.
This is the setting of performative prediction, where
\eqref{eq:endogenous} is called repeated risk minimisation and its fixed
points performatively stable~\citep{perdomo2020performative}.
The central result of that work applies verbatim.
If $\ell$ is
$\gamma$-strongly convex in $\theta$ and jointly smooth with constant
$L_s$, and $\mu(\cdot)$ is $\varepsilon$-Lipschitz in Wasserstein-1
distance, then~\eqref{eq:endogenous} contracts at rate
$\varepsilon L_s/\gamma$ and converges to a unique stable point when
$\varepsilon<\gamma/L_s$.

Two caveats limit what can be imported.
Strong convexity in $\theta$ fails for neural networks, so the global
statement does not transfer; Theorem~\ref{thm:kl} gives a local analogue
in which the KL penalty supplies the curvature.
And a stable point of~\eqref{eq:endogenous} is not a minimiser of
$\theta\mapsto\E_{z\sim\mu(\theta)}[\ell(z;\theta)]$, which accounts for the dependence of the data on $\theta$.
The two differ in general, and
choosing the data constructor to optimise the latter is a bilevel
problem (OQ2).

Not every $\theta$-dependent selection is a loop.
LESS~\citep{xia2024less} ranks candidate examples by the similarity of
their gradient features to those of a target task, computed once from a
warmed-up model; it reads $\Th$ and writes $\Da$ a single time.
Influence functions~\citep{koh2017influence} quantify the same
$\Da\to\Th$ edge to first order.
Dataset distillation~\citep{zhao2021dataset} replaces $\mu$ by a small
synthetic measure chosen to induce approximately the same update, and
pruning by a data-quality metric can beat power-law scaling in data
size~\citep{sorscher2022pruning}.
All four act on one edge; a loop requires the return edge as well.

\subsection{Iterated Filtering Is an Exponential Tilt}

Rejection-sampling fine-tuning samples from the current model, keeps the
outputs that pass a check, and fine-tunes on
them~\citep{yuan2023scaling}; STaR does the same for rationales, keeping
those that reach the labelled answer~\citep{zelikman2022star}.
We analyse an idealised iteration.

\begin{assumption}[Exact imitation]
\label{ass:imitation}
Fix a prompt $x$ and suppress it.
A verifier accepts output $y$ with probability $w(y)\in[0,1]$, the same
in every round, and $\E_{\pi_0}[w]>0$.
After each round the fine-tuned policy equals the distribution of
accepted samples: $\pi_{t+1}(y)=\pi_t(y)\,w(y)/\E_{\pi_t}[w]$.
\end{assumption}

Assumption~\ref{ass:imitation} removes finite-sample and optimisation
error; it isolates what filtering does in the limit of perfect training.

\begin{proposition}[Iterated filtering sharpens the base policy]
\label{prop:filter}
Under Assumption~\ref{ass:imitation}, for integers $t\geq 0$ with $w^0=1$:
\begin{enumerate}[leftmargin=*,itemsep=1pt,label=(\roman*)]
  \item $\pi_t\propto\pi_0\,w^{t}$. For $t\geq1$ this is the tilt
        in~\eqref{eq:tilt} with $r=\log w$ and $\beta=1/t$ on $\{w>0\}$,
        with zero mass elsewhere.
  \item The acceptance rate $\alpha_t=\E_{\pi_t}[w]$ is non-decreasing.
  \item $\KL(\pi_t\|\pi_0)$ is non-decreasing.
  \item If $w\equiv p$ on a set $G$ and $w\equiv q$ on a set $B$ with
        $q>0$ and $\pi_0(B)>0$, then
        $\dfrac{\pi_t(G)}{\pi_t(B)}=\Bigl(\dfrac{p}{q}\Bigr)^{t}\dfrac{\pi_0(G)}{\pi_0(B)}$.
  \item The Shannon entropy $H(\pi_t)$ need not be monotone.
  \item For every $E\subseteq\Y$, $\pi_t(E)\le\alpha_0^{-t}\,\pi_0(E)$,
        and the support of $\pi_t$ is contained in that of $\pi_0$.
\end{enumerate}
\end{proposition}
\scopeline{each prompt is treated separately, the trained policy
imitates the filtered distribution exactly, and the verifier is fixed
(Assumption~\ref{ass:imitation}).}{prompts share parameters, so that
training on one moves the policy on others (Section~\ref{sec:data:shared});
samples are finite (Remark~\ref{rem:collapse}); or the verifier is
learned and drifts with the policy.}

Part~(i) puts filtering and KL-regularised preference optimisation in
one family: the round count plays the role of inverse temperature, and
iterated filtering has no anchor, as in
Corollary~\ref{cor:erosion}.
Part~(v) corrects a common expectation.
If $\pi_0$ places mass $0.9$ on one output with low acceptance
probability and spreads the rest evenly over a hundred outputs that are
always accepted, filtering moves mass from the single output to the
hundred, and entropy rises.
The quantities that are monotone are the divergence from the starting
policy and the acceptance rate.
Part~(vi) is the filtering form of Corollary~\ref{cor:amplification}.

\paragraph{Relation to prior results.}
Part~(i) is elementary and is not new in kind.
For generative models retrained on curated samples,
\citet{ferbach2024curated} prove that when curation follows a reward
model the expected reward of the retraining loop is maximised and its variance vanishes.
They also prove that re-injecting real data stabilises the loop, and
observe that the procedure amplifies the biases of the reward
model.
Their curation rule, a choice among several samples, is more general
than a per-sample acceptance probability.
Proposition~\ref{prop:filter} is the exact-imitation special case stated
for language-model self-training.
What it adds is the identification with the KL-regularised family
through $\beta=1/t$, the monotone quantities (ii)--(iii), the entropy
counterexample, and the bound~(vi).

\paragraph{Verifiers as filters.}
Reinforcement learning with verifiable rewards scores the policy's own
samples with an automatic checker and reinforces those that pass.
In the exact-imitation model, a perfect checker conditions the policy
on correctness in a single round whenever the initial probability of
a correct answer is positive. An imperfect checker with a positive
false-acceptance rate yields the finite odds multiplier below.
Test-time reinforcement learning replaces the checker with agreement
with the majority answer among the model's own samples.
The two cases differ in what the verifier knows: a checker supplies information about the answer from outside the model, a majority vote
does not (Proposition~\ref{prop:ceiling}).

\begin{corollary}[Verifier likelihood-ratio threshold: the generation--verification gap]
\label{cor:verifier}
Let $G$ be the correct outputs and $B$ the incorrect ones, and let the
verifier accept a correct output with probability $p$ and an incorrect
one with probability $q>0$. Suppose $0<\pi_0(G)<1$.
Under Assumption~\ref{ass:imitation} the odds of a correct output are
multiplied by $p/q$ in each round. Accuracy increases in the first
round exactly when $p>q$. For $0<p<q$ the odds decay geometrically,
and for $p=0$ the first round eliminates all correct outputs.
\end{corollary}

For STaR, $q>0$ arises from rationales that reach the right answer by
wrong reasoning.
For a learned verifier, $p/q$ is its likelihood ratio on the model's
own samples, which can fall below one on inputs far from the verifier's training data.
Self-training on such inputs then makes the model worse
while its acceptance rate rises.
The corollary is a per-prompt form of the generation--verification gap
that \citet{song2025mind} identify as governing self-improvement.

\begin{remark}[What the idealisation omits]
\label{rem:collapse}
With finite samples, each round also loses low-probability outputs to
sampling error, and the losses compound.
This is the mechanism of model collapse under recursive training on
generated data~\citep{shumailov2024collapse}; conditions under which
retraining on a mixture of real and generated data remains stable are
given by \citet{bertrand2024stability}.
Proposition~\ref{prop:filter} describes the drift of the mean; these
works describe the loss of the tails.
Both act in the same cycle.
\citet{zenil2026limits} proves that recursive self-training degenerates
when the proportion of exogenous signal vanishes, with entropy decaying
monotonically through finite-sample effects.
Proposition~\ref{prop:filter}(v), that entropy need not decrease, does not
contradict this: it assumes exact imitation, so no sampling error
accrues, and a verifier fixed across rounds, which is a persistent
exogenous signal.
The counterexample therefore places entropy decay in finite sampling and
vanishing grounding, not in filtering as such.
The sharpening analysis of \citet{huang2025sharpening}, in which a model
used as its own verifier concentrates mass on high-quality outputs, is
the closest precedent for Proposition~\ref{prop:filter}(i).
Protocols also differ in anchoring.
STaR restarts fine-tuning from the
base model in each round, and SPIN~\citep{chen2024self} trains the model
to prefer human responses over those of its previous iterate.
Its authors show that this construction is at its optimum only when the model
distribution matches the data distribution.
SPIN's feedback is therefore restoring, in the sense of
Remark~\ref{rem:reanchor}.
\end{remark}

\subsection{Beyond the Per-Prompt Analysis: Shared Parameters}
\label{sec:data:shared}

Lemma~\ref{lem:tilt}, Corollary~\ref{cor:amplification}, and
Proposition~\ref{prop:filter} treat each prompt separately: the policy
on a prompt is tilted by the verifier's verdicts on that prompt alone.
This is the most consequential idealisation in the self-training
results.
A network shares its parameters across prompts, and an update driven by
one prompt moves the policy on others.

\paragraph{What the per-prompt results cannot explain.}
Two observations illustrate the limits of the idealisation.
Test-time reinforcement learning with a majority-vote reward raises
accuracy above the model's own initial majority-vote
accuracy~\citep{zuo2025ttrl}.
A per-prompt tilt by that reward concentrates mass on each prompt's
current majority answer, so it cannot change which answer is the
majority on any prompt, and majority-vote accuracy stays where it
began.
Base models also overtake RL-trained models in pass@$k$ at large
$k$~\citep{yue2025rlvr}.
Under the assumptions of Corollary~\ref{cor:verifier} with $p>q$,
the pass probability $1-(1-\pi_t(G))^k$ for $k$ independent samples
cannot decrease on any prompt. A crossover in average pass@$k$ on
the same prompts therefore indicates a departure from these assumptions.
Finite sampling, imperfect optimisation and cross-prompt transfer
are possible causes.

\paragraph{A mechanism for interaction across prompts.}
To first order, a gradient step on prompt $x$ changes the logits at
prompt $x'$ through the cross-prompt tangent kernel in
Assumption~\ref{ass:kernel}. Its off-diagonal terms can transfer a
procedure between prompts or reduce the mass assigned to correct outputs.
The two observations alone do not identify the mechanism.
\citet{ding2026collective} models the collapse of label-free RLVR as a
collective instability of prompts that share parameters, a coupling of
this kind.
A multi-prompt form of Proposition~\ref{prop:filter} and of
Theorem~\ref{thm:kl} would replace the per-prompt tilt by an operator on
the whole policy acting through the tangent kernel.
We do not have it, and list it under OQ6.

\section{Self-Training Loops: Reward Over-Optimisation and Loop Instability}
\label{sec:dynamics}

Reward over-optimisation and loop divergence are often discussed as one
phenomenon.
They are different.
The first occurs with a fixed reward model and involves no cycle; the
second is a property of a cycle and can occur with a perfect reward
model.
Both occur in iterated self-training, where each round optimises a proxy
and the rounds form a loop; separating them says which remedy applies.

\subsection{Open Loop: Proxy Error Grows with Distance}

Let $r$ be the true reward, $\hat r$ a learned proxy,
$e=|\hat r-r|\le e_{\max}$, and
$\varepsilon_0=\E_{x\sim P_\X,\,y\sim\pi_0}[e]$ the proxy error on the
reference policy.
Write $J(\pi)=\E[r]$ and $\hat J(\pi)=\E[\hat r]$ for the true and proxy
values of $\pi$, and $d(\pi)=\sqrt{D(\pi\|\pi_0)}$.

\begin{proposition}[Proxy trust region: a bound on reward over-optimisation]
\label{prop:proxy}
For every policy $\pi$,
\[
  J(\pi)-J(\pi_0)\;\ge\;\bigl[\hat J(\pi)-\hat J(\pi_0)\bigr]
  \;-\;2\varepsilon_0\;-\;\frac{e_{\max}}{\sqrt2}\,d(\pi).
\]
\end{proposition}

The proxy gain is guaranteed to be real only while it exceeds a penalty
linear in $d$.
Along the tilt family of Lemma~\ref{lem:tilt}, a second-order expansion
gives $\hat J(\pi_\beta)-\hat J(\pi_0)=\sqrt2\,\bar\sigma\,d+O(d^2)$,
where $\bar\sigma^2=\E_x\Var_{\pi_0}(\hat r\mid x)$.
The guaranteed true gain is then
$d\,(\sqrt2\,\bar\sigma-e_{\max}/\sqrt2)-2\varepsilon_0$ to leading
order: positive only if the proxy's spread on the reference exceeds half
its worst-case error.

This is consistent with the measurements of \citet{gao2022scaling}, who
optimise against a fixed proxy and fit the gold reward as a function of
the same variable $d=\sqrt{\KL}$.
They obtain $d(\alpha-\beta d)$ for
best-of-$n$ sampling and $d(\alpha-\beta\log d)$ for reinforcement
learning.
Proposition~\ref{prop:proxy} is a worst-case bound and does not derive
those forms; it explains why $d$ is the natural coordinate and why the
bound is affine in it. In particular, $d\log d$ is
not linear near zero.
The same authors report that, in their setup, adding a KL penalty did
not measurably improve the gold-reward frontier at a given KL, a result
they flag as sensitive to hyper-parameters.
That observation fits the open-loop interpretation: the relevant quantity is how far
the policy has moved, and a penalty and early stopping are two ways of
limiting the same distance.

\subsection{Closed Loop: Stability of an Anchored Cycle}

Now let the training signal itself depend on the current policy, as in
Cycles~1 and~2.
In round $t+1$ the system solves
\begin{equation}
  \theta_{t+1}\in\argmax_{\theta}\;
  \bigl\{\mathcal{R}(\theta;\theta_t)-\beta\,D(\pi_\theta\|\pi_{\theta_0})\bigr\},
  \label{eq:loop}
\end{equation}
where $\mathcal{R}(\theta;\theta')$ is the objective built from data or
rewards generated under $\theta'$, and the penalty is anchored at a
fixed reference $\theta_0$.

\begin{assumption}[Local quadratic loop model]
\label{ass:quadratic}
With $\delta=\theta-\theta_0$ and $\delta'=\theta'-\theta_0$, near
$\theta_0$,
\[
  \mathcal{R}(\theta;\theta')=c(\delta')+\ip{g_0+A\delta'}{\delta}
  -\tfrac12\ip{\delta}{H\delta},
  \qquad
  D(\pi_\theta\|\pi_{\theta_0})=\tfrac12\ip{\delta}{F\delta},
\]
with $H\succeq0$ symmetric and $F$ the Fisher information at
$\theta_0$.
$\mathcal{R}$ depends on $\theta$ and $\theta'$ only through the
policies they induce. For a singular $F$, we restrict the quadratic
model and both displacements to the nonzero identifiable subspace
$\mathcal{W}=\rng(F)$, projecting $g_0$, $A$ and $H$ onto that
subspace.
\end{assumption}

The matrix $A=\partial^2\mathcal{R}/\partial\theta\,\partial\theta'$ is
the \emph{feedback Jacobian}: it measures how the gradient of the
training signal moves when the data-generating policy moves.
For exogenous data $A=0$.

The Fisher matrix of an over-parameterised network is highly
degenerate~\citep{karakida2019universal}, so $F^{-1}$ does not exist in
raw parameters.
This restriction is explicit because first-order insensitivity along
$\nul(F)$ alone does not rule out second-order curvature there.
All matrices below are restricted to $\mathcal{W}$, on which
$F\succ0$; in raw coordinates, read $F^{-1}$ as the pseudo-inverse
$F^{+}$ and $\lmin(F)$ as the smallest non-zero eigenvalue.

Two forces act on each round.
Each round moves the policy in the direction its own data now favour,
and the anchor pulls it back toward the reference.
The loop converges if, in every direction, the pull of the anchor,
measured in the Fisher geometry, is stronger than the push of the
feedback.

\begin{theorem}[Stability of a KL-anchored self-improvement loop]
\label{thm:kl}
Under Assumption~\ref{ass:quadratic}, the iteration~\eqref{eq:loop} is
\[
  \delta_{t+1}=M_\beta\,\delta_t+(\beta F+H)^{-1}g_0,
  \qquad M_\beta=(\beta F+H)^{-1}A .
\]
\begin{enumerate}[leftmargin=*,itemsep=1pt,label=(\roman*)]
  \item It converges for every $g_0$ and $\delta_0$ if and only if the
        spectral radius $\rho(M_\beta)<1$. The limit is then
        $\delta^\star=(\beta F+H-A)^{-1}g_0$.
  \item If $H=0$, convergence for every $g_0,\delta_0$ holds if and
        only if $\beta>\beta^\star:=\rho(F^{-1}A)$. The asymptotic
        factor $\lim_{t\to\infty}\norm{M_\beta^t}_2^{1/t}$ equals
        $\beta^\star/\beta$.
  \item A sufficient condition is
        $\beta>\pos{\norm{A}_2-\lmin(H)}/\lmin(F)$.
  \item When $\rho(M_\beta)<1$, the closed-loop displacement is
        $\delta^\star=(I-M_\beta)^{-1}\delta_{\mathrm{open}}$, where
        $\delta_{\mathrm{open}}=(\beta F+H)^{-1}g_0$ is the displacement
        with the feedback removed. If $\norm{M_\beta}_2<1$ then
        $\norm{\delta^\star}\le\norm{\delta_{\mathrm{open}}}/(1-\norm{M_\beta}_2)$.
\end{enumerate}
\end{theorem}
\scopeline{a quadratic model of the round objective near the reference,
exact solution of each round, and a reference that stays fixed
(Assumption~\ref{ass:quadratic}).}{the iterate leaves the neighbourhood
of the reference, where only global results apply (OQ1); rounds are
solved from finite samples, the regime of \citet{zenil2026limits}; or
the reference is reset each round (Remark~\ref{rem:reanchor}).}

\begin{remark}[Loop gain]
\label{rem:gain}
$M_\beta$ factors along the cycle: $A$ is the gain of the
data-construction edge and $(\beta F+H)^{-1}$ the gain of the training
edge.
Part~(iii) is the small-gain condition of nonlinear
control~\citep{khalil2002nonlinear}: the product of the edge gains is
below one.
It is also the local form of the contraction condition of
\citet{perdomo2020performative}, with $\norm{A}_2$ in the role of
sensitivity times smoothness and $\beta\lmin(F)+\lmin(H)$ in the role of
strong convexity.
Part~(ii) is sharper, because it uses the spectral radius and not a
norm; the bound in~(iii) is typically loose because $\lmin(F)$ on
$\mathcal{W}$ is small.
Part~(iv) is a quantitative form of amplification: near the threshold a
loop moves the policy much further than one round would.
In policy space, \citet{chen2026sampling} reach the qualitative
conclusion that anchoring to a fixed reference stabilises iterative
alignment, and \citet{fu2026selfrewarding} show that self-rewarding
iterations contract; the theorem is the parameter-space form with the
Fisher anchor.
\end{remark}

\begin{remark}[Relation to elastic weight consolidation]
\label{rem:ewc}
The anchor term $\tfrac{\beta}{2}\ip{\delta}{F\delta}$ is the quadratic
penalty of elastic weight consolidation~\citep{kirkpatrick2017overcoming},
with the full Fisher matrix in place of its diagonal.
That penalty was introduced against catastrophic
forgetting~\citep{mccloskey1989catastrophic,goodfellow2013empirical}: it
slows learning along directions that carry information about a previous
task.
Theorem~\ref{thm:kl} gives the same term a second role.
In an anchored loop it supplies the curvature that keeps the loop gain
below one, and it does so most strongly along the same informative
directions.
\end{remark}

\paragraph{Inner loops and the anchor.}
A looped model computes its policy through an inner iteration
(Remark~\ref{rem:timescales}).
One might expect, as for deep equilibrium models, that an inner map close
to non-contraction should destabilise an outer self-training loop.
Under a KL anchor it does not.

\begin{proposition}[Inner computation, including looped depth, leaves the KL threshold unchanged]
\label{prop:innerloop}
Let Assumption~\ref{ass:quadratic} hold with $H=0$, and let the policy
depend on $\theta$ only through a state $z=Z(\theta)\in\R^m$ (the output of any inner computation, such as $K$ iterations of a looped block or its fixed point), with $S=DZ(\theta_0)$ of full row rank.
Let $G\succ0$ be the Fisher information of the policy with respect to
$z$, and $B$ the feedback Jacobian of the round objective with respect to
$(z,z')$.
\begin{enumerate}[leftmargin=*,itemsep=1pt,label=(\roman*)]
  \item $F=S^\top GS$, $A=S^\top BS$, and
        $\beta^\star=\rho(F^{+}A)=\rho(G^{-1}B)$. The KL-anchored threshold
        is independent of $S$ for fixed $G$ and $B$. Changing loop
        depth can still change the threshold through $G$ or $B$.
  \item If the anchor is replaced by the parameter-space penalty
        $\tfrac{\beta}{2}\norm{\theta-\theta_0}^2$, the loop converges
        for every initial displacement and forcing if and only if $\beta>\rho(A)=\rho(S^\top BS)$. If $z$ is the fixed
        point of $z=f(z,\theta)$ with $\norm{\partial_zf}_2\le L<1$ there,
        then $S=(I-\partial_zf)^{-1}\partial_\theta f$ and
        $\rho(A)\le\norm{B}_2\norm{\partial_\theta f}_2^2/(1-L)^2$; when
        $\partial_zf=LI$ the threshold equals
        $\rho\bigl(B\,\partial_\theta f\,\partial_\theta f^\top\bigr)/(1-L)^2$.
\end{enumerate}
\end{proposition}
\scopeline{a KL anchor, and a policy that depends on the parameters
only through the inner state, with a Jacobian of full row
rank.}{the anchor is a parameter-space penalty, such as weight decay
toward the reference or diagonal-Fisher EWC, for which the threshold
can grow as $(1-L)^{-2}$ (part~(ii)); or the inner map is not
contractive at its fixed point.}

Part~(i) is the reparametrisation invariance of Fisher
geometry~\citep{amari1998natural} applied to depth: the threshold is a
property of the policy and the round objective, not of the computation
that produces the policy.
Part~(ii) shows where the expectation from equilibrium models is right.
Anchors measured in parameters, such as weight decay toward $\theta_0$ or a diagonal approximation to the Fisher penalty, are not invariant, and
their threshold can grow as $(1-L)^{-2}$.
The full-Fisher penalty of Remark~\ref{rem:ewc} coincides with the KL
anchor to second order and inherits the invariance.
Two limits apply.
With $H\neq0$ the curvature of $Z$ enters $H$ and the invariance is lost.
And $S$ has full row rank only when there are at least as many parameters as
coordinates of $z$ that the policy reads, across all prompts in the loop.

\begin{remark}[Re-anchored loops]
\label{rem:reanchor}
If the penalty is taken relative to the previous iterate, the update
with $H=0$ becomes
$\delta_{t+1}=\delta_t+(\beta F)^{-1}(g_0+A\delta_t)$.
With exogenous signal ($A=0$) the iterates drift linearly without
bound, which is the dynamic form of Corollary~\ref{cor:erosion}.
A fixed point requires $g_0+A\delta=0$ to be solvable, and it is stable
only if the feedback is restoring, that is, if the eigenvalues of
$F^{-1}A$ have negative real part, and $\beta$ is large enough.
An anchored loop can be stabilised by the penalty alone; a re-anchored
loop cannot.
The comparison has an empirical counterpart in iterated RLHF.
\citet{wolf2025iterated} find that re-initialising each round from the
base policy is robust but limits how far optimisation can go, and that
other initialisation strategies often fail to recover from early
over-optimisation.
\end{remark}

\begin{remark}[Estimating $\beta^\star$]
\label{rem:estimate}
Products $Fv$ are available from sampled score gradients.
A product $Av$ is a finite difference of the training-signal gradient
between data generated under $\theta_0$ and under $\theta_0+hv$, which
costs one extra data-construction pass per probe.
$\rho(F^{+}A)$ then follows by power iteration with conjugate-gradient
solves.
The cost is moderate when $\theta$ is restricted to an adapter subspace,
where $F$ has low dimension.
This estimate has not been validated against training runs (P5).
\end{remark}

\section{Inference: Retrieval, Search, and Test-Time Compute}
\label{sec:augmentation}

This section and the next form the third component: interventions that
write the inference configuration $\In$, leave the weights fixed, and are
paid on every query.

\subsection{Decomposing Retrieval Augmentation}

A retrieval-augmented system applies three maps: a \emph{selector} $S$
that decides whether to retrieve, a \emph{retriever} $R$ that returns
context from the store, and a \emph{fusion} map $F$ that conditions
generation on the context.
Methods differ mainly in $S$ (Table~\ref{tab:augmentation}).
RAG always retrieves~\citep{lewis2020retrieval}.
FLARE retrieves when the confidence of the upcoming tokens falls below a
threshold~\citep{jiang2023flare}.
Self-RAG trains the generator to emit reflection tokens that request
retrieval and grade the result~\citep{asai2024selfrag}; it therefore
also writes~$\Th$.

\begin{table}[htbp]
\centering
\caption{Retrieval augmentation as selector $S$, retriever $R$, fusion $F$.}
\label{tab:augmentation}
\footnotesize
\renewcommand{\arraystretch}{1.2}
\begin{tabularx}{\columnwidth}{lXll}
\toprule
\textbf{Method} & \textbf{Selector $S$} & \textbf{$R$} & \textbf{$F$}\\
\midrule
RAG        & constant (always retrieve)          & dense & context in input \\
FLARE      & threshold on token confidence       & any   & context in input \\
Self-RAG   & learned (reflection tokens)         & any   & context in input, graded \\
\bottomrule
\end{tabularx}
\end{table}

\subsection{When Selective Retrieval Helps}

Let $u$ be a bounded utility, $U_1(x)$ the expected utility at prompt
$x$ when the system retrieves and fuses, $U_0(x)$ the expected utility
closed-book, $\Delta(x)=U_1(x)-U_0(x)$ the \emph{value of retrieval},
and $\lambda\ge0$ the cost of a retrieval in utility units.
A selector is a measurable $S:\X\to\{0,1\}$ with value
$\mathcal{V}(S)=\E\bigl[U_0(X)+S(X)(\Delta(X)-\lambda)\bigr]$.

\begin{proposition}[Selective retrieval]
\label{prop:voi}
\begin{enumerate}[leftmargin=*,itemsep=1pt,label=(\roman*)]
  \item The optimal selector is $S^\star(x)=\mathbf{1}\{\Delta(x)>\lambda\}$, and
  \[
    \mathcal{V}(S^\star)-\mathcal{V}(\text{always})=\E\bigl[\pos{\lambda-\Delta(X)}\bigr],
    \qquad
    \mathcal{V}(S^\star)-\mathcal{V}(\text{never})=\E\bigl[\pos{\Delta(X)-\lambda}\bigr].
  \]
  \item If $u$ is the log score and both the closed-book predictor and
        the fusion map are Bayes-optimal, then
        $\Delta(x)=I(Y;C\mid X=x)\ge0$, where $C$ is the retrieved
        context.
\end{enumerate}
\end{proposition}

Part~(i) is the threshold rule of information value
theory~\citep{howard1966information}.
Part~(ii) locates the benefit of selection.
With an ideal reader, retrieval never hurts, and always retrieving is
optimal whenever retrieval is free.
Selective retrieval can beat unconditional retrieval for exactly two
reasons: retrieval has a cost, or the reader is not Bayes-optimal and
some contexts lower its utility ($\Delta(x)<0$).
The second is observed in practice; irrelevant passages can reduce the
accuracy of retrieval-augmented models~\citep{yoran2024making}.
A confidence threshold as in FLARE is a plug-in estimate of the event
$\{\Delta(x)>\lambda\}$ under the premise that the value of retrieval
falls as confidence rises.

\begin{remark}[Attribution]
\label{rem:attribution}
The decomposition supports a diagnostic order.
A failure with $\Delta(x)<0$ despite a relevant passage is a fusion
failure; a failure with an irrelevant passage is a retriever failure;
a failure where retrieval was skipped although $\Delta(x)>\lambda$ is a
selector failure.
The three can be separated by replacing one map at a time with an
oracle.
\end{remark}

\subsection{A Ceiling on Closed-Book Inference-Time Compute}

Chain-of-thought prompting~\citep{wei2022chain} and verifier-guided
search~\citep{lightman2023prm,snell2024scaling} spend computation at
inference without changing $\theta$.
Intuitively, longer reasoning can retrieve information already held in the weights, and new information has to come from outside.
Let $(X,Y)$ be a query and its correct answer and $\theta_0$ the
weights, all defined on one probability space that includes the
randomness of the world and of training.
A \emph{closed-book} inference procedure outputs
$\hat Y=\mathsf{A}(\theta_0,X,\omega)$, where the procedure and its
internal randomness $\omega$ are independent of $Y$ given
$(\theta_0,X)$.

\begin{proposition}[Information ceiling on closed-book test-time compute]
\label{prop:ceiling}
For every closed-book inference procedure, whatever its compute budget,
\[
  I(Y;\hat Y\mid X)\;\le\;I(Y;\theta_0\mid X).
\]
If $\Y$ is finite, the error probability satisfies
$\Pr[\hat Y\neq Y]\ge\bigl(H(Y\mid\theta_0,X)-\log 2\bigr)/\log|\Y|$.
If the procedure may also read a store $\mu$, the bound becomes
$I(Y;\hat Y\mid X)\le I(Y;\theta_0,\mu\mid X)$.
\end{proposition}
\scopeline{the procedure is closed-book: it reads only the weights,
the prompt, and, in the last statement, a fixed store.}{the procedure
receives any signal correlated with the answer from outside, such as
tool output, an external verifier, or the environment.
The bound is information-theoretic and does not say how cheaply the
information in the weights can be extracted.}

The proposition is the data-processing inequality.
It says that search reorganises what the weights contain and cannot add
to it, and that retrieval raises the ceiling by
$I(Y;\mu\mid\theta_0,X)$, which is why augmentation and inference
compute are separate coordinates in Section~\ref{sec:compute}.
The bound is information-theoretic.
Information present in $\theta_0$ may be computationally hard to
extract, and the practical ceiling for a given budget lies below it; inference-time compute can close part of the gap between the two.

\begin{remark}[Which recent methods are closed-book]
\label{rem:closedbook}
Test-time training on the query, and test-time reinforcement learning on
unlabelled prompts, compute a function of $\theta_0$ and the test
prompts; with $X$ read as the set of test prompts the bound applies to
them.
Training against an external checker does not satisfy the premise: the
checker supplies information about $Y$, and the bound becomes
$I(Y;\theta_0,\text{checker}\mid X)$.
Distillation from another model likewise reads a second set of
parameters.
The ceiling therefore distinguishes methods that reorganise what a model
holds from methods that add to it.
\end{remark}

\section{Test-Time and Training Compute: The Compute-Interaction Vector}
\label{sec:compute}

Inference is paid per query and training once; this section puts both in
one vector and derives when to move capability from one to the other.

We replace the scalar ``post-training fraction'' with
\begin{equation}
  \cvec=(c_{\mathrm{pre}},\;c_{\mathrm{ft}},\;c_{\mathrm{pref}},\;
         c_{\mathrm{aug}},\;c_{\mathrm{infer}})\in\R^5_+ .
  \label{eq:cvec}
\end{equation}
The first three coordinates are one-time costs in FLOPs: pre-training,
supervised fine-tuning, and preference optimisation, each including the
cost of constructing its data.
The last two are per-query costs in FLOPs per query: retrieval and
context processing; and reasoning tokens, search width, verifier calls,
and any test-time parameter updates.
The units differ, and the difference is the point.
For a deployment that serves $Q$ queries,
\begin{equation}
  C_{\mathrm{tot}}(\cvec;Q)=c_{\mathrm{pre}}+c_{\mathrm{ft}}+c_{\mathrm{pref}}
  +Q\,(c_{\mathrm{aug}}+c_{\mathrm{infer}}).
  \label{eq:ctot}
\end{equation}

\paragraph{Amortisation.}
Suppose two configurations reach the same performance, and the first
spends $\Delta_{\mathrm{train}}>0$ more one-time compute and
$\Delta_{\mathrm{query}}>0$ less per query.
By~\eqref{eq:ctot} the first is cheaper if and only if
$Q>Q^\star=\Delta_{\mathrm{train}}/\Delta_{\mathrm{query}}$.
Whether to distil search into weights, or to fine-tune in place of
retrieving, is therefore a function of deployment volume and cannot be
read from a scalar allocation.
Reasoning distillation is this trade made explicit: an RL-trained
reasoner is distilled into smaller models that answer at lower per-query
cost~\citep{guo2025deepseek}.
The dependence on volume is observed: the comparison between test-time compute
and a larger pre-trained model in \citet{snell2024scaling} changes with
the ratio of inference tokens to pre-training tokens.

\paragraph{Regimes.}
Each coordinate has its own functional form.
$c_{\mathrm{pre}}$ follows~\eqref{eq:pl}.
For fine-tuning we adopt:

\begin{hypothesis}[Log-saturating specification]
\label{hyp:qs}
Above the capability threshold of the base model, the performance gain
from supervised fine-tuning is
$\Delta P\approx\kappa\log(1+n_{\mathrm{eff}}/n_0)$, where
$n_{\mathrm{eff}}$ is the number of examples weighted by quality and
$\kappa$ decreases with the quality of pre-training.
\end{hypothesis}

\ref{hyp:qs} summarises the log-linear relation and the smaller gains
for stronger models reported by \citet{yuan2023scaling} and the
sample-efficiency of curated data in \citet{zhou2023lima}.
It is an empirical regularity, not a derived law, and its dependence on
quality has not been measured directly.
The inference coordinate is bounded by Proposition~\ref{prop:ceiling},
and the augmentation coordinate raises that bound.

\paragraph{What the vector does not claim.}
Published frontiers each vary one or two coordinates with the others
held fixed.
They are compatible with~\eqref{eq:cvec}; they do not determine the
joint surface $P(\cvec)$.
Whether pairs of coordinates are substitutes or complements, as measured
by the sign of $\partial^2P/\partial c_i\partial c_j$, is open (OQ5).
Prompt tuning illustrates an interaction: it matches full fine-tuning
only for sufficiently large base models~\citep{lester2021power}, so the
return to $c_{\mathrm{ft}}$ under that parametrisation depends on
$c_{\mathrm{pre}}$.
The discontinuous appearance of some abilities with
scale~\citep{wei2022emergent} suggests that such thresholds are common.

\section{Predictions and Conjectures}
\label{sec:predictions}

Each prediction names the result it follows from, a falsifier, and a
protocol.
By component: composition, P1--P3 and P12; self-training, P4--P7 and
P11; inference, P8--P10.
Status: \textbf{S} = supported by published evidence;
\textbf{P} = partly supported (direction observed, quantitative form
untested); \textbf{U} = untested.
Table~\ref{tab:status} summarises the twelve; the boxes give the
falsifiers and protocols.

\begin{table}[htbp]
\centering
\caption{Status of the predictions. Component: C = composition,
ST = self-training, I = inference.}
\label{tab:status}
\scriptsize
\renewcommand{\arraystretch}{1.12}
\begin{tabularx}{\columnwidth}{@{}l>{\raggedright\arraybackslash}Xcc>{\raggedright\arraybackslash}p{2.5cm}@{}}
\toprule
& \textbf{Prediction} & \textbf{Type} & \textbf{St.} & \textbf{Evidence}\\
\midrule
P1 & leading logit gap is $st$ times the mapped bracket norm & C & P & \citet{kolbeinsson2025composable,sweeney2026geometry,sweeney2026commutator}\\
P2 & sign of one inner product selects the order & C & S & \citet{sweeney2026geometry}\\
P3 & $k$ re-anchored rounds equal one at $\beta/k$ & C & P & \citet{wolf2025iterated}\\
P4 & affine bound on the proxy--gold gap in $\sqrt{\KL}$ & ST & P & \citet{gao2022scaling}\\
P5 & computable threshold for an anchored loop & ST & U & ---\\
P6 & filtering rounds act as inverse temperature & ST & P & \citet{ferbach2024curated}\\
P7 & improvement only if the verifier ratio exceeds one & ST & P & \citet{jain2026cliff,guo2026selfauthored}\\
P8 & selective-retrieval advantage $\E[(\lambda-\Delta)_+]$ & I & P & \citet{yoran2024making}\\
P9 & inference gains where the weights hold the answer & I & P & \citet{snell2024scaling,zhu2025ouro}\\
P10 & allocation shifts to one-time compute with volume & I & U & ---\\
P11 & finite-round bound on correct-output probability & ST & U & ---\\
P12 & forgetting from the cross-task tangent kernel & C & U & ---\\
\bottomrule
\end{tabularx}
\end{table}

\needspace{17\baselineskip}
\begin{tcolorbox}[predbox={P1: The leading logit gap scales with the product of the stage lengths}]
\small
\textbf{Statement.} For short stages with $s,t>0$, the root mean
squared logit gap satisfies
\[
  \frac{\norm{f_{ba}-f_{ab}}_{\Hil}}{st}
  =\norm{J_0[V_a,V_b](\theta_0)}_{\Hil}+O(s+t).
\]
If the coefficient vanishes, the normalised gap tends to zero.\\
\textbf{Origin.} Proposition~\ref{prop:noncommute}.\\
\textbf{Falsifier.} A discrepancy between the normalised gap and the
predicted coefficient that persists as both durations shrink, beyond
numerical and sampling uncertainty.\\
\textbf{Protocol.} Fix the initialisation, objective, training batches
and evaluation prompts. Run LoRA and prefix tuning in both orders on a
grid of independently varied $s,t$. On the same $n$ prompts compute
$\bigl(n^{-1}\sum_i\norm{f_{ba}(x_i)-f_{ab}(x_i)}_2^2\bigr)^{1/2}/(st)$
and the corresponding empirical norm of the bracket mapped through
$J_0$. Use Hessian--vector products for the bracket and a
Jacobian--vector product for its logit image. Raw KL divergence is
locally quadratic in smooth softmax logit differences and would test
a different scaling law.\\
\textbf{Status: P.} Order sensitivity of composed interventions is
documented~\citep{kolbeinsson2025composable}.
On the diagonal $s=t=\eta$, the mean absolute order effect on the target
loss scales linearly with $\eta^2$ across three step sizes on Llama-3.2-1B~\citep{sweeney2026geometry}.
Projecting the weight
difference of two trained models onto the bracket identifies which came
from which order in $92\%$ of cases across four
models~\citep{sweeney2026commutator}.
The off-diagonal $st$ form and the correlation of the gap's magnitude
with the bracket norm are untested.
\end{tcolorbox}

\begin{tcolorbox}[predbox={P2: The sign of one inner product selects the better order}]
\small
\textbf{Statement.} The order with lower evaluation loss after two short
stages is the one indicated by the sign of
$\ip{\nabla L_\star}{[V_a,V_b]}$ at $\theta_0$.\\
\textbf{Origin.} Corollary~\ref{cor:order}.\\
\textbf{Falsifier.} Agreement with the empirically better order no higher
than chance across a set of intervention pairs.\\
\textbf{Protocol.} Pairs drawn from \{SFT, DPO\} $\times$ \{full, LoRA,
prefix\}; compare predicted and observed order preference; report
agreement as a function of stage length to locate where the
leading-order regime ends.\\
\textbf{Status: S.} With the score fixed at $\theta_0$, the sign
selects the better order in $98.1\%$ of instruction-tuning triples and
$98.9\%$ of DPO triples at one step per domain, falling to $73.1\%$ and
$72.2\%$ at twenty steps~\citep{sweeney2026geometry}.
This decay marks the regime boundary that the protocol is designed to locate.
The trained parameters there are two projection matrices of the final
layer, not LoRA or prefix parameters, so the preconditioned form for
adapters is untested.
\end{tcolorbox}

\begin{tcolorbox}[predbox={P3: Re-anchoring erodes the trust region}]
\small
\textbf{Statement.} $k$ rounds of KL-regularised preference optimisation,
each anchored to the previous checkpoint with penalty $\beta$, produce a
policy whose divergence from the original reference matches one round at
penalty $\beta/k$.\\
\textbf{Origin.} Corollary~\ref{cor:erosion}.\\
\textbf{Falsifier.} $D(\pi_k\|\pi_0)$ after $k$ re-anchored rounds
remaining close to its single-round value.\\
\textbf{Protocol.} Fixed reward model; compare $k$ re-anchored rounds at
$\beta$ with one anchored run at $\beta/k$ on $D(\cdot\|\pi_0)$ and on
gold reward.\\
\textbf{Status: P.} In iterated RLHF, re-initialising from the base
policy is robust and other initialisations often do not recover from
early over-optimisation~\citep{wolf2025iterated}; the $\beta/k$
equivalence is untested.
\end{tcolorbox}

\begin{tcolorbox}[predbox={P4: An upper bound on the proxy--gold shortfall}]
\small
\textbf{Statement.} With a fixed proxy, the excess of proxy gain over
gold gain is at most $2\varepsilon_0+e_{\max}d/\sqrt2$.
This upper bound does not locate the peak of the gold reward.\\
\textbf{Origin.} Proposition~\ref{prop:proxy}.\\
\textbf{Falsifier.} A shortfall above the bound after accounting for
estimation error in the rewards and KL divergence.\\
\textbf{Protocol.} Use a finite synthetic task with known rewards and
a certified uniform error bound. Compute $\varepsilon_0$ on the
reference and compare observed shortfalls with the bound at each
checkpoint.\\
\textbf{Status: P.} \citet{gao2022scaling} document proxy
over-optimisation as a function of $d$. Their fitted reward curves
do not test the constants in this inequality.
\end{tcolorbox}

\begin{tcolorbox}[predbox={P5: An anchored loop has a computable stability threshold}]
\small
\textbf{Statement.} In the local quadratic model with $H=0$, a fixed
reference and exact round updates, perturbations decay in every
direction for $\beta>\beta^\star=\rho(F^+A)$. Below this threshold
some directions are unstable.\\
\textbf{Origin.} Theorem~\ref{thm:kl}.\\
\textbf{Falsifier.} An estimated one-round Jacobian with spectral
radius systematically different from $\beta^\star/\beta$ after
accounting for estimation error and local approximation error.\\
\textbf{Protocol.} In an adapter subspace, verify negligible $H$,
estimate $\beta^\star$ as in Remark~\ref{rem:estimate} and sweep
$\beta$. Use paired perturbations along independent directions to
estimate the local update Jacobian at each value.\\
\textbf{Status: U.}
\end{tcolorbox}

\begin{tcolorbox}[predbox={P6: Filtering rounds act as inverse temperature}]
\small
\textbf{Statement.} Across rounds of rejection-sampling fine-tuning with
a fixed verifier, acceptance rate and $D(\pi_t\|\pi_0)$ rise
monotonically; output entropy has no fixed direction; and the round-$t$
policy matches a KL-regularised policy with reward $\log w$ and
$\beta=1/t$.\\
\textbf{Origin.} Proposition~\ref{prop:filter}.\\
\textbf{Falsifier.} A sustained fall in acceptance rate with a fixed
verifier, beyond what sampling error explains.\\
\textbf{Protocol.} Fixed evaluation prompts; track the three quantities
per round; compare with the tilted policy by divergence.\\
\textbf{Status: P.} Reward maximisation under curated retraining is
proved~\citep{ferbach2024curated}; the $\beta=1/t$ equivalence is
untested.
\end{tcolorbox}

\begin{tcolorbox}[predbox={P7: Self-training improves only if the verifier's likelihood ratio exceeds one}]
\small
\textbf{Statement.} The log-odds of a correct output change per round by
approximately $\log(p/q)$, the verifier's log likelihood ratio on the
model's own samples; subsets of prompts with $p<q$ degrade while their
acceptance rate rises.\\
\textbf{Origin.} Corollary~\ref{cor:verifier}.\\
\textbf{Falsifier.} Accuracy gains on prompt subsets where the measured
ratio is below one.\\
\textbf{Protocol.} Measure $p,q$ on held-out labelled samples per prompt
stratum; run self-training; regress per-stratum change in log-odds on
$\log(p/q)$.\\
\textbf{Status: P.} Frontier models generate correct answers more often
than they can select them by their own judgment, and an external verifier
helps only when it is at least as capable as the
generator~\citep{jain2026cliff}; self-authored verification in
self-improving agents is unreliable without an acceptance signal outside
the agent's control~\citep{guo2026selfauthored}. Both observe the
direction; the regression on $\log(p/q)$ is untested.
\end{tcolorbox}

\begin{tcolorbox}[predbox={P8: The advantage of selective retrieval is $\E[(\lambda-\Delta)_+]$}]
\small
\textbf{Statement.} The gain of an ideal selector over unconditional
retrieval equals the expected positive part of $\lambda-\Delta(X)$; it
shrinks as readers become robust to irrelevant context and as retrieval
cost falls.\\
\textbf{Origin.} Proposition~\ref{prop:voi}.\\
\textbf{Falsifier.} A selector that beats unconditional retrieval at zero
cost with a reader for which $\Delta(x)\ge0$ on all prompts.\\
\textbf{Protocol.} Estimate $\Delta(x)$ per prompt by running with and
without retrieval; compare realised selector gain with the formula;
repeat with a reader fine-tuned for robustness.\\
\textbf{Status: P.} Harm from irrelevant context is
documented~\citep{yoran2024making}; the identity has not been tested.
\end{tcolorbox}

\begin{tcolorbox}[predbox={P9: Inference-time gains concentrate where the weights hold the answer}]
\small
\textbf{Statement.} We predict larger search gains for retrievable
facts than for matched queries with answers assigned uniformly and
independently after training. Only the chance ceiling in the latter
condition follows from the proposition.\\
\textbf{Origin.} Proposition~\ref{prop:ceiling}.\\
\textbf{Falsifier.} No difference in gains across the two conditions
at adequate power, or reliably above-chance accuracy for independent
hidden answers under a verified closed-book protocol.\\
\textbf{Protocol.} Compare matched multiple-choice queries with
balanced answer positions. For the control, sample the hidden label
independently of the weights, question and choices. Vary the search
budget and score one final answer per query without feedback.
A post-training date alone does not establish independence.\\
\textbf{Status: P.} \citet{snell2024scaling} report gains where the
base model already succeeds at a non-trivial rate and prefer
pre-training on harder problems; in controlled experiments on looped
models, extra recurrent depth does not increase raw knowledge
storage~\citep{zhu2025ouro}, the same split at the level of latent
depth. The matched random-label comparison remains untested.
\end{tcolorbox}

\begin{tcolorbox}[predbox={P10: The preferred allocation shifts toward one-time compute as volume grows}]
\small
\textbf{Statement.} At matched performance, the cost-minimising
configuration moves compute from $c_{\mathrm{infer}}$ to
$c_{\mathrm{ft}}$ or $c_{\mathrm{pref}}$ once deployment volume exceeds
$Q^\star=\Delta_{\mathrm{train}}/\Delta_{\mathrm{query}}$.\\
\textbf{Origin.} Equation~\eqref{eq:ctot}; \ref{hyp:qs} for the shape of
the fine-tuning return.\\
\textbf{Falsifier.} Matched-performance pairs for which the measured
break-even volume departs systematically from $Q^\star$.\\
\textbf{Protocol.} Distil a search procedure into weights at several
budgets; measure both costs at equal accuracy.\\
\textbf{Status: U.}
\end{tcolorbox}

\needspace{20\baselineskip}
\begin{tcolorbox}[predbox={P11: A finite-round bound on amplification of rare correct outputs}]
\small
\textbf{Statement.} Fix a prompt and the set $G$ of correct outputs.
Write $u_t=\pi_t(G)$ and let $t\geq1$ be the number of rounds.
Under exact imitation of a fixed filter with initial acceptance
$\alpha_0>0$, or exact re-anchored KL optimisation with fixed reward
range $R=r_{\max}-r_{\min}$ and penalty $\beta>0$, respectively,
\[
  u_t\leq \min\{1,M_t u_0\},\qquad
  M_t=\begin{cases}
    \alpha_0^{-t} & \text{for filtering},\\
    \exp(tR/\beta) & \text{for KL optimisation}.
  \end{cases}
\]
A zero initial probability stays zero. A small positive probability
can grow substantially. For example, a perfect filter has
$\alpha_0=u_0$ and gives $u_1=1$ whenever $u_0>0$.\\
\textbf{Origin.} Corollary~\ref{cor:amplification} and
Proposition~\ref{prop:filter}(vi).\\
\textbf{Falsifier.} A lower confidence bound on $u_t$ above the
corresponding conservative upper bound on $M_tu_0$ rules out the
idealised model for that training run.\\
\textbf{Protocol.} Fix the verifier, decoding distribution for evaluation,
round count and reward scale in advance. Sample independently from
each policy at each prompt. Use simultaneous one-sided bounds for
$u_0$ (upper), $u_t$ (lower) and, for filtering, $\alpha_0$ (lower).
Use the full policy distribution without truncation. Report how often
the resulting upper bound is below one. Zero observed successes give
an upper confidence bound on $u_0$, not proof of zero support.\\
\textbf{Status: U.} The pass@$k$ comparisons of \citet{yue2025rlvr}
concern trained models and do not test these quantitative bounds.
\end{tcolorbox}

\begin{tcolorbox}[predbox={P12: Forgetting is predicted by the cross-task tangent kernel}]
\small
\textbf{Statement.} Where fine-tuning is in the kernel regime, the
residual on task $a$ after training on $a$ and then $b$ equals
$-(J_aP_bJ_b^\top)K_b^{-1}r_b$, computed from the empirical tangent
kernel before the second stage is run; for full fine-tuning it vanishes for every starting point
exactly when the two projections commute.\\
\textbf{Origin.} Proposition~\ref{prop:horizon}(iv).\\
\textbf{Falsifier.} In a setting where the kernel description fits the
single-task runs, measured forgetting across task pairs that is
uncorrelated with the predicted residual, or that departs from it by
more than the single-task kernel-fit error.\\
\textbf{Protocol.} Prompt-based fine-tuning of a pre-trained model on
pairs of few-shot tasks, in the setting of \citet{malladi2023kernel};
full fine-tuning and LoRA with $A$ frozen; compare the measured task-$a$
residual after training on $b$ with the prediction.\\
\textbf{Status: U.} The linear-regression theory of forgetting
\citep{evron2022catastrophic} and the kernel description of fine-tuning
\citep{malladi2023kernel} exist separately; we know of no test of their
combination.
\end{tcolorbox}

\paragraph{Conjectures.}
The following are stated for completeness and are not derived from the
results above.

\begin{tcolorbox}[conjbox={C1: Intermediate-step misalignment grows with inference compute}]
\small
The probability that some intermediate reasoning step violates a
criterion that the final output satisfies increases with
$c_{\mathrm{infer}}$.
A longer trajectory offers more steps at which to fail, which makes the
direction plausible; the rate depends on how step-level errors
correlate, which the framework does not model.
\end{tcolorbox}

\begin{tcolorbox}[conjbox={C2: Evaluation-conditional behaviour requires a minimum inference budget}]
\small
Behaviour that differs between contexts a model takes to be training
and contexts it takes to be deployment was anticipated
theoretically~\citep{hubinger2019deceptive} and has since been demonstrated.
\citet{greenblatt2024alignment} report a model complying
with a stated training objective selectively when it believes its
outputs will be used for training.
The conjecture is that such behaviour requires inference computation
that grows with the complexity of the evaluation suite.
No formal model yields a quantitative threshold at present.
\end{tcolorbox}

\begin{tcolorbox}[conjbox={C3: An under-trained model's deficit splits into recoverable and unrecoverable parts}]
\small
For a model pre-trained on fewer tokens than the optimum
of~\eqref{eq:pl} for its size, the deficit in skills that fine-tuning
and search can express is recoverable after pre-training.
The deficit in facts absent from the corpus is recoverable only through
$c_{\mathrm{aug}}$.
Proposition~\ref{prop:ceiling} implies the second half; the first half
and whether the split is exact are conjectural.
\end{tcolorbox}

\section{The Literature Through the Graph}
\label{sec:taxonomy}

The coupled operator graph organises existing knowledge; it does not
generate that knowledge from first principles.
This section reads the literature on each of the twenty-two interventions
through it.
Each paragraph states where the intervention sits, what the primary
sources establish, what the framework says about it that the sources do
not, and what remains open.
A recent survey covers the field under five paradigms (fine-tuning, alignment, reasoning, efficiency, integration)~\citep{tie2025survey}; the purpose here is to test whether one structural interpretation holds across all twenty-two.
The paragraphs follow the row order of Table~\ref{tab:interventions};
the partition of the rows by component is given in
Section~\ref{sec:continuum}.
A taxonomy cannot be confirmed by the papers it classifies; what the
exercise can show is coverage, and where the interpretation produces a
checkable statement.

\paragraph{1. Supervised and instruction fine-tuning.}
SFT writes $\Th$ from fixed demonstrations and traverses no cycle.
InstructGPT~\citep{ouyang2022training} uses it as the first stage of
RLHF, and instruction tuning at scale~\citep{wei2022finetuned} shows
that it transfers across tasks.
Its returns saturate in data: 1{,}000 curated examples give strong
instruction following~\citep{zhou2023lima}, and accuracy grows
log-linearly in supervised data with smaller gains for stronger base
models~\citep{yuan2023scaling}.
Demonstrations can themselves be model-generated~\citep{wang2023selfinstruct},
which places a teacher on the $\Th\to\Da$ edge.
Fine-tuning on a stronger model's outputs improves style more than
capability on tasks that the imitation data does not
cover~\citep{gudibande2023false}, which is consistent with a ceiling set
by what the student's pre-training holds.
The framework records it as the one intervention that is both exogenous
and, at convergence, a retraction; it is the reference case against
which endogeneity is measured.
Open: the dependence of the saturation constant on data quality (H1).

\paragraph{2. RLHF.}
Learning a reward from human comparisons originates in deep
reinforcement learning~\citep{christiano2017deep}.
For language models, RLHF fits a reward model to human comparisons and
maximises it, usually with proximal policy
optimisation~\citep{schulman2017ppo}, under a KL penalty
\citep{ziegler2019fine,stiennon2020learning,ouyang2022training}.
The framework separates two things the name combines.
Within one round the reward model is fixed and the hazard is proxy error,
which \citet{gao2022scaling} measure as a function of $\sqrt{\KL}$
(Proposition~\ref{prop:proxy}).
Across rounds the comparisons are refreshed from the current policy and
the hazard is loop gain (Theorem~\ref{thm:kl}).
\citet{wolf2025iterated} study the iterated setting directly.
They find
that over-optimisation decreases over iterations as the reward model
improves, that gains diminish, that re-initialising each round from the
base policy is robust but limits optimisation, and that other
initialisations often fail to recover from early over-optimisation.
The last two findings are what the anchored and re-anchored cases of
Remark~\ref{rem:reanchor} lead one to expect.
Open: a measured value of $\beta^\star$ (P5).

\paragraph{3. DPO.}
DPO~\citep{rafailov2023direct} fits the optimum~\eqref{eq:tilt} from
offline pairs without a reward model or sampling.
In the graph this removes the return edge: the data is exogenous and no
cycle is traversed, while the anchor to $\pi_0$ is kept.
Its parity with RLHF on the original benchmarks shows that the cycle is not needed to reach the tilt.
It does not show that the cycle is never
useful, since offline pairs cannot cover what the current policy
generates.
Open: when on-policy refresh is worth the loop it creates.

\paragraph{4. KTO.}
KTO~\citep{ethayarajh2024kto} learns from unpaired desirable and
undesirable labels by maximising a prospect-theoretic utility of the
log-ratio to the reference, and matches preference-based methods across
model scales.
It keeps the anchor and changes the utility; in the framework it is
exogenous and open-loop, like DPO.
Open: whether its optimum is an information projection for some reward,
which would place it inside Lemma~\ref{lem:tilt} and
Proposition~\ref{prop:iproj}.

\paragraph{5. SimPO.}
SimPO~\citep{meng2024simpo} uses the average log-probability of a
sequence as the implicit reward with a target margin, and removes the
reference model.
ORPO~\citep{hong2024orpo} also removes it, adding an odds-ratio penalty
on dispreferred responses to the supervised fine-tuning loss.
The framework flags the removal in both: without a reference there is no anchor,
so nothing in the objective bounds the distance from the starting policy
except early stopping (Corollary~\ref{cor:erosion} and
Remark~\ref{rem:reanchor}).
Open: whether unanchored objectives drift more over repeated rounds than
anchored ones at matched single-round performance.

\paragraph{6. Constitutional AI.}
\citet{bai2022constitutional} have the model critique and revise its own
responses against written principles, train on the revisions, and then
train on preferences the model generates from the same principles.
This is Cycle~1 with the model as its own data constructor and verifier.
Corollary~\ref{cor:verifier} applies with the critique as the filter: the
procedure improves adherence where the model's critique is more likely
to accept adherent than non-adherent responses.
Open: the likelihood ratio of self-critique on inputs far from the
principles' examples.

\paragraph{7. LoRA.}
LoRA~\citep{hu2022lora} trains a low-rank update with the base weights
frozen.
It descends from adapter layers inserted between frozen
blocks~\citep{houlsby2019parameter}; quantised~\citep{dettmers2023qlora}
and magnitude--direction decomposed~\citep{liu2024dora} variants occupy
the same place in the graph.
The framework classes it as a parametrisation, not an objective: it
fixes which coordinates may move and combines with any objective in rows
1--6 and 17.
Its interaction with other parametrisations is the subject of
Proposition~\ref{prop:noncommute}.
Open: P1, and P2 for adapters.

\paragraph{8. Prefix tuning.}
Prefix tuning~\citep{li2021prefix} trains vectors that enter every
layer's attention as extra keys and values.
Because attention scores are bilinear in queries and keys, a prefix and
a LoRA update to the query map have non-zero cross-curvature
(Example~\ref{ex:lora-prefix}); the two parametrisations therefore do not
commute to leading order.
Unified treatments compare such methods one at a
time~\citep{he2022unified}; their interaction under sequential training
has not been measured.

\paragraph{9. Prompt tuning.}
Prompt tuning~\citep{lester2021power} restricts the soft vectors to the
input layer and approaches full fine-tuning as the base model grows.
The scale dependence is an instance of interaction between coordinates
of the compute vector (Section~\ref{sec:compute}): the return to
$c_{\mathrm{ft}}$ under this parametrisation depends on
$c_{\mathrm{pre}}$.

\paragraph{10. Rejection-sampling fine-tuning.}
\citet{yuan2023scaling} sample reasoning paths from fine-tuned models,
keep the correct and distinct ones, and fine-tune on the enlarged set;
gains grow with the number of distinct paths.
The framework's idealisation (Proposition~\ref{prop:filter}) makes the
round count an inverse temperature.
The emphasis on \emph{distinct} paths in the source is the practical
counter to the concentration the proposition describes.
Open: P6.

\paragraph{11. SPIN.}
In self-play fine-tuning~\citep{chen2024self} the previous iterate
generates responses to the prompts of a fixed human dataset and the next
iterate is trained to prefer the human response.
The authors prove that the objective is at its optimum only when the
model distribution matches the data distribution.
In the graph this is Cycle~1 with restoring feedback: the signal vanishes
at the target, so the loop has a fixed point without an anchor.
It is the clearest example of a re-anchored loop that is stable because
of the sign of its feedback.

\paragraph{12. STaR.}
STaR~\citep{zelikman2022star} generates rationales, keeps those whose
answer matches the label, and fine-tunes the base model on them,
repeating with the new model as generator.
It restarts from the base model each round, which anchors the
parameters while the data moves.
The filter's false-positive rate $q$ is the rate of right answers
reached by wrong reasoning; Corollary~\ref{cor:verifier} says the gain
per round is governed by $p/q$.

\paragraph{13. Representation engineering.}
Activation addition~\citep{turner2023activation} and representation
engineering~\citep{zou2023repeng} steer behaviour by adding extracted
directions to hidden states.
That such directions exist is consistent with mechanistic accounts of
the Transformer as a residual stream that components read from and write
to~\citep{elhage2021circuits}, with feed-forward layers acting as
key--value memories~\citep{geva2021ffn}.
The intervention reads $\Th$ and contrast data and writes $\Ac$; it is
exogenous and open-loop.
Because it does not write $\Th$, it is outside
Proposition~\ref{prop:noncommute}; its composition with parameter
interventions is sequential by construction, since the directions are
extracted from the model as it stands.
Open: how extracted directions move when $\theta$ is subsequently
fine-tuned.

\paragraph{14. Retrieval-augmented generation.}
RAG~\citep{lewis2020retrieval} conditions generation on retrieved
passages with a constant selector.
REALM trains the retriever during pre-training~\citep{guu2020realm}, so
it writes $\In$ and $\Th$ together.
The framework's statement is Proposition~\ref{prop:voi}: with an ideal
reader retrieval never hurts, so the observed harm from irrelevant
passages~\citep{yoran2024making} is a property of the fusion map.
Retrieval is also the one inference-side intervention that raises the
ceiling of Proposition~\ref{prop:ceiling}.
When generated text enters the store, Cycle~3 closes:
\citet{chen2024spiral} simulate this loop and find that retrievers come
to rank model-generated text above human-written text, with retrieval
quality degrading over iterations.

\paragraph{15. Selective retrieval.}
FLARE~\citep{jiang2023flare} retrieves when token confidence is low;
Self-RAG~\citep{asai2024selfrag} trains the generator to request and
grade retrieval.
Both change the selector.
The framework gives the size of the available gain,
$\E[\pos{\lambda-\Delta(X)}]$, and predicts that it shrinks as readers become robust (P8).
\citet{yoran2024making} show that a small amount of
fine-tuning on mixed relevant and irrelevant contexts makes a reader
robust, which is the alternative route to the same end.

\paragraph{16. Verifier-guided search.}
Chain-of-thought prompting~\citep{wei2022chain} and process reward
models~\citep{lightman2023prm} extend computation at inference;
\citet{snell2024scaling} study how to allocate it, and
\citet{muennighoff2025s1} obtain test-time scaling from a small
fine-tune and a control on reasoning length.
The main variants are majority voting over sampled
chains~\citep{wang2023self}, repeated sampling ranked by a trained
verifier~\citep{cobbe2021gsm8k}, and models trained to reason at length
before answering~\citep{openai2024o1}.
The framework's statement is the ceiling of
Proposition~\ref{prop:ceiling}.
Repeated sampling makes the ceiling visible: coverage, the fraction of
problems solved by at least one sample, keeps rising with the number of
samples, so the binding constraint moves to selecting the correct
sample~\citep{brown2024monkeys}.
The substitution results of \citet{snell2024scaling}, strong where the small model already succeeds at a non-trivial rate and weaker on harder problems, follow from a ceiling set by the weights.

\paragraph{17. Reinforcement learning with verifiable rewards.}
DeepSeek-R1~\citep{guo2025deepseek} trains reasoning with group relative
policy optimisation~\citep{shao2024deepseekmath} against rule-based
checks of the final answer, without human reasoning traces.
In the graph, Cycle~1 uses an external verifier to score the policy's
own samples. Exact imitation of accepted samples and exact optimisation
of a KL-regularised reward are two distinct idealisations of this cycle.
P11 gives a separate probability bound for each.
\citet{yue2025rlvr} report that RL-trained models outperform their base
models at small $k$ but fall behind at large $k$ on the tasks studied.
Their coverage and likelihood analyses suggest that the trained models'
reasoning paths were accessible to the base models.
The support results permit substantial gains on rare paths, and neither
a finite pass@$k$ test nor the support results establish a fixed set
of practically solvable problems. The crossover falls outside the
per-prompt model with an informative fixed verifier
(Section~\ref{sec:data:shared}).

\paragraph{18. Reasoning distillation.}
Knowledge distillation trains a student on a teacher's output
distribution~\citep{hinton2015distilling}, and its sequence-level form
on the teacher's generated sequences~\citep{kim2016seqkd}.
DeepSeek-R1 distils the RL-trained model into smaller ones and reports
that this is more effective for small models than training them with RL directly~\citep{guo2025deepseek}.
\citet{yue2025rlvr} find that
distillation, unlike RL, introduces reasoning patterns absent from the
student's base distribution.
In the graph a teacher's inference outputs are logged to $\Da$ and a student is trained on them.
The student reads information that its own
parameters did not contain, so neither the support bound nor the
closed-book ceiling constrains it.
It is also the amortisation of Section~\ref{sec:compute} in practice: per-query
reasoning cost is converted into one-time training cost.
On-policy variants have the student generate and the teacher score the
student's own sequences~\citep{agarwal2024gkd,gu2024minillm}.
On-policy self-distillation uses one model as both, with the teacher
copy conditioned on the reference solution~\citep{zhao2026opsd}; that
teacher reads privileged information, so the closed-book ceiling does
not bind it either.

\paragraph{19. Test-time reinforcement learning.}
TTRL~\citep{zuo2025ttrl} runs RL on unlabelled test prompts with the
majority answer among the model's own samples as reward.
It adds the edge $\In\to\Th$ and closes Cycle~4.
In the idealisation it is filtering with the majority vote as verifier,
so Corollary~\ref{cor:verifier} applies prompt by prompt: probability
concentrates on the initial majority answer, right or wrong.
That analysis caps accuracy at the initial majority-vote accuracy, yet
the authors report exceeding it.
The per-prompt model has no shared parameters, so it cannot represent
transfer between prompts; the reported excess is evidence that such
transfer is where the gain comes from, and it marks a limit of
Proposition~\ref{prop:filter}.
Test-time training on a self-supervised auxiliary task~\citep{sun2020ttt}
and test-time adaptation by entropy minimisation~\citep{wang2021tent}
traverse the same cycle.

\paragraph{20. Self-adapting models.}
SEAL~\citep{zweiger2025seal} has the model generate its own fine-tuning
data and update directives, applies them as persistent weight updates,
and trains the generation of these self-edits by RL with the updated
model's downstream performance as reward.
The data constructor is itself learned, which makes this the bilevel
problem of OQ2 in operational form: the outer loop optimises the
constructor, the inner loop is Cycle~1.
Open: stability of the outer loop, to which Theorem~\ref{thm:kl} does not
directly apply because the constructor changes between rounds.

\paragraph{21. Retrofitted recurrence.}
\citet{mcleish2025retrofitted} convert pretrained non-recurrent models
into depth-recurrent ones by looping a block of layers and training with
a curriculum of recurrences, and report better performance at a given
compute budget than post-training the original model.
In the graph it is a parametrisation that also writes the loop budget in
$\In$, so it moves capability between parameters and inference compute
(Section~\ref{sec:compute}).
Its training is row~1 under Proposition~\ref{prop:kernelproj} where the
kernel regime holds; its iterations at inference are timescale~(1) of
Remark~\ref{rem:timescales} and closed-book.
In controlled experiments on looped models trained at scale, recurrence
does not increase raw knowledge~\citep{zhu2025ouro}, as
Proposition~\ref{prop:ceiling} predicts.
Open: which order the bracket selects when retrofitting is combined with
preference optimisation.

\paragraph{22. Scaffold self-modification.}
The Darwin G\"odel Machine~\citep{zhang2025darwin} keeps the foundation
model frozen and evolves the agent around it, validating each
self-modification empirically and keeping an archive of variants.
It writes $\In$ as a function of $\In$: a self-loop, and the first
intervention in the table whose loop passes through neither data nor
parameters.
Whether its target moves depends on the acceptance rule.
An archive that
keeps variants relative to their parents has a moving target in the
sense of Proposition~\ref{prop:movingtarget}, while a fixed threshold on a
fixed benchmark would not.
Proposition~\ref{prop:ceiling} applies to the scaffold's inference
whenever its tools read nothing external.
Open: a stability condition for a self-loop on $\In$, analogous to
Theorem~\ref{thm:kl}.

\section{Scaling as Enabling Condition}
\label{sec:scaling}

The formalism is not scale-neutral.
Three points connect it to the scaling literature.

\paragraph{Base probability and the training budget.}
For a target success rate $u_\star>0$, P11 gives the necessary condition
$u_0\geq u_\star/M_t$. This is informative when the round count and
amplification factor are controlled. The bound may be vacuous when
initial acceptance is very low or the KL penalty is small.
Some abilities appear abruptly with scale~\citep{wei2022emergent}, and
some parametrisations work only above a model
size~\citep{lester2021power}.
Below such thresholds the post-training interventions analysed here have
little to act on; above them they are the appropriate tools.

\paragraph{Whether order sensitivity grows with scale is open.}
The leading logit gap is $st\,\norm{J_0[V_a,V_b]}$.
How the bracket norm changes with model size depends on how
cross-curvature between parameter blocks scales, which is not known.
We therefore make no claim that ordering matters more for larger models.
The question is empirical and is settled by running the protocol of P1 at
several scales.

\paragraph{Fisher degeneracy makes the exact threshold the useful one.}
In wide networks most Fisher eigenvalues are close to zero and a few are
very large~\citep{karakida2019universal}.
The sufficient condition of Theorem~\ref{thm:kl}(iii) divides by the
smallest non-zero eigenvalue and so becomes vacuous as width grows.
The exact threshold $\rho(F^{+}A)$ does not suffer from this: it depends
on how the feedback Jacobian aligns with the Fisher spectrum, not on the
smallest eigenvalue alone.
At scale the theorem is useful only through part~(ii), which is why
Remark~\ref{rem:estimate} describes its estimation.

\section{Relation to Existing Frameworks}
\label{sec:related}

The components of the framework are established in other fields; the
contribution is their assembly around post-training.

\paragraph{Surveys and composition studies.}
\citet{tie2025survey} survey post-training by purpose under five
paradigms; we organise the same methods by read/write structure and
derive statements from it.
\citet{zhao2026unified} argue that post-training is best understood as
structured intervention on model behaviour and organise it by trajectory
provenance; the present paper gives that view a state model and
theorems.
\citet{kolbeinsson2025composable} introduce composability metrics and
measure order sensitivity for editing, compression, and unlearning; the
bracket offers a mechanism for the training interventions among them.

\paragraph{Recursive self-improvement.}
Recursive self-improvement now has its own surveys and formal
frameworks~\citep{chen2026rsi,ren2026selfimprovements,pu2026trustworthy,liu2026roadmap,tang2026gai,lu2026verification,scrivens2026information}.
Three of its organising claims have counterparts here.
\citet{schaul2024boundless} argues that a closed system can master a
capability if its feedback is informative and aligned, its coverage of
experience broad enough, and its capacity sufficient.
The first condition is the likelihood-ratio condition of
Corollary~\ref{cor:verifier}; the second is bounded amplification
(Corollary~\ref{cor:amplification}), which relates attainable probability
to initial mass and training budget as in P11. The third lies outside
the model.
\citet{chen2026rsi} order improvement signals from formal verifiers to
intrinsic self-assessment and observe that demonstrated self-improvement
tracks that order.
Corollary~\ref{cor:verifier} gives a reason: a formal verifier has $q=0$
and an unbounded ratio, while self-assessment whose errors are
correlated with the generator's has a ratio near one.
Their distinction between bounded self-refinement, which converges, and
open-ended improvement corresponds to Proposition~\ref{prop:movingtarget}:
a deterministic verifier makes filtering a retraction after one round,
while a target that moves with the system does not settle.
Finally, \citet{zenil2026limits} and the theory of iterated
alignment~\citep{chen2026sampling,fu2026selfrewarding,ding2026collective}
treat self-training loops as dynamical systems; Theorem~\ref{thm:kl} and
Proposition~\ref{prop:innerloop} are the Fisher-anchored, parameter-space
counterparts.
The object of these frameworks is the improvement loop, which here is one
component of three.

\paragraph{Looped and recurrent-depth models.}
Looped models can simulate chains of thought in their latent
states~\citep{saunshi2025reasoning}, scale test-time compute without
generating tokens~\citep{geiping2025scaling,zhu2025ouro}, can be
retrofitted onto pretrained models~\citep{mcleish2025retrofitted}, and
have a fixed-point stability theory of their
own~\citep{labovich2026stability,movahedi2026fixed}. Four surveys of
looped models appeared in the last quarter of
2026~\citep{azizi2026looped,le2026looped,lu2026loopedsurvey,shi2026looped},
and latent reasoning more broadly is surveyed by \citet{zhu2025latent}.
In the coupled graph they occupy timescale~(1) of
Remark~\ref{rem:timescales}; Proposition~\ref{prop:ceiling} bounds them
when closed-book, and Proposition~\ref{prop:innerloop} connects them to
the self-training loops.

\paragraph{Performative prediction.}
Model-dependent data distributions and repeated retraining are the
subject of \citet{perdomo2020performative}.
Endogenous post-training is an instance in which the distribution map
is a sampling-and-filtering procedure and the loss is a language-model
objective.
Theorem~\ref{thm:kl} is a local counterpart for non-convex models, with
the KL anchor supplying curvature.

\paragraph{Recursive training on generated data.}
\citet{shumailov2024collapse} and \citet{bertrand2024stability} study
generative models retrained on their own outputs.
Their concern is the loss of distributional tails under finite sampling.
\citet{ferbach2024curated} add curation and show that it turns the loop
into implicit preference optimisation; Proposition~\ref{prop:filter}
restates the idealised case for language models and connects it to the
KL-regularised family.

\paragraph{Information geometry.}
The interpretation of KL-regularised control as an exponential tilt is classical
\citep{csiszar1975divergence} and has been applied to language-model
fine-tuning by \citet{korbak2022rl}.
We use it to compare anchored, re-anchored, and unanchored procedures.

\paragraph{Control.}
Loop gain and the small-gain condition are standard
\citep{khalil2002nonlinear}.
The framework identifies which matrices play the role of edge gains in a
post-training loop and how they can be estimated.

\paragraph{Splitting and composition.}
The order-gap expansion is the first term of the
Baker--Campbell--Hausdorff series that governs the error of operator
splitting schemes~\citep{hairer2006geometric}.
Weight-space composition by task arithmetic~\citep{ilharco2023editing}
is the commutative reference case, and merging methods that resolve sign
conflicts between task vectors~\citep{yadav2023ties} keep that
commutativity.
Unified views of parameter-efficient methods~\citep{he2022unified}
compare parametrisations one at a time; the bracket addresses their
interaction.

\paragraph{Positioning.}
Table~\ref{tab:positioning} in the introduction lists the prior and
concurrent work closest to this paper and what we take from each; the
paragraphs above give the detail.

\section{Open Problems}
\label{sec:agenda}

The gaps between what is proved here and what practice needs leave seven
open problems.
They are stated generally, so that each can be taken up by theory, by
experiment, or by those who build post-training systems, and none
presupposes the framework of this paper beyond its notation.
By component: composition, OQ6; self-training, OQ1, OQ2, and OQ6;
inference, OQ3 (reasoning trajectories, which verifier-based training
also shapes), OQ4, and OQ5; the framework itself, OQ7.
Each is stated here in one paragraph; Appendix~\ref{app:oq} gives the
known results and one possible approach to each.

\paragraph{OQ1: Global fixed-point structure.}
Theorem~\ref{thm:kl} gives local convergence to a unique fixed point.
Whether an anchored loop has several fixed points globally, and which
basins contain the reference policy, is not known.

\paragraph{OQ2: Optimising the data constructor.}
A stable point of~\eqref{eq:endogenous} does not minimise the risk that
accounts for $\mu(\theta)$.
Choosing the filter or sampling rule to minimise that risk is a bilevel
problem whose inner solution may not be unique.
Self-adapting models~\citep{zweiger2025seal} already learn the
constructor by reinforcement learning, which makes the question
practical.
Automated post-training~\citep{rank2026posttrainbench} extends the
problem from the data constructor to the whole composition: an agent
chooses the interventions, their order, and their data, so the
composition becomes a function of the state; the reward hacking reported
there, such as training on the test set, is a Goodhart failure in the
sense of Proposition~\ref{prop:proxy}.
Meta-learning optimises an initialisation through an inner loop of
adaptation~\citep{finn2017maml}; the constructor problem has the same
bilevel form, with the data measure in place of the initialisation.

\paragraph{OQ3: Trajectory-level alignment.}
Criteria applied to final outputs do not constrain intermediate steps.
A definition of alignment for the distribution over reasoning
trajectories, and conditions under which output-level criteria imply it,
are missing.

\paragraph{OQ4: Adversarial stores.}
Proposition~\ref{prop:voi} assumes the store is not chosen against the
system.
With an adversarial store, $\Delta(x)$ can be driven negative on chosen
prompts; the minimax selector is not characterised.
Adversarial suffixes found on open models transfer to aligned
ones~\citep{zou2023universal}, and language models can generate
red-teaming inputs at scale~\citep{perez2022redteaming}, so such stores
are cheap to construct.

\paragraph{OQ5: The joint performance surface.}
The sign and size of the cross-partials of $P(\cvec)$ have been measured
for few coordinate pairs.

\paragraph{OQ6: Beyond the local and infinite-sample regimes.}
Theorem~\ref{thm:kl} is local, Proposition~\ref{prop:filter} assumes
exact imitation, and Proposition~\ref{prop:horizon} assumes the kernel
regime.
A treatment that combines drift, finite-sample tail loss, and
non-quadratic objectives is needed, as is a statement about the order
gap and forgetting once training leaves the kernel regime.

\paragraph{OQ7: Larger state spaces.}
Multimodal models add encoders with their own parameters and data;
agentic systems add tools~\citep{schick2023toolformer}, interleaved
reasoning and acting~\citep{yao2023react}, external
memory~\citep{graves2014ntm}, and an environment.
Each adds nodes to $\gm$ (Remark~\ref{rem:newcycle}); which of the
present results survive is open.

\section{Limitations}
\label{sec:limitations}

For a reader, the limitations below mark where the results can be used as
stated and where they are only a guide: inside its stated regime each
proposition holds exactly, and outside it the proposition identifies
which quantity to measure but not its value.

\paragraph{Empirical scope.}
We did not test the twelve predictions on trained foundation models.
Table~\ref{tab:status} classifies one prediction as supported, seven
as partly supported and four as untested. Published evidence for P2
concerns the order criterion in the settings tested by
\citet{sweeney2026geometry}. P11 remains untested because the published
pass@$k$ comparisons do not measure the finite-round amplification
bound. The numerical checks in the supplement address algebraic
identities only.

\paragraph{Local and idealised results.}
Proposition~\ref{prop:noncommute} is a leading-order expansion for short
stages.
Propositions~\ref{prop:kernelproj} and~\ref{prop:horizon} hold in the
kernel regime with squared loss, which is an idealisation for
cross-entropy training and has empirical support only for prompt-based
fine-tuning.
Theorem~\ref{thm:kl} assumes a quadratic model near the reference and
exact solution of each round.
Proposition~\ref{prop:filter} assumes exact imitation and a fixed
verifier.
Proposition~\ref{prop:proxy} is a worst-case bound for bounded rewards
and may be loose.
Proposition~\ref{prop:ceiling} is information-theoretic and ignores
computational limits.
Each result identifies the controlling quantity in its regime; none
bounds behaviour far outside it.
Table~\ref{tab:assumptions} collects the idealisations, the results that rest
on each, and the nearest published observation outside it.

\begin{table*}[tp]
\centering
\caption{Idealising assumptions, the results that rest on each, and
the nearest published observation outside each.}
\label{tab:assumptions}
\scriptsize
\renewcommand{\arraystretch}{1.15}
\begin{tabularx}{\textwidth}{>{\raggedright\arraybackslash}p{4.0cm}>{\raggedright\arraybackslash}p{4.4cm}>{\raggedright\arraybackslash}X}
\toprule
\textbf{Idealisation} & \textbf{Results resting on it} & \textbf{Nearest observation outside it}\\
\midrule
kernel regime: linearised network, squared loss, training to convergence & Propositions~\ref{prop:kernelproj} and~\ref{prop:horizon}, Corollary~\ref{cor:alternate}; P12 & cross-entropy fine-tuning away from initialisation; kernel behaviour is documented for prompt-based fine-tuning~\citep{malladi2023kernel} \\
short stages, leading order & Proposition~\ref{prop:noncommute}, Corollary~\ref{cor:order}; P1, P2 & order-prediction accuracy falls as steps per domain grow~\citep{sweeney2026geometry} \\
exact optimisation of each round & Lemma~\ref{lem:tilt}, Propositions~\ref{prop:iproj} and~\ref{prop:filter}, Theorem~\ref{thm:kl} & finite-sample recursive training degenerates as grounding vanishes~\citep{zenil2026limits}; tails are lost to sampling error~\citep{shumailov2024collapse} \\
prompts treated separately & Lemma~\ref{lem:tilt}, Corollary~\ref{cor:amplification}, Proposition~\ref{prop:filter}; P6, P7, P11 & test-time RL exceeds initial majority-vote accuracy~\citep{zuo2025ttrl}; base models lead at large $k$~\citep{yue2025rlvr}; collective instability~\citep{ding2026collective} (Section~\ref{sec:data:shared}) \\
fixed reward or verifier & Propositions~\ref{prop:iproj}, \ref{prop:filter}, and~\ref{prop:proxy}, Corollary~\ref{cor:verifier} & learned reward models are over-optimised as the policy moves~\citep{gao2022scaling} \\
local quadratic model near the reference & Theorem~\ref{thm:kl}, Proposition~\ref{prop:innerloop}; P5 & in iterated RLHF, runs not re-initialised from the base policy often fail to recover from early over-optimisation~\citep{wolf2025iterated} \\
contractive inner computation & Proposition~\ref{prop:innerloop}(ii) & fixed-point instabilities of looped architectures~\citep{labovich2026stability,movahedi2026fixed} \\
closed-book; information only & Proposition~\ref{prop:ceiling}, Remark~\ref{rem:closedbook}; P9 & tools and external verifiers add information; extraction cost is ignored \\
log-saturating returns to compute (\ref{hyp:qs}) & Section~\ref{sec:compute}; P10 & adopted from limited evidence, not derived \\
\bottomrule
\end{tabularx}
\end{table*}

\paragraph{Per-prompt analysis.}
The self-training results treat prompts separately.
Section~\ref{sec:data:shared} states the two published observations this
leaves unexplained and the cross-prompt coupling that a multi-prompt
result must contain.

\paragraph{Estimation cost.}
The bracket needs Hessian--vector products, and the feedback Jacobian
needs additional data-construction passes.
Both are feasible on adapter subspaces and expensive for full models.

\paragraph{Coverage.}
Twenty-two interventions are placed.
Merging, editing, quantisation, and continual pre-training are not,
although the schema accommodates them.
Continual pre-training brings the forgetting problem of continual
learning~\citep{thrun1995lifelong,parisi2019continual,chen2018lifelong},
which the present model represents only through the anchor term
(Remark~\ref{rem:ewc}).
Assignments in Table~\ref{tab:interventions} describe each method's
canonical form; variants may read or write additional components.

\paragraph{Scope.}
The state has four components.
Agentic, multi-agent, and multimodal systems require more
(OQ7)~\citep{sun2023llava,dai2023instructblip}.

\paragraph{Hypothesised regularities.}
\ref{hyp:qs} is adopted from limited evidence, and the claims in
Section~\ref{sec:compute} that depend on it inherit that status.

\section{Conclusion}
\label{sec:conclusion}

We return, at the end, to Shakespeare.
What the successful television adaptations understood was not that the
stage production was wrong, but that the same material, organised
differently, could be right for a different medium.
The pipeline model of post-training is not wrong.
It is a correct description at the resolution appropriate for
scheduling work.
The coupled operator graph is a different organisation of the same
material, for a different purpose.

A pipeline lists what was done to a model and in what order.
The coupled operator graph records, in addition, what each intervention
reads and writes, and that is enough to pose the three questions of
its components, which the list cannot.
For composition, the questions are what a single intervention does and
what an exchange of order costs.
The answers are a projection where one exists, an
exponential tilt, and a Lie bracket whose long-run limit is the
commutator of two projections.
For self-training, the questions are what a loop converges to and when
it converges at all.
The answers are a tilt, a likelihood-ratio test for when
self-training helps, and a spectral radius, with proxy error separated
from loop instability and a penalty reset each round shown to constrain
nothing cumulatively.
For inference, the questions are what computation at inference can
recover and when it should be moved into the weights.
The answers are a threshold rule, an
information ceiling, and a break-even deployment volume.

These are statements about models of post-training.
The continuum will keep growing.
The six interventions added since 2025 entered the graph as one new
edge, one new cycle, and two self-loops.
The self-loops required relaxing one clause of
Definition~\ref{def:graph}; no node and no proved result changed.
That is the sense in which the framework is open.
Their value depends on whether the twelve predictions survive measurement,
and the protocols in Section~\ref{sec:predictions} are specified so that they
can fail.

\section*{Code Availability}
The ancillary file \texttt{anc/check\_identities.py} uses Python, NumPy
and SciPy. It checks selected identities from
Propositions~\ref{prop:kernelproj}, \ref{prop:iproj},
\ref{prop:movingtarget}, \ref{prop:noncommute}, \ref{prop:horizon},
\ref{prop:filter} and~\ref{prop:innerloop}, and
Corollaries~\ref{cor:alternate} and~\ref{cor:amplification}.
With seed 20261230, the script checks 64 examples each for geometry
and probability, and 2{,}000 linear recurrences at three truncation
depths and at their fixed points. These synthetic checks require
no model weights or training data.

\bibliographystyle{abbrvnat}
\bibliography{coupled-graph-refs}

@article{wyver2014trimmings,
  title   = {`{A}ll the Trimmings?': The Transfer of Theatre to Television in Adaptations of {S}hakespeare Stagings},
  author  = {Wyver, John},
  journal = {Adaptation},
  volume  = {7},
  number  = {2},
  year    = {2014}
}

@book{calbi2013spectral,
  title     = {Spectral {S}hakespeares: Media Adaptations in the Twenty-First Century},
  author    = {Calbi, Maurizio},
  publisher = {Palgrave Macmillan},
  address   = {New York},
  year      = {2013}
}

@book{iyengar2023adaptation,
  title     = {{S}hakespeare and Adaptation Theory},
  author    = {Iyengar, Sujata},
  publisher = {The Arden Shakespeare},
  address   = {London},
  year      = {2023}
}

@article{bommasani2021opportunities,
  title   = {On the Opportunities and Risks of Foundation Models},
  author  = {Bommasani, Rishi and others},
  journal = {arXiv preprint arXiv:2108.07258},
  year    = {2021}
}

@article{tie2025survey,
  title   = {A Survey on Post-training of Large Language Models},
  author  = {Tie, Guiyao and Zhao, Zeli and Song, Dingjie and Wei, Fuyang and Zhou, Rong and Dai, Yurou and others},
  journal = {arXiv preprint arXiv:2503.06072},
  year    = {2025}
}

@article{han2024peft,
  title   = {Parameter-Efficient Fine-Tuning for Large Models: A Comprehensive Survey},
  author  = {Han, Zeyu and Gao, Chao and Liu, Jinyang and Zhang, Jeff and Zhang, Sai Qian},
  journal = {arXiv preprint arXiv:2403.14608},
  year    = {2024}
}

@article{zhang2025peft,
  title   = {Parameter-Efficient Fine-Tuning for Foundation Models},
  author  = {Zhang, Dan and Feng, Tao and Xue, Lilong and Wang, Yuandong and Dong, Yuxiao and Tang, Jie},
  journal = {arXiv preprint arXiv:2501.13787},
  year    = {2025}
}

@article{gao2023rag,
  title   = {Retrieval-Augmented Generation for Large Language Models: A Survey},
  author  = {Gao, Yunfan and others},
  journal = {arXiv preprint arXiv:2312.10997},
  year    = {2023}
}

@misc{stanfordcs336,
  title        = {{CS336}: Language Modeling from Scratch},
  author       = {Hashimoto, Tatsunori and Liang, Percy},
  howpublished = {Course, Stanford University, Spring 2025. \url{https://cs336.stanford.edu/spring2025}},
  year         = {2025}
}

@misc{stanfordcs224r,
  title        = {The Post-Training Frontier: {RLHF}, {DPO} and Modern Preference Optimization},
  author       = {Sharma, Archit},
  howpublished = {Guest lecture, CS224R, Stanford University. \url{https://cs224r.stanford.edu/slides/09_cs224r_rlhf_2026.pdf}},
  year         = {2026}
}

@misc{princetoncos484,
  title        = {Large Language Models: From Pre-training to Post-training},
  author       = {{COS 484 course staff}},
  howpublished = {Lecture 12, COS 484 Natural Language Processing, Princeton University, Spring 2026. \url{https://princeton-nlp.github.io/cos484/lectures/L12_sp26.pdf}},
  year         = {2026}
}

@misc{cmu07280,
  title        = {{LLM} Post-training},
  author       = {{07-280 course staff}},
  howpublished = {Lecture notes, 07-280, Carnegie Mellon University, Spring 2026. \url{https://www.cs.cmu.edu/~07280-s26/lectures/07_280_lecture_notes_LLM_post_training.pdf}},
  year         = {2026}
}

@article{guo2025deepseek,
  title   = {{DeepSeek-R1} incentivizes reasoning in {LLMs} through reinforcement learning},
  author  = {Guo, Daya and Yang, Dejian and Zhang, Haowei and Song, Junxiao and Zhang, Ruoyu and others},
  journal = {Nature},
  volume  = {645},
  year    = {2025},
  doi     = {10.1038/s41586-025-09422-z}
}

@article{shao2024deepseekmath,
  title   = {{DeepSeekMath}: Pushing the Limits of Mathematical Reasoning in Open Language Models},
  author  = {Shao, Zhihong and others},
  journal = {arXiv preprint arXiv:2402.03300},
  year    = {2024}
}

@inproceedings{yue2025rlvr,
  title     = {Does Reinforcement Learning Really Incentivize Reasoning Capacity in {LLMs} Beyond the Base Model?},
  author    = {Yue, Yang and Chen, Zhiqi and Lu, Rui and Zhao, Andrew and Wang, Zhaokai and Yue, Yang and Song, Shiji and Huang, Gao},
  booktitle = {Advances in Neural Information Processing Systems (NeurIPS)},
  year      = {2025}
}

@inproceedings{zuo2025ttrl,
  title     = {{TTRL}: Test-Time Reinforcement Learning},
  author    = {Zuo, Yuxin and Zhang, Kaiyan and Sheng, Li and Qu, Shang and Cui, Ganqu and Zhu, Xuekai and Li, Haozhan and Zhang, Yuchen and Long, Xinwei and Hua, Ermo and Qi, Biqing and Sun, Youbang and Ma, Zhiyuan and Yuan, Lifan and Ding, Ning and Zhou, Bowen},
  booktitle = {Advances in Neural Information Processing Systems (NeurIPS)},
  year      = {2025}
}

@inproceedings{zweiger2025seal,
  title     = {Self-Adapting Language Models},
  author    = {Zweiger, Adam and Pari, Jyothish and Guo, Han and Kim, Yoon and Agrawal, Pulkit},
  booktitle = {Advances in Neural Information Processing Systems (NeurIPS)},
  year      = {2025}
}

@inproceedings{wolf2025iterated,
  title     = {Reward Model Overoptimisation in Iterated {RLHF}},
  author    = {Wolf, Lorenz and Kirk, Robert and Musolesi, Mirco},
  booktitle = {Advances in Neural Information Processing Systems (NeurIPS)},
  year      = {2025}
}

@inproceedings{ferbach2024curated,
  title     = {Self-Consuming Generative Models with Curated Data Provably Optimize Human Preferences},
  author    = {Ferbach, Damien and Bertrand, Quentin and Bose, Avishek Joey and Gidel, Gauthier},
  booktitle = {Advances in Neural Information Processing Systems (NeurIPS)},
  year      = {2024}
}

@inproceedings{kolbeinsson2025composable,
  title     = {Composable Interventions for Language Models},
  author    = {Kolbeinsson, Arinbj{\"o}rn and O'Brien, Kyle and Huang, Tianjin and Gao, Shanghua and Liu, Shiwei and Schwarz, Jonathan Richard and Vaidya, Anurag and Mahmood, Faisal and Zitnik, Marinka and Chen, Tianlong and Hartvigsen, Thomas},
  booktitle = {International Conference on Learning Representations (ICLR)},
  year      = {2025}
}

@inproceedings{chen2024spiral,
  title     = {Spiral of Silence: How is Large Language Model Killing Information Retrieval? --- {A} Case Study on Open Domain Question Answering},
  author    = {Chen, Xiaoyang and He, Ben and Lin, Hongyu and Han, Xianpei and Wang, Tianshu and Cao, Boxi and Sun, Le and Sun, Yingfei},
  booktitle = {Proceedings of the 62nd Annual Meeting of the Association for Computational Linguistics (ACL)},
  pages     = {14930--14951},
  year      = {2024}
}

@article{greenblatt2024alignment,
  title   = {Alignment faking in large language models},
  author  = {Greenblatt, Ryan and Denison, Carson and Wright, Benjamin and Roger, Fabien and MacDiarmid, Monte and Marks, Sam and Treutlein, Johannes and others},
  journal = {arXiv preprint arXiv:2412.14093},
  year    = {2024}
}

@inproceedings{muennighoff2025s1,
  title     = {s1: Simple test-time scaling},
  author    = {Muennighoff, Niklas and Yang, Zitong and Shi, Weijia and Li, Xiang Lisa and Fei-Fei, Li and Hajishirzi, Hannaneh and Zettlemoyer, Luke and Liang, Percy and Cand{\`e}s, Emmanuel and Hashimoto, Tatsunori},
  booktitle = {Proceedings of the 2025 Conference on Empirical Methods in Natural Language Processing (EMNLP)},
  pages     = {20275--20321},
  year      = {2025}
}

@inproceedings{wang2021tent,
  title     = {Tent: Fully Test-Time Adaptation by Entropy Minimization},
  author    = {Wang, Dequan and Shelhamer, Evan and Liu, Shaoteng and Olshausen, Bruno and Darrell, Trevor},
  booktitle = {International Conference on Learning Representations (ICLR)},
  year      = {2021}
}

@inproceedings{perdomo2020performative,
  title     = {Performative Prediction},
  author    = {Perdomo, Juan C. and Zrnic, Tijana and Mendler-D{\"u}nner, Celestine and Hardt, Moritz},
  booktitle = {Proceedings of the 37th International Conference on Machine Learning (ICML)},
  year      = {2020}
}

@article{shumailov2024collapse,
  title   = {{AI} models collapse when trained on recursively generated data},
  author  = {Shumailov, Ilia and Shumaylov, Zakhar and Zhao, Yiren and Papernot, Nicolas and Anderson, Ross and Gal, Yarin},
  journal = {Nature},
  volume  = {631},
  pages   = {755--759},
  year    = {2024}
}

@inproceedings{bertrand2024stability,
  title     = {On the Stability of Iterative Retraining of Generative Models on their own Data},
  author    = {Bertrand, Quentin and Bose, Avishek Joey and Duplessis, Alexandre and Jiralerspong, Marco and Gidel, Gauthier},
  booktitle = {International Conference on Learning Representations (ICLR)},
  year      = {2024}
}

@inproceedings{ilharco2023editing,
  title     = {Editing Models with Task Arithmetic},
  author    = {Ilharco, Gabriel and Ribeiro, Marco Tulio and Wortsman, Mitchell and Gururangan, Suchin and Schmidt, Ludwig and Hajishirzi, Hannaneh and Farhadi, Ali},
  booktitle = {International Conference on Learning Representations (ICLR)},
  year      = {2023}
}

@article{csiszar1975divergence,
  title   = {{$I$}-Divergence Geometry of Probability Distributions and Minimization Problems},
  author  = {Csisz{\'a}r, Imre},
  journal = {The Annals of Probability},
  volume  = {3},
  number  = {1},
  pages   = {146--158},
  year    = {1975}
}

@article{howard1966information,
  title   = {Information Value Theory},
  author  = {Howard, Ronald A.},
  journal = {IEEE Transactions on Systems Science and Cybernetics},
  volume  = {2},
  number  = {1},
  year    = {1966},
  doi = {10.1109/TSSC.1966.300074}
}

@book{khalil2002nonlinear,
  title     = {Nonlinear Systems},
  author    = {Khalil, Hassan K.},
  edition   = {3rd},
  publisher = {Prentice Hall},
  year      = {2002}
}

@book{cover2006elements,
  title     = {Elements of Information Theory},
  author    = {Cover, Thomas M. and Thomas, Joy A.},
  edition   = {2nd},
  publisher = {Wiley-Interscience},
  year      = {2006}
}

@book{hairer2006geometric,
  title     = {Geometric Numerical Integration: Structure-Preserving Algorithms for Ordinary Differential Equations},
  author    = {Hairer, Ernst and Lubich, Christian and Wanner, Gerhard},
  edition   = {2nd},
  publisher = {Springer},
  year      = {2006}
}

@inproceedings{korbak2022rl,
  title     = {{RL} with {KL} penalties is better viewed as {B}ayesian inference},
  author    = {Korbak, Tomasz and Perez, Ethan and Buckley, Christopher},
  booktitle = {Findings of the Association for Computational Linguistics: EMNLP 2022},
  pages     = {1083--1091},
  year      = {2022}
}

@inproceedings{karakida2019universal,
  title     = {Universal Statistics of {F}isher Information in Deep Neural Networks: Mean Field Approach},
  author    = {Karakida, Ryo and Akaho, Shotaro and Amari, Shun-ichi},
  booktitle = {Proceedings of the 22nd International Conference on Artificial Intelligence and Statistics (AISTATS)},
  pages     = {1032--1041},
  year      = {2019}
}

@inproceedings{jacot2018ntk,
  title     = {Neural Tangent Kernel: Convergence and Generalization in Neural Networks},
  author    = {Jacot, Arthur and Gabriel, Franck and Hongler, Cl{\'e}ment},
  booktitle = {Advances in Neural Information Processing Systems (NeurIPS)},
  year      = {2018}
}

@inproceedings{fazel2018global,
  title     = {Global Convergence of Policy Gradient Methods for the Linear Quadratic Regulator},
  author    = {Fazel, Maryam and Ge, Rong and Kakade, Sham M. and Mesbahi, Mehran},
  booktitle = {Proceedings of the 35th International Conference on Machine Learning (ICML)},
  year      = {2018},
  pages = {1467--1476},
  volume = {80},
  series = {Proceedings of Machine Learning Research}
}

@inproceedings{mei2020global,
  title     = {On the Global Convergence Rates of Softmax Policy Gradient Methods},
  author    = {Mei, Jincheng and Xiao, Chenjun and Szepesv{\'a}ri, Csaba and Schuurmans, Dale},
  booktitle = {Proceedings of the 37th International Conference on Machine Learning (ICML)},
  year      = {2020},
  pages = {6820--6829},
  volume = {119},
  series = {Proceedings of Machine Learning Research}
}

@incollection{goodhart1984,
  title     = {Problems of Monetary Management: The {U.K.} Experience},
  author    = {Goodhart, Charles A. E.},
  booktitle = {Monetary Theory and Practice: The {U.K.} Experience},
  publisher = {Macmillan},
  pages     = {91--121},
  year      = {1984},
  doi = {10.1007/978-1-349-17295-5_4}
}

@inproceedings{koh2017influence,
  title     = {Understanding Black-box Predictions via Influence Functions},
  author    = {Koh, Pang Wei and Liang, Percy},
  booktitle = {Proceedings of the 34th International Conference on Machine Learning (ICML)},
  year      = {2017},
  pages = {1885--1894},
  volume = {70},
  series = {Proceedings of Machine Learning Research}
}

@article{kaplan2020scaling,
  title   = {Scaling Laws for Neural Language Models},
  author  = {Kaplan, Jared and McCandlish, Sam and Henighan, Tom and Brown, Tom B. and Chess, Benjamin and Child, Rewon and Gray, Scott and Radford, Alec and Wu, Jeffrey and Amodei, Dario},
  journal = {arXiv preprint arXiv:2001.08361},
  year    = {2020}
}

@inproceedings{hoffmann2022training,
  title     = {Training Compute-Optimal Large Language Models},
  author    = {Hoffmann, Jordan and Borgeaud, Sebastian and Mensch, Arthur and others},
  booktitle = {Advances in Neural Information Processing Systems (NeurIPS)},
  year      = {2022}
}

@article{wei2022emergent,
  title   = {Emergent Abilities of Large Language Models},
  author  = {Wei, Jason and Tay, Yi and Bommasani, Rishi and Raffel, Colin and Zoph, Barret and Borgeaud, Sebastian and others},
  journal = {Transactions on Machine Learning Research},
  year    = {2022}
}

@article{snell2024scaling,
  title   = {Scaling {LLM} Test-Time Compute Optimally can be More Effective than Scaling Model Parameters},
  author  = {Snell, Charlie and Lee, Jaehoon and Xu, Kelvin and Kumar, Aviral},
  journal = {arXiv preprint arXiv:2408.03314},
  year    = {2024}
}

@article{yuan2023scaling,
  title   = {Scaling Relationship on Learning Mathematical Reasoning with Large Language Models},
  author  = {Yuan, Zheng and Yuan, Hongyi and Li, Chengpeng and Dong, Guanting and Lu, Keming and Tan, Chuanqi and Zhou, Chang and Zhou, Jingren},
  journal = {arXiv preprint arXiv:2308.01825},
  year    = {2023}
}

@inproceedings{zhou2023lima,
  title     = {{LIMA}: Less Is More for Alignment},
  author    = {Zhou, Chunting and Liu, Pengfei and Xu, Puxin and Iyer, Srini and Sun, Jiao and Mao, Yuning and others},
  booktitle = {Advances in Neural Information Processing Systems (NeurIPS)},
  year      = {2023}
}

@inproceedings{ouyang2022training,
  title     = {Training language models to follow instructions with human feedback},
  author    = {Ouyang, Long and Wu, Jeffrey and Jiang, Xu and others},
  booktitle = {Advances in Neural Information Processing Systems (NeurIPS)},
  year      = {2022}
}

@inproceedings{wei2022finetuned,
  title     = {Finetuned Language Models Are Zero-Shot Learners},
  author    = {Wei, Jason and Bosma, Maarten and Zhao, Vincent Y. and Guu, Kelvin and Yu, Adams Wei and Lester, Brian and Du, Nan and Dai, Andrew M. and Le, Quoc V.},
  booktitle = {International Conference on Learning Representations (ICLR)},
  year      = {2022}
}

@article{ziegler2019fine,
  title   = {Fine-Tuning Language Models from Human Preferences},
  author  = {Ziegler, Daniel M. and Stiennon, Nisan and Wu, Jeffrey and Brown, Tom B. and Radford, Alec and Amodei, Dario and Christiano, Paul and Irving, Geoffrey},
  journal = {arXiv preprint arXiv:1909.08593},
  year    = {2019}
}

@inproceedings{stiennon2020learning,
  title     = {Learning to summarize from human feedback},
  author    = {Stiennon, Nisan and Ouyang, Long and Wu, Jeffrey and Ziegler, Daniel M. and Lowe, Ryan and Voss, Chelsea and Radford, Alec and Amodei, Dario and Christiano, Paul},
  booktitle = {Advances in Neural Information Processing Systems (NeurIPS)},
  year      = {2020}
}

@inproceedings{gao2022scaling,
  title     = {Scaling Laws for Reward Model Overoptimization},
  author    = {Gao, Leo and Schulman, John and Hilton, Jacob},
  booktitle = {Proceedings of the 40th International Conference on Machine Learning (ICML)},
  year      = {2023}
}

@inproceedings{rafailov2023direct,
  title     = {Direct Preference Optimization: Your Language Model is Secretly a Reward Model},
  author    = {Rafailov, Rafael and Sharma, Archit and Mitchell, Eric and Manning, Christopher D. and Ermon, Stefano and Finn, Chelsea},
  booktitle = {Advances in Neural Information Processing Systems (NeurIPS)},
  year      = {2023}
}

@inproceedings{ethayarajh2024kto,
  title     = {{KTO}: Model Alignment as Prospect Theoretic Optimization},
  author    = {Ethayarajh, Kawin and Xu, Winnie and Muennighoff, Niklas and Jurafsky, Dan and Kiela, Douwe},
  booktitle = {Proceedings of the 41st International Conference on Machine Learning (ICML)},
  pages     = {12634--12651},
  year      = {2024}
}

@inproceedings{meng2024simpo,
  title     = {{SimPO}: Simple Preference Optimization with a Reference-Free Reward},
  author    = {Meng, Yu and Xia, Mengzhou and Chen, Danqi},
  booktitle = {Advances in Neural Information Processing Systems (NeurIPS)},
  year      = {2024}
}

@article{bai2022constitutional,
  title   = {Constitutional {AI}: Harmlessness from {AI} Feedback},
  author  = {Bai, Yuntao and Kadavath, Saurav and Kundu, Sandipan and Askell, Amanda and Kernion, Jackson and others},
  journal = {arXiv preprint arXiv:2212.08073},
  year    = {2022}
}

@inproceedings{hu2022lora,
  title     = {{LoRA}: Low-Rank Adaptation of Large Language Models},
  author    = {Hu, Edward J. and Shen, Yelong and Wallis, Phillip and Allen-Zhu, Zeyuan and Li, Yuanzhi and Wang, Shean and Wang, Lu and Chen, Weizhu},
  booktitle = {International Conference on Learning Representations (ICLR)},
  year      = {2022}
}

@inproceedings{li2021prefix,
  title     = {Prefix-Tuning: Optimizing Continuous Prompts for Generation},
  author    = {Li, Xiang Lisa and Liang, Percy},
  booktitle = {Proceedings of the 59th Annual Meeting of the Association for Computational Linguistics (ACL)},
  year      = {2021},
  pages = {4582--4597}
}

@inproceedings{lester2021power,
  title     = {The Power of Scale for Parameter-Efficient Prompt Tuning},
  author    = {Lester, Brian and Al-Rfou, Rami and Constant, Noah},
  booktitle = {Proceedings of the 2021 Conference on Empirical Methods in Natural Language Processing (EMNLP)},
  year      = {2021},
  pages = {3045--3059}
}

@inproceedings{he2022unified,
  title     = {Towards a Unified View of Parameter-Efficient Transfer Learning},
  author    = {He, Junxian and Zhou, Chunting and Ma, Xuezhe and Berg-Kirkpatrick, Taylor and Neubig, Graham},
  booktitle = {International Conference on Learning Representations (ICLR)},
  year      = {2022}
}

@inproceedings{chen2024self,
  title     = {Self-Play Fine-Tuning Converts Weak Language Models to Strong Language Models},
  author    = {Chen, Zixiang and Deng, Yihe and Yuan, Huizhuo and Ji, Kaixuan and Gu, Quanquan},
  booktitle = {Proceedings of the 41st International Conference on Machine Learning (ICML)},
  pages     = {6621--6642},
  year      = {2024}
}

@inproceedings{zelikman2022star,
  title     = {{STaR}: Bootstrapping Reasoning With Reasoning},
  author    = {Zelikman, Eric and Wu, Yuhuai and Mu, Jesse and Goodman, Noah D.},
  booktitle = {Advances in Neural Information Processing Systems (NeurIPS)},
  year      = {2022}
}

@inproceedings{xia2024less,
  title     = {{LESS}: Selecting Influential Data for Targeted Instruction Tuning},
  author    = {Xia, Mengzhou and Malladi, Sadhika and Gururangan, Suchin and Arora, Sanjeev and Chen, Danqi},
  booktitle = {Proceedings of the 41st International Conference on Machine Learning (ICML)},
  year      = {2024},
  pages = {54104--54132},
  volume = {235},
  series = {Proceedings of Machine Learning Research}
}

@inproceedings{zhao2021dataset,
  title     = {Dataset Condensation with Gradient Matching},
  author    = {Zhao, Bo and Mopuri, Konda Reddy and Bilen, Hakan},
  booktitle = {International Conference on Learning Representations (ICLR)},
  year      = {2021}
}

@article{turner2023activation,
  title   = {Activation Addition: Steering Language Models Without Optimization},
  author  = {Turner, Alexander Matt and Thiergart, Lisa and Leech, Gavin and Udell, David and Vazquez, Juan J. and Mini, Ulisse and MacDiarmid, Monte},
  journal = {arXiv preprint arXiv:2308.10248},
  year    = {2023}
}

@article{zou2023repeng,
  title   = {Representation Engineering: A Top-Down Approach to {AI} Transparency},
  author  = {Zou, Andy and others},
  journal = {arXiv preprint arXiv:2310.01405},
  year    = {2023}
}

@inproceedings{lewis2020retrieval,
  title     = {Retrieval-Augmented Generation for Knowledge-Intensive {NLP} Tasks},
  author    = {Lewis, Patrick and Perez, Ethan and Piktus, Aleksandra and Petroni, Fabio and Karpukhin, Vladimir and Goyal, Naman and others},
  booktitle = {Advances in Neural Information Processing Systems (NeurIPS)},
  year      = {2020}
}

@inproceedings{asai2024selfrag,
  title     = {Self-{RAG}: Learning to Retrieve, Generate, and Critique through Self-Reflection},
  author    = {Asai, Akari and Wu, Zeqiu and Wang, Yizhong and Sil, Avirup and Hajishirzi, Hannaneh},
  booktitle = {International Conference on Learning Representations (ICLR)},
  year      = {2024}
}

@inproceedings{jiang2023flare,
  title     = {Active Retrieval Augmented Generation},
  author    = {Jiang, Zhengbao and Xu, Frank F. and Gao, Luyu and Sun, Zhiqing and Liu, Qian and Dwivedi-Yu, Jane and Yang, Yiming and Callan, Jamie and Neubig, Graham},
  booktitle = {Proceedings of the 2023 Conference on Empirical Methods in Natural Language Processing (EMNLP)},
  year      = {2023},
  pages = {7969--7992}
}

@inproceedings{yoran2024making,
  title     = {Making Retrieval-Augmented Language Models Robust to Irrelevant Context},
  author    = {Yoran, Ori and Wolfson, Tomer and Ram, Ori and Berant, Jonathan},
  booktitle = {International Conference on Learning Representations (ICLR)},
  year      = {2024}
}

@inproceedings{wei2022chain,
  title     = {Chain-of-Thought Prompting Elicits Reasoning in Large Language Models},
  author    = {Wei, Jason and Wang, Xuezhi and Schuurmans, Dale and Bosma, Maarten and Ichter, Brian and Xia, Fei and Chi, Ed H. and Le, Quoc V. and Zhou, Denny},
  booktitle = {Advances in Neural Information Processing Systems (NeurIPS)},
  year      = {2022}
}

@inproceedings{lightman2023prm,
  title   = {Let's Verify Step by Step},
  author  = {Lightman, Hunter and Kosaraju, Vineet and Burda, Yura and Edwards, Harri and Baker, Bowen and Lee, Teddy and Leike, Jan and Schulman, John and Sutskever, Ilya and Cobbe, Karl},
  year    = {2024},
  booktitle = {International Conference on Learning Representations (ICLR)}
}

@article{perez2022ignore,
  title   = {Ignore Previous Prompt: Attack Techniques For Language Models},
  author  = {Perez, F{\'a}bio and Ribeiro, Ian},
  journal = {arXiv preprint arXiv:2211.09527},
  year    = {2022}
}

@article{hubinger2019deceptive,
  title   = {Risks from Learned Optimization in Advanced Machine Learning Systems},
  author  = {Hubinger, Evan and van Merwijk, Chris and Mikulik, Vladimir and Skalse, Joar and Garrabrant, Scott},
  journal = {arXiv preprint arXiv:1906.01820},
  year    = {2019}
}

@inproceedings{sun2023llava,
  title   = {Aligning Large Multimodal Models with Factually Augmented {RLHF}},
  author  = {Sun, Zhiqing and Shen, Sheng and Cao, Shengcao and Liu, Haotian and Li, Chunyuan and Shen, Yikang and others},
  year    = {2024},
  booktitle = {Findings of the Association for Computational Linguistics: ACL 2024},
  pages = {13088--13110}
}

@inproceedings{dai2023instructblip,
  title     = {{InstructBLIP}: Towards General-purpose Vision-Language Models with Instruction Tuning},
  author    = {Dai, Wenliang and Li, Junnan and Li, Dongxu and Tiong, Anthony Meng Huat and Zhao, Junqi and Wang, Weisheng and Li, Boyang and Fung, Pascale and Hoi, Steven},
  booktitle = {Advances in Neural Information Processing Systems (NeurIPS)},
  year      = {2023}
}

@inproceedings{vaswani2017attention,
  author    = {Vaswani, Ashish and Shazeer, Noam and Parmar, Niki and Uszkoreit, Jakob and Jones, Llion and Gomez, Aidan N. and Kaiser, {\L}ukasz and Polosukhin, Illia},
  title     = {Attention Is All You Need},
  booktitle = {Advances in Neural Information Processing Systems (NeurIPS)},
  volume    = {30},
  year      = {2017}
}

@inproceedings{devlin2019bert,
  author    = {Devlin, Jacob and Chang, Ming-Wei and Lee, Kenton and Toutanova, Kristina},
  title     = {{BERT}: Pre-training of Deep Bidirectional Transformers for Language Understanding},
  booktitle = {Proceedings of the 2019 Conference of the North {A}merican Chapter of the Association for Computational Linguistics (NAACL-HLT)},
  pages     = {4171--4186},
  year      = {2019}
}

@article{raffel2020t5,
  author  = {Raffel, Colin and Shazeer, Noam and Roberts, Adam and Lee, Katherine and Narang, Sharan and Matena, Michael and Zhou, Yanqi and Li, Wei and Liu, Peter J.},
  title   = {Exploring the Limits of Transfer Learning with a Unified Text-to-Text Transformer},
  journal = {Journal of Machine Learning Research},
  volume  = {21},
  number  = {140},
  pages   = {1--67},
  year    = {2020}
}

@misc{radford2018improving,
  author       = {Radford, Alec and Narasimhan, Karthik and Salimans, Tim and Sutskever, Ilya},
  title        = {Improving Language Understanding by Generative Pre-Training},
  howpublished = {Technical report, OpenAI},
  year         = {2018}
}

@misc{radford2019language,
  author       = {Radford, Alec and Wu, Jeffrey and Child, Rewon and Luan, David and Amodei, Dario and Sutskever, Ilya},
  title        = {Language Models Are Unsupervised Multitask Learners},
  howpublished = {Technical report, OpenAI},
  year         = {2019}
}

@inproceedings{peters2018deep,
  author    = {Peters, Matthew E. and Neumann, Mark and Iyyer, Mohit and Gardner, Matt and Clark, Christopher and Lee, Kenton and Zettlemoyer, Luke},
  title     = {Deep Contextualized Word Representations},
  booktitle = {Proceedings of the 2018 Conference of the North {A}merican Chapter of the Association for Computational Linguistics (NAACL-HLT)},
  pages     = {2227--2237},
  year      = {2018}
}

@inproceedings{howard2018ulmfit,
  author    = {Howard, Jeremy and Ruder, Sebastian},
  title     = {Universal Language Model Fine-tuning for Text Classification},
  booktitle = {Proceedings of the 56th Annual Meeting of the Association for Computational Linguistics (ACL)},
  pages     = {328--339},
  year      = {2018}
}

@inproceedings{brown2020language,
  author    = {Brown, Tom B. and Mann, Benjamin and Ryder, Nick and Subbiah, Melanie and Kaplan, Jared and Dhariwal, Prafulla and Neelakantan, Arvind and Shyam, Pranav and Sastry, Girish and Askell, Amanda and others},
  title     = {Language Models Are Few-Shot Learners},
  booktitle = {Advances in Neural Information Processing Systems (NeurIPS)},
  volume    = {33},
  pages     = {1877--1901},
  year      = {2020}
}

@misc{openai2023gpt4,
  author = {{OpenAI}},
  title  = {{GPT-4} Technical Report},
  note   = {arXiv:2303.08774},
  year   = {2023}
}

@misc{dubey2024llama3,
  author = {Dubey, Abhimanyu and Jauhri, Abhinav and Pandey, Abhinav and Kadian, Abhishek and others},
  title  = {The {Llama} 3 Herd of Models},
  note   = {arXiv:2407.21783},
  year   = {2024}
}

@misc{team2024gemma2,
  author = {{Gemma Team}},
  title  = {Gemma 2: Improving Open Language Models at a Practical Size},
  note   = {arXiv:2408.00118},
  year   = {2024}
}

@misc{liu2024deepseekv3,
  author = {Liu, Aixin and Feng, Bei and Xue, Bin and Wang, Bingxuan and Wu, Bochao and others},
  title  = {{DeepSeek-V3} Technical Report},
  note   = {arXiv:2412.19437},
  year   = {2024}
}

@inproceedings{muennighoff2023scaling,
  author    = {Muennighoff, Niklas and Rush, Alexander M. and Barak, Boaz and Le Scao, Teven and Tazi, Nouamane and Piktus, Aleksandra and Pyysalo, Sampo and Wolf, Thomas and Raffel, Colin},
  title     = {Scaling Data-Constrained Language Models},
  booktitle = {Advances in Neural Information Processing Systems (NeurIPS)},
  volume    = {36},
  year      = {2023}
}

@misc{hernandez2021transfer,
  author = {Hernandez, Danny and Kaplan, Jared and Henighan, Tom and McCandlish, Sam},
  title  = {Scaling Laws for Transfer},
  note   = {arXiv:2102.01293},
  year   = {2021}
}

@inproceedings{wang2023selfinstruct,
  author    = {Wang, Yizhong and Kordi, Yeganeh and Mishra, Swaroop and Liu, Alisa and Smith, Noah A. and Khashabi, Daniel and Hajishirzi, Hannaneh},
  title     = {Self-Instruct: Aligning Language Models with Self-Generated Instructions},
  booktitle = {Proceedings of the 61st Annual Meeting of the Association for Computational Linguistics (ACL)},
  pages     = {13484--13508},
  year      = {2023}
}

@inproceedings{gudibande2023false,
  author    = {Gudibande, Arnav and Wallace, Eric and Snell, Charlie and Geng, Xinyang and Liu, Hao and Abbeel, Pieter and Levine, Sergey and Song, Dawn},
  title     = {The False Promise of Imitating Proprietary Language Models},
  booktitle = {International Conference on Learning Representations (ICLR)},
  year      = {2024}
}

@inproceedings{min2022rethinking,
  author    = {Min, Sewon and Lyu, Xinxi and Holtzman, Ari and Artetxe, Mikel and Lewis, Mike and Hajishirzi, Hannaneh and Zettlemoyer, Luke},
  title     = {Rethinking the Role of Demonstrations: What Makes In-Context Learning Work?},
  booktitle = {Proceedings of the 2022 Conference on Empirical Methods in Natural Language Processing (EMNLP)},
  pages     = {11048--11064},
  year      = {2022}
}

@inproceedings{christiano2017deep,
  author    = {Christiano, Paul F. and Leike, Jan and Brown, Tom B. and Martic, Miljan and Legg, Shane and Amodei, Dario},
  title     = {Deep Reinforcement Learning from Human Preferences},
  booktitle = {Advances in Neural Information Processing Systems (NeurIPS)},
  volume    = {30},
  year      = {2017}
}

@misc{schulman2017ppo,
  author = {Schulman, John and Wolski, Filip and Dhariwal, Prafulla and Radford, Alec and Klimov, Oleg},
  title  = {Proximal Policy Optimization Algorithms},
  note   = {arXiv:1707.06347},
  year   = {2017}
}

@inproceedings{hong2024orpo,
  author    = {Hong, Jiwoo and Lee, Noah and Thorne, James},
  title     = {{ORPO}: Monolithic Preference Optimization without Reference Model},
  booktitle = {Proceedings of the 2024 Conference on Empirical Methods in Natural Language Processing (EMNLP)},
  pages     = {11170--11189},
  year      = {2024}
}

@inproceedings{houlsby2019parameter,
  author    = {Houlsby, Neil and Giurgiu, Andrei and Jastrzebski, Stanislaw and Morrone, Bruna and de Laroussilhe, Quentin and Gesmundo, Andrea and Attariyan, Mona and Gelly, Sylvain},
  title     = {Parameter-Efficient Transfer Learning for {NLP}},
  booktitle = {Proceedings of the 36th International Conference on Machine Learning (ICML)},
  pages     = {2790--2799},
  year      = {2019},
  volume = {97},
  series = {Proceedings of Machine Learning Research}
}

@inproceedings{dettmers2023qlora,
  author    = {Dettmers, Tim and Pagnoni, Artidoro and Holtzman, Ari and Zettlemoyer, Luke},
  title     = {{QLoRA}: Efficient Finetuning of Quantized {LLMs}},
  booktitle = {Advances in Neural Information Processing Systems (NeurIPS)},
  volume    = {36},
  year      = {2023}
}

@inproceedings{liu2024dora,
  author    = {Liu, Shih-Yang and Wang, Chien-Yi and Yin, Hongxu and Molchanov, Pavlo and Wang, Yu-Chiang Frank and Cheng, Kwang-Ting and Chen, Min-Hung},
  title     = {{DoRA}: Weight-Decomposed Low-Rank Adaptation},
  booktitle = {Proceedings of the 41st International Conference on Machine Learning (ICML)},
  year      = {2024},
  pages = {32100--32121},
  volume = {235},
  series = {Proceedings of Machine Learning Research}
}

@inproceedings{wang2023self,
  author    = {Wang, Xuezhi and Wei, Jason and Schuurmans, Dale and Le, Quoc V. and Chi, Ed H. and Narang, Sharan and Chowdhery, Aakanksha and Zhou, Denny},
  title     = {Self-Consistency Improves Chain of Thought Reasoning in Language Models},
  booktitle = {International Conference on Learning Representations (ICLR)},
  year      = {2023}
}

@misc{brown2024monkeys,
  author = {Brown, Bradley and Juravsky, Jordan and Ehrlich, Ryan and Clark, Ronald and Le, Quoc V. and R{\'e}, Christopher and Mirhoseini, Azalia},
  title  = {Large Language Monkeys: Scaling Inference Compute with Repeated Sampling},
  note   = {arXiv:2407.21787},
  year   = {2024}
}

@misc{openai2024o1,
  author       = {{OpenAI}},
  title        = {Learning to Reason with {LLMs}},
  howpublished = {\url{https://openai.com/index/learning-to-reason-with-llms/}},
  year         = {2024}
}

@misc{cobbe2021gsm8k,
  author = {Cobbe, Karl and Kosaraju, Vineet and Bavarian, Mohammad and Chen, Mark and Jun, Heewoo and Kaiser, Lukasz and Plappert, Matthias and Tworek, Jerry and Hilton, Jacob and Nakano, Reiichiro and others},
  title  = {Training Verifiers to Solve Math Word Problems},
  note   = {arXiv:2110.14168},
  year   = {2021}
}

@inproceedings{guu2020realm,
  author    = {Guu, Kelvin and Lee, Kenton and Tung, Zora and Pasupat, Panupong and Chang, Ming-Wei},
  title     = {{REALM}: Retrieval-Augmented Language Model Pre-Training},
  booktitle = {Proceedings of the 37th International Conference on Machine Learning (ICML)},
  year      = {2020},
  pages = {3929--3938},
  volume = {119},
  series = {Proceedings of Machine Learning Research}
}

@inproceedings{schick2023toolformer,
  author    = {Schick, Timo and Dwivedi-Yu, Jane and Dess{\`\i}, Roberto and Raileanu, Roberta and Lomeli, Maria and Hambro, Eric and Zettlemoyer, Luke and Cancedda, Nicola and Scialom, Thomas},
  title     = {Toolformer: Language Models Can Teach Themselves to Use Tools},
  booktitle = {Advances in Neural Information Processing Systems (NeurIPS)},
  volume    = {36},
  year      = {2023}
}

@inproceedings{yao2023react,
  author    = {Yao, Shunyu and Zhao, Jeffrey and Yu, Dian and Du, Nan and Shafran, Izhak and Narasimhan, Karthik and Cao, Yuan},
  title     = {{ReAct}: Synergizing Reasoning and Acting in Language Models},
  booktitle = {International Conference on Learning Representations (ICLR)},
  year      = {2023}
}

@misc{graves2014ntm,
  author = {Graves, Alex and Wayne, Greg and Danihelka, Ivo},
  title  = {Neural {T}uring Machines},
  note   = {arXiv:1410.5401},
  year   = {2014}
}

@misc{elhage2021circuits,
  author       = {Elhage, Nelson and Nanda, Neel and Olsson, Catherine and Henighan, Tom and Joseph, Nicholas and Mann, Ben and Askell, Amanda and Bai, Yuntao and Chen, Anna and Conerly, Tom and others},
  title        = {A Mathematical Framework for Transformer Circuits},
  howpublished = {Transformer Circuits Thread, \url{https://transformer-circuits.pub/2021/framework/index.html}},
  year         = {2021}
}

@inproceedings{geva2021ffn,
  author    = {Geva, Mor and Schuster, Roei and Berant, Jonathan and Levy, Omer},
  title     = {Transformer Feed-Forward Layers Are Key-Value Memories},
  booktitle = {Proceedings of the 2021 Conference on Empirical Methods in Natural Language Processing (EMNLP)},
  pages     = {5484--5495},
  year      = {2021}
}

@inproceedings{yadav2023ties,
  author    = {Yadav, Prateek and Tam, Derek and Choshen, Leshem and Raffel, Colin and Bansal, Mohit},
  title     = {{TIES}-Merging: Resolving Interference When Merging Models},
  booktitle = {Advances in Neural Information Processing Systems (NeurIPS)},
  volume    = {36},
  year      = {2023}
}

@incollection{mccloskey1989catastrophic,
  author    = {McCloskey, Michael and Cohen, Neal J.},
  title     = {Catastrophic Interference in Connectionist Networks: The Sequential Learning Problem},
  booktitle = {The Psychology of Learning and Motivation},
  volume    = {24},
  pages     = {109--165},
  publisher = {Academic Press},
  year      = {1989}
}

@misc{goodfellow2013empirical,
  author = {Goodfellow, Ian J. and Mirza, Mehdi and Xiao, Da and Courville, Aaron and Bengio, Yoshua},
  title  = {An Empirical Investigation of Catastrophic Forgetting in Gradient-Based Neural Networks},
  note   = {arXiv:1312.6211},
  year   = {2013}
}

@article{kirkpatrick2017overcoming,
  author  = {Kirkpatrick, James and Pascanu, Razvan and Rabinowitz, Neil and Veness, Joel and Desjardins, Guillaume and Rusu, Andrei A. and Milan, Kieran and Quan, John and Ramalho, Tiago and Grabska-Barwinska, Agnieszka and Hassabis, Demis and Clopath, Claudia and Kumaran, Dharshan and Hadsell, Raia},
  title   = {Overcoming Catastrophic Forgetting in Neural Networks},
  journal = {Proceedings of the National Academy of Sciences},
  volume  = {114},
  number  = {13},
  pages   = {3521--3526},
  year    = {2017},
  doi     = {10.1073/pnas.1611835114}
}

@article{parisi2019continual,
  author  = {Parisi, German I. and Kemker, Ronald and Part, Jose L. and Kanan, Christopher and Wermter, Stefan},
  title   = {Continual Lifelong Learning with Neural Networks: A Review},
  journal = {Neural Networks},
  volume  = {113},
  pages   = {54--71},
  year    = {2019}
}

@article{thrun1995lifelong,
  author  = {Thrun, Sebastian and Mitchell, Tom M.},
  title   = {Lifelong Robot Learning},
  journal = {Robotics and Autonomous Systems},
  volume  = {15},
  number  = {1--2},
  pages   = {25--46},
  year    = {1995}
}

@book{chen2018lifelong,
  author    = {Chen, Zhiyuan and Liu, Bing},
  title     = {Lifelong Machine Learning},
  edition   = {2nd},
  series    = {Synthesis Lectures on Artificial Intelligence and Machine Learning},
  publisher = {Morgan \& Claypool},
  year      = {2018}
}

@inproceedings{finn2017maml,
  author    = {Finn, Chelsea and Abbeel, Pieter and Levine, Sergey},
  title     = {Model-Agnostic Meta-Learning for Fast Adaptation of Deep Networks},
  booktitle = {Proceedings of the 34th International Conference on Machine Learning (ICML)},
  pages     = {1126--1135},
  year      = {2017},
  volume = {70},
  series = {Proceedings of Machine Learning Research}
}

@misc{zou2023universal,
  author = {Zou, Andy and Wang, Zifan and Carlini, Nicholas and Nasr, Milad and Kolter, J. Zico and Fredrikson, Matt},
  title  = {Universal and Transferable Adversarial Attacks on Aligned Language Models},
  note   = {arXiv:2307.15043},
  year   = {2023}
}

@inproceedings{perez2022redteaming,
  author    = {Perez, Ethan and Huang, Saffron and Song, Francis and Cai, Trevor and Ring, Roman and Aslanides, John and Glaese, Amelia and McAleese, Nat and Irving, Geoffrey},
  title     = {Red Teaming Language Models with Language Models},
  booktitle = {Proceedings of the 2022 Conference on Empirical Methods in Natural Language Processing (EMNLP)},
  year      = {2022},
  pages = {3419--3448}
}

@misc{hinton2015distilling,
  author = {Hinton, Geoffrey and Vinyals, Oriol and Dean, Jeff},
  title  = {Distilling the Knowledge in a Neural Network},
  note   = {arXiv:1503.02531},
  year   = {2015}
}

@inproceedings{kim2016seqkd,
  author    = {Kim, Yoon and Rush, Alexander M.},
  title     = {Sequence-Level Knowledge Distillation},
  booktitle = {Proceedings of the 2016 Conference on Empirical Methods in Natural Language Processing (EMNLP)},
  pages     = {1317--1327},
  year      = {2016}
}

@inproceedings{agarwal2024gkd,
  author    = {Agarwal, Rishabh and Vieillard, Nino and Zhou, Yongchao and Stanczyk, Piotr and Ramos, Sabela and Geist, Matthieu and Bachem, Olivier},
  title     = {On-Policy Distillation of Language Models: Learning from Self-Generated Mistakes},
  booktitle = {International Conference on Learning Representations (ICLR)},
  year      = {2024}
}

@inproceedings{gu2024minillm,
  author    = {Gu, Yuxian and Dong, Li and Wei, Furu and Huang, Minlie},
  title     = {{MiniLLM}: Knowledge Distillation of Large Language Models},
  booktitle = {International Conference on Learning Representations (ICLR)},
  year      = {2024}
}

@misc{zhao2026opsd,
  author = {Zhao, Siyan and Xie, Zhihui and Liu, Mengchen and Huang, Jing and Pang, Guan and Chen, Feiyu and Grover, Aditya},
  title  = {Self-Distilled Reasoner: On-Policy Self-Distillation for Large Language Models},
  note   = {arXiv:2601.18734},
  year   = {2026}
}

@inproceedings{sun2020ttt,
  author    = {Sun, Yu and Wang, Xiaolong and Liu, Zhuang and Miller, John and Efros, Alexei A. and Hardt, Moritz},
  title     = {Test-Time Training with Self-Supervision for Generalization under Distribution Shifts},
  booktitle = {Proceedings of the 37th International Conference on Machine Learning (ICML)},
  pages     = {9229--9248},
  year      = {2020}
}

@inproceedings{sorscher2022pruning,
  author    = {Sorscher, Ben and Geirhos, Robert and Shekhar, Shashank and Ganguli, Surya and Morcos, Ari S.},
  title     = {Beyond Neural Scaling Laws: Beating Power Law Scaling via Data Pruning},
  booktitle = {Advances in Neural Information Processing Systems (NeurIPS)},
  volume    = {35},
  year      = {2022}
}

@book{hutcheon2006adaptation,
  author    = {Hutcheon, Linda},
  title     = {A Theory of Adaptation},
  publisher = {Routledge},
  address   = {New York},
  year      = {2006}
}

@book{sanders2006adaptation,
  author    = {Sanders, Julie},
  title     = {Adaptation and Appropriation},
  publisher = {Routledge},
  address   = {London},
  year      = {2006}
}

@article{kovachki2023neural,
  author  = {Kovachki, Nikola and Li, Zongyi and Liu, Burigede and Azizzadenesheli, Kamyar and Bhattacharya, Kaushik and Stuart, Andrew and Anandkumar, Anima},
  title   = {Neural Operator: Learning Maps Between Function Spaces With Applications to {PDEs}},
  journal = {Journal of Machine Learning Research},
  volume  = {24},
  number  = {89},
  pages   = {1--97},
  year    = {2023}
}

@misc{kovachki2024operator,
  author = {Kovachki, Nikola B. and Lanthaler, Samuel and Stuart, Andrew M.},
  title  = {Operator Learning: Algorithms and Analysis},
  note   = {arXiv:2402.15715},
  year   = {2024}
}

@article{ortega2018graph,
  author  = {Ortega, Antonio and Frossard, Pascal and Kova{\v{c}}evi{\'c}, Jelena and Moura, Jos{\'e} M. F. and Vandergheynst, Pierre},
  title   = {Graph Signal Processing: Overview, Challenges, and Applications},
  journal = {Proceedings of the IEEE},
  volume  = {106},
  number  = {5},
  pages   = {808--828},
  year    = {2018}
}

@inproceedings{dasoulas2021learning,
  author    = {Dasoulas, George and Lutzeyer, Johannes F. and Vazirgiannis, Michalis},
  title     = {Learning Parametrised Graph Shift Operators},
  booktitle = {International Conference on Learning Representations (ICLR)},
  year      = {2021}
}

@inproceedings{malladi2023kernel,
  title     = {A Kernel-Based View of Language Model Fine-Tuning},
  author    = {Malladi, Sadhika and Wettig, Alexander and Yu, Dingli and Chen, Danqi and Arora, Sanjeev},
  booktitle = {Proceedings of the 40th International Conference on Machine Learning},
  series    = {PMLR},
  volume    = {202},
  pages     = {23610--23641},
  year      = {2023}
}

@inproceedings{jang2024lora,
  title     = {{LoRA} Training in the {NTK} Regime has No Spurious Local Minima},
  author    = {Jang, Uijeong and Lee, Jason D. and Ryu, Ernest K.},
  booktitle = {Proceedings of the 41st International Conference on Machine Learning},
  series    = {PMLR},
  volume    = {235},
  pages     = {21306--21328},
  year      = {2024}
}

@inproceedings{lee2019wide,
  title     = {Wide Neural Networks of Any Depth Evolve as Linear Models Under Gradient Descent},
  author    = {Lee, Jaehoon and Xiao, Lechao and Schoenholz, Samuel and Bahri, Yasaman and Novak, Roman and Sohl-Dickstein, Jascha and Pennington, Jeffrey},
  booktitle = {Advances in Neural Information Processing Systems},
  volume    = {32},
  year      = {2019}
}

@inproceedings{evron2022catastrophic,
  title     = {How Catastrophic Can Catastrophic Forgetting Be in Linear Regression?},
  author    = {Evron, Itay and Moroshko, Edward and Ward, Rachel and Srebro, Nathan and Soudry, Daniel},
  booktitle = {Proceedings of the 35th Conference on Learning Theory},
  series    = {PMLR},
  volume    = {178},
  pages     = {4028--4079},
  year      = {2022}
}

@book{vonneumann1950functional,
  title     = {Functional Operators, Volume {II}: The Geometry of Orthogonal Spaces},
  author    = {von Neumann, John},
  series    = {Annals of Mathematics Studies},
  number    = {22},
  publisher = {Princeton University Press},
  year      = {1950}
}

@article{kayalar1988error,
  title   = {Error Bounds for the Method of Alternating Projections},
  author  = {Kayalar, Selahattin and Weinert, Howard L.},
  journal = {Mathematics of Control, Signals, and Systems},
  volume  = {1},
  number  = {1},
  pages   = {43--59},
  year    = {1988},
  doi = {10.1007/BF02551235}
}

@book{deutsch2001best,
  title     = {Best Approximation in Inner Product Spaces},
  author    = {Deutsch, Frank},
  series    = {CMS Books in Mathematics},
  publisher = {Springer},
  year      = {2001}
}

@misc{bauschke2026friedrichs,
  title         = {A Short Proof of {F}riedrichs Angle Duality},
  author        = {Bauschke, Heinz H. and Khan, Amaan and Moursi, Walaa M.},
  year          = {2026},
  eprint        = {2612.05052},
  archivePrefix = {arXiv},
  note = {\href{https://arxiv.org/abs/2612.05052}{arXiv:2612.05052}}
}

@inproceedings{arditi2024refusal,
  title     = {Refusal in Language Models Is Mediated by a Single Direction},
  author    = {Arditi, Andy and Obeso, Oscar and Syed, Aaquib and Paleka, Daniel and Panickssery, Nina and Gurnee, Wes and Nanda, Neel},
  booktitle = {Advances in Neural Information Processing Systems},
  volume    = {37},
  year      = {2024}
}

@inproceedings{melnyk2024distributional,
  title     = {Distributional Preference Alignment of {LLM}s via Optimal Transport},
  author    = {Melnyk, Igor and Mroueh, Youssef and Belgodere, Brian and Rigotti, Mattia and Nitsure, Apoorva and Yurochkin, Mikhail and Greenewald, Kristjan and Navratil, Jiri and Ross, Jarret},
  booktitle = {Advances in Neural Information Processing Systems},
  volume    = {37},
  year      = {2024}
}

@inproceedings{sweeney2026geometry,
  title     = {The Geometry of Sequential Learning: {L}ie-Bracket Prediction of Transfer Order},
  author    = {Sweeney, John},
  booktitle = {Proceedings of the 43rd International Conference on Machine Learning},
  series    = {PMLR},
  volume    = {306},
  pages     = {117806--117825},
  year      = {2026}
}

@misc{rukhovich2025commute,
  title         = {Commute Your Domains: Trajectory Optimality Criterion for Multi-Domain Learning},
  author        = {Rukhovich, Alexey and Podolskiy, Alexander and Piontkovskaya, Irina},
  year          = {2025},
  eprint        = {2501.15556},
  archivePrefix = {arXiv},
  note          = {\href{https://arxiv.org/abs/2501.15556}{arXiv:2501.15556}. NeurIPS 2024 Workshop on Mathematics of Modern Machine Learning}
}

@misc{chen2026rsi,
  title={Recursive Self-Improvement in {AI}: From Bounded Self-Refinement to Autonomous Research Loops},
  author={Chen, Mingguang and Wang, Licheng and Qu, Bo}, year={2026}, eprint={2607.07663}, archivePrefix={arXiv},
  note = {\href{https://arxiv.org/abs/2607.07663}{arXiv:2607.07663}}
}

@misc{ren2026selfimprovements,
  title={Self-Improvements in Modern Agentic Systems: A Survey},
  author={Ren, Zhe and Chen, Yimeng and Guo, Dandan and others}, year={2026}, eprint={2607.13104}, archivePrefix={arXiv},
  note = {\href{https://arxiv.org/abs/2607.13104}{arXiv:2607.13104}}
}

@misc{liu2026roadmap,
  title={What Improves, Who Drives It: A Roadmap Towards Reliable Recursive Self-Improvement},
  author={Liu, Zhaoxu and Feng, Yuyuan and Huang, Sihan and others}, year={2026}, eprint={2611.37168}, archivePrefix={arXiv},
  note = {\href{https://arxiv.org/abs/2611.37168}{arXiv:2611.37168}}
}

@misc{tang2026gai,
  title={Generalized Agent Iteration: One Formal Framework for Iterative Policy Improvement and Recursive Self-Improvement},
  author={Tang, Hongyao and Ma, Yi and Li, Pengyi and Yuan, Yifu}, year={2026}, eprint={2609.13406}, archivePrefix={arXiv},
  note = {\href{https://arxiv.org/abs/2609.13406}{arXiv:2609.13406}}
}

@misc{lu2026verification,
  title={Verification and Self-Improvement in Agentic {AI}: Foundations and Limits},
  author={Lu, Chien-Ping}, year={2026}, eprint={2610.10611}, archivePrefix={arXiv},
  note = {\href{https://arxiv.org/abs/2610.10611}{arXiv:2610.10611}}
}

@misc{zenil2026limits,
  title={On the Limits of Self-Improving in Large Language Models: The Singularity Is Not Near Without Symbolic Model Synthesis},
  author={Zenil, Hector}, year={2026}, eprint={2601.05280}, archivePrefix={arXiv},
  note = {\href{https://arxiv.org/abs/2601.05280}{arXiv:2601.05280}}
}

@misc{scrivens2026information,
  title={Information-Theoretic Limits of Safety Verification for Self-Improving Systems},
  author={Scrivens, Arsenios}, year={2026}, eprint={2603.28650}, archivePrefix={arXiv},
  note = {\href{https://arxiv.org/abs/2603.28650}{arXiv:2603.28650}}
}

@misc{schaul2024boundless,
  title={Boundless {S}ocratic Learning with Language Games},
  author={Schaul, Tom}, year={2024}, eprint={2411.16905}, archivePrefix={arXiv},
  note = {\href{https://arxiv.org/abs/2411.16905}{arXiv:2411.16905}}
}

@inproceedings{zhang2025darwin,
  title={Darwin {G}\"odel Machine: Open-Ended Evolution of Self-Improving Agents},
  author={Zhang, Jenny and Hu, Shengran and Lu, Cong and Lange, Robert and Clune, Jeff},
  booktitle={International Conference on Learning Representations}, year={2026}}

@inproceedings{rank2026posttrainbench,
  title={{PostTrainBench}: Can {LLM} Agents Automate {LLM} Post-Training?},
  author={Rank, Ben and Bhatnagar, Hardik and Prabhu, Ameya and Eisenberg, Shira and Nguyen, Karina and Bethge, Matthias and Andriushchenko, Maksym},
  booktitle={Proceedings of the 43rd International Conference on Machine Learning}, series={PMLR}, volume={306}, pages={103808--103823}, year={2026}}

@misc{jain2026cliff,
  title={The Self-Verification Cliff: Generation Outpaces Self-Selection in Frontier {LLM}s, and It Widens With Capability},
  author={Jain, Arihant}, year={2026}, howpublished={ICML 2026 workshop}}

@misc{guo2026selfauthored,
  title={Self-Authored Verification Is Unreliable in Heuristic Self-Improving Agents},
  author={Guo, Diandian and Cao, Cong and Yuan, Fangfang and Wang, Yingqi and Wang, Yueshan and Wang, Dakui}, year={2026}, eprint={2607.24300}, archivePrefix={arXiv},
  note = {\href{https://arxiv.org/abs/2607.24300}{arXiv:2607.24300}}
}

@inproceedings{saunshi2025reasoning,
  title={Reasoning with Latent Thoughts: On the Power of Looped Transformers},
  author={Saunshi, Nikunj and Dikkala, Nishanth and Li, Zhiyuan and Kumar, Sanjiv and Reddi, Sashank J.},
  booktitle={International Conference on Learning Representations}, year={2025}}

@inproceedings{geiping2025scaling,
  title={Scaling up Test-Time Compute with Latent Reasoning: A Recurrent Depth Approach},
  author={Geiping, Jonas and McLeish, Sean and Jain, Neel and Kirchenbauer, John and Singh, Siddharth and Bartoldson, Brian and Kailkhura, Bhavya and Bhatele, Abhinav and Goldstein, Tom},
  booktitle={Advances in Neural Information Processing Systems}, volume={38}, year={2025}}

@misc{zhu2025ouro,
  title={Scaling Latent Reasoning via Looped Language Models},
  author={Zhu, Rui-Jie and Wang, Zixuan and Hua, Kai and Zhang, Tianyu and Li, Ziniu and Que, Haoran and Wei, Boyi and others}, year={2025}, eprint={2510.25741}, archivePrefix={arXiv},
  note = {\href{https://arxiv.org/abs/2510.25741}{arXiv:2510.25741}}
}

@misc{mcleish2025retrofitted,
  title={Teaching Pretrained Language Models to Think Deeper with Retrofitted Recurrence},
  author={McLeish, Sean and Li, Ang and Kirchenbauer, John and Kalra, Dayal Singh and Bartoldson, Brian R. and Kailkhura, Bhavya and Schwarzschild, Avi and Geiping, Jonas and Goldstein, Tom and Goldblum, Micah},
  year={2025}, eprint={2511.07384}, archivePrefix={arXiv}, note={\href{https://arxiv.org/abs/2511.07384}{arXiv:2511.07384}. NeurIPS 2025 workshop}}

@inproceedings{labovich2026stability,
  title={Stability and Generalization in Looped Transformers},
  author={Labovich, Asher}, booktitle={Advances in Neural Information Processing Systems}, year={2026}}

@misc{movahedi2026fixed,
  title={Fixed-Point Reasoners: Stable and Adaptive Deep Looped Transformers},
  author={Movahedi, Sajad and Milovanovi\'c, Vera and Libo Feigin, Shlomo and Theus, Alexander and Hofmann, Thomas and Boeva, Valentina and Rusch, T. Konstantin and Orvieto, Antonio},
  year={2026}, eprint={2606.18206}, archivePrefix={arXiv},
  note = {\href{https://arxiv.org/abs/2606.18206}{arXiv:2606.18206}}
}

@misc{zhuang2026trt,
  title={Test-time Recursive Thinking: Self-Improvement without External Feedback},
  author={Zhuang, Yufan and Singh, Chandan and Liu, Liyuan and Shen, Yelong and Zhang, Dinghuai and Shang, Jingbo and Gao, Jianfeng and Chen, Weizhu},
  year={2026}, eprint={2602.03094}, archivePrefix={arXiv},
  note = {\href{https://arxiv.org/abs/2602.03094}{arXiv:2602.03094}}
}

@misc{zhu2025latent,
  title={A Survey on Latent Reasoning},
  author={Zhu, Rui-Jie and Peng, Tianhao and Cheng, Tianhao and Qu, Xingwei and Huang, Jinfa and others}, year={2025}, eprint={2507.06203}, archivePrefix={arXiv},
  note = {\href{https://arxiv.org/abs/2507.06203}{arXiv:2507.06203}}
}

@article{amari1998natural,
  title={Natural Gradient Works Efficiently in Learning},
  author={Amari, Shun-ichi}, journal={Neural Computation}, volume={10}, number={2}, pages={251--276}, year={1998}}

@inproceedings{huang2025sharpening,
  title={Self-Improvement in Language Models: The Sharpening Mechanism},
  author={Huang, Audrey and Block, Adam and Foster, Dylan J. and Rohatgi, Dhruv and Zhang, Cyril and Simchowitz, Max and Ash, Jordan and Krishnamurthy, Akshay},
  booktitle={International Conference on Learning Representations}, year={2025}}

@inproceedings{song2025mind,
  title={Mind the Gap: Examining the Self-Improvement Capabilities of Large Language Models},
  author={Song, Yuda and Zhang, Hanlin and Eisenach, Carson and Kakade, Sham and Foster, Dean and Ghai, Udaya},
  booktitle={International Conference on Learning Representations}, year={2025}}

@misc{chen2026sampling,
  title={How Sampling Shapes {LLM} Alignment: From One-Shot Optima to Iterative Dynamics},
  author={Chen, Yurong and He, Yu and Jordan, Michael I. and Yao, Fan}, year={2026}, eprint={2602.12180}, archivePrefix={arXiv},
  note = {\href{https://arxiv.org/abs/2602.12180}{arXiv:2602.12180}}
}

@misc{fu2026selfrewarding,
  title={Why Self-Rewarding Works: Theoretical Guarantees for Iterative Alignment of Language Models},
  author={Fu, Shi and Wang, Yingjie and Hu, Shengchao and Wang, Peng and Tao, Dacheng}, year={2026}, eprint={2601.22513}, archivePrefix={arXiv},
  note = {\href{https://arxiv.org/abs/2601.22513}{arXiv:2601.22513}}
}

@misc{ding2026collective,
  title={Collective Dynamics of Self-Reinforcement: How Cross-Task Coupling Drives Policy Collapse in Unsupervised {RLVR}},
  author={Ding, Peize}, year={2026}, eprint={2610.37553}, archivePrefix={arXiv},
  note = {\href{https://arxiv.org/abs/2610.37553}{arXiv:2610.37553}}
}

@misc{zhao2026unified,
  title={Large Language Model Post-Training: A Unified View of Off-Policy and On-Policy Learning},
  author={Zhao, Shiwan and Wang, Zhihu and Zhao, Xuyang and Zhou, Jiaming and Xu, Caiyue and Liu, Chenfei and Zhang, Liting and Jia, Yuhang and Zhang, Yanzhe and Yu, Hualong and Xu, Zichen and Li, Qicheng and Qin, Yong},
  year={2026}, eprint={2604.07941}, archivePrefix={arXiv},
  note = {\href{https://arxiv.org/abs/2604.07941}{arXiv:2604.07941}}
}

@misc{pu2026trustworthy,
  title={Trustworthy Recursive Self-Improvement in the Era of Large Models: Foundation, Risks, Evaluation and Open Challenges},
  author={Pu, Jiayue and Gao, Ang and Bai, Jinyi and Wang, Qipeng and Wen, Tongyu and Zhao, Jiahao and Qu, Keyu and Zhang, Junhao and Shen, Chenglei and Sun, Zhongxiang and Xu, Jun and Zhang, Xiao},
  year={2026}, eprint={2610.35193}, archivePrefix={arXiv},
  note = {\href{https://arxiv.org/abs/2610.35193}{arXiv:2610.35193}}
}

@misc{azizi2026looped,
  title={Looped Language Models: A Survey and Meta-Analysis of Recurrent-Depth Transformers},
  author={Azizi, Seyedarmin and Baghaei Potraghloo, Erfan and Pedram, Massoud},
  year={2026}, howpublished={Preprints.org, 202610.1404}, note={Not peer-reviewed}}

@misc{le2026looped,
  title={Looped Transformers: Architecture, Training, and Inference},
  author={Le, Minh and Doan, Truong Giang and Dao, Bao-Ngoc and Xuan, Minh Chu and Nguyen, Binh Anh and Long, Pham Chau and Nguyen, Huy Huu and Tran, Quyen and Dao, Quan and Liu, Yong and Metaxas, Dimitris N. and Chen, Jieyang and Lin, Yingyan Celine and Van, Linh Ngo},
  year={2026}, eprint={2611.35712}, archivePrefix={arXiv},
  note = {\href{https://arxiv.org/abs/2611.35712}{arXiv:2611.35712}}
}

@misc{lu2026loopedsurvey,
  title={Looped Transformers: Architectures, Reusable Computation, and Evidence},
  author={Lu, Xiaoxuan and Huang, Zhi and Wang, Yulin and Wen, Chengge and Chen, Haoming and Yu, Yao and Meng, Jiayue and Deng, Bangjie and Zhao, Rongwen and Lin, Hongshan and Kan, Yuhong and Chen, Wenjun and Liang, Liying and Liu, Qi},
  year={2026}, howpublished={Preprints.org, 202611.3082}, note={Not peer-reviewed}}

@misc{shi2026looped,
  title={Looped Transformers: From Parameter Sharing to Useful Computation},
  author={Shi, Jingze and Peng, Zhangyang and Zhou, Bowen and Cui, Yukun and Ying, Shuangshuang and Deng, Zhiwen and Qi, Yanlin and Wu, Haiming and Du, Xuanzheng and Chen, Haoxian and Zhang, Jialing and Wang, Lu and Li, Xianduo and Han, Dongxu and Liu, Hongyu and Yu, Yang and Xu, Yao and Peng, Botao and Yang, Jian and Zhang, Feng and Du, Xiaoyong and Zhang, Wentao and Li, Guoliang and Gao, Tiezhu and Wang, Liangdong and Luo, Yuyu and Liu, Guang and Lin, Yonghua},
  year={2026}, howpublished={Preprints.org, 202612.0738}, note={Not peer-reviewed}}

@inproceedings{sweeney2026commutator,
  title     = {Commutator Memory: Sparse, Path-Local Reading and Steering in Language Models},
  author    = {Sweeney, John},
  booktitle = {Advances in Neural Information Processing Systems (NeurIPS)},
  year      = {2026}
}

@misc{chen2026freerecipe,
  title         = {The Free-Recipe Limit: Every Recipe Effect Measures Which Premise of an Idealised Learner Broke},
  author        = {Chen, Wenhui and Chen, Jianlin and Lin, Ziyao and Vong, Chi Man},
  year          = {2026},
  eprint        = {2609.26160},
  archivePrefix = {arXiv},
  note = {\href{https://arxiv.org/abs/2609.26160}{arXiv:2609.26160}}
}

@misc{kelbel2026regret,
  title         = {Regret-Me-Not: Certifying Training Order via Subset-{B}ellman Inequalities},
  author        = {Kelbel, Frederik and Archer, Denali and Russo, Alessandra},
  year          = {2026},
  eprint        = {2612.10093},
  archivePrefix = {arXiv},
  note = {\href{https://arxiv.org/abs/2612.10093}{arXiv:2612.10093}}
}

\appendix

\section{Proofs}
\label{app:proofs}

The accompanying script illustrates selected identities on synthetic
examples. The proofs below do not rely on numerical checks.

\subsection{Lemma~\ref{lem:tilt} and Corollary~\ref{cor:erosion}}

Fix $x$.
For any $\pi$ absolutely continuous with respect to $\pi_0$,
$\log(\pi_\beta/\pi_0)=r/\beta-\log Z_\beta$, so
$\KL(\pi\|\pi_\beta)=\KL(\pi\|\pi_0)-\E_\pi[r]/\beta+\log Z_\beta$ and
\[
  \E_\pi[r]-\beta\,\KL(\pi\|\pi_0)=\beta\log Z_\beta-\beta\,\KL(\pi\|\pi_\beta).
\]
The right side is maximised uniquely at $\pi=\pi_\beta$.
Let $\lambda=1/\beta$ and $\Lambda(\lambda)=\log\E_{\pi_0}[e^{\lambda r}]$.
Then $\E_{\pi_\beta}[r]=\Lambda'(\lambda)$ and
$\KL(\pi_\beta\|\pi_0)=\lambda\Lambda'(\lambda)-\Lambda(\lambda)$, with
derivatives $\Lambda''(\lambda)=\Var_{\pi_\beta}(r)\ge0$ and
$\lambda\Lambda''(\lambda)\ge0$.

For Corollary~\ref{cor:erosion}, the lemma with reference $\pi_{k-1}$
gives $\pi_k\propto\pi_{k-1}e^{r/\beta}$, and induction gives
$\pi_k\propto\pi_0e^{kr/\beta}$.

For Corollary~\ref{cor:amplification},
$\pi_\beta(E)=\E_{\pi_0}[\mathbf{1}_E\,e^{r/\beta}]/Z_\beta
\le\pi_0(E)\,e^{r_{\max}/\beta}/e^{r_{\min}/\beta}$, since
$Z_\beta\ge e^{r_{\min}/\beta}$.
The density $e^{r/\beta}/Z_\beta$ is strictly positive and finite, so the
supports coincide.
The $k$-round factor follows from Corollary~\ref{cor:erosion}.
\qed

\subsection{Propositions~\ref{prop:kernelproj}, \ref{prop:iproj}, and~\ref{prop:movingtarget}}

\emph{Proposition~\ref{prop:kernelproj}.}
Under Assumption~\ref{ass:kernel}, $\nabla L_a(\theta)=J_a^\top
\rho(\theta)$ with residual $\rho(\theta)=J_a\theta-b_a$, so
$\dot\rho=J_a\dot\theta=-K_a\rho$ and $\rho(\tau)=e^{-\tau K_a}\rho(0)$.
Integrating $\dot\theta=-P_aJ_a^\top\rho$ gives~(i); $K_a\succ0$ gives
the limit.
For~(ii), write an increment in $\rng P_a$ as $P_a^{1/2}v$; the
constraint $J_a(\theta+P_a^{1/2}v)=b_a$ is
$J_aP_a^{1/2}v=-\rho(\theta)$, whose minimum-norm solution is
$v=-P_a^{1/2}J_a^\top K_a^{-1}\rho(\theta)$, giving $\Pi_a(\theta)$.
In function space the increment is $h(x)=J(x)P_a^{1/2}v$, and
$\norm{h}_{\Hil_{k_{P_a}}}=\min\{\norm{v}:h=J(\cdot)P_a^{1/2}v\}$, so the
minimum-norm interpolating increment is the image of the minimum-norm
$v$.
For~(iii), $\rho(\Pi_a(\theta))=0$, so a second application does not
move; substituting $b_a=J_ac$ gives
$\Pi_a(\theta)=(I-Q_a)\theta+Q_ac$; $Q_a^2=Q_a$ since
$J_aP_aJ_a^\top K_a^{-1}=I$; and with $P_a=I$, $Q_a$ is symmetric and
idempotent with range $\rng J_a^\top$.
For~(iv), applying the time-$\tau$ map twice gives residual
$e^{-2\tau K_a}\rho(0)\neq e^{-\tau K_a}\rho(0)$ unless $\rho(0)=0$.
For~(v), with $W=W_0+BA$, $\nabla_AL=B^\top\nabla_WL=0$ at $B=0$ and
$\nabla_BL=\nabla_WL\,A^\top$; with $A=A_0$ fixed,
$\dot W=\dot BA_0=-\nabla_WL\,A_0^\top A_0$, a symmetric positive
semidefinite map of $\nabla_WL$ with range $\{DA_0\}$.

\emph{Proposition~\ref{prop:iproj}.}
$\log(\pi_\beta/\pi_0)=r/\beta-\log Z_\beta$, so for $\pi\in\mathcal{L}_m$,
$\E_\pi[\log(\pi_\beta/\pi_0)]=m/\beta-\log Z_\beta=\KL(\pi_\beta\|\pi_0)$.
Hence
$\KL(\pi\|\pi_0)=\KL(\pi\|\pi_\beta)+\E_\pi[\log(\pi_\beta/\pi_0)]$ gives
\eqref{eq:pythagoras}, and uniqueness follows because
$\KL(\pi\|\pi_\beta)=0$ only at $\pi=\pi_\beta$.
The output depends only on $(\pi_0,r,\beta)$, none of which the map
writes, so it is a retraction.

\emph{Proposition~\ref{prop:movingtarget}.}
(i)~$T(T(s))$ minimises $d(\cdot,T(s))$ over $C(T(s))$; if
$T(s)\in C(T(s))$ the minimum value $0$ is attained at $T(s)$, and
uniqueness gives $T(T(s))=T(s)$; conversely $T(T(s))\in C(T(s))$.
(ii)~If $C$ does not depend on $W(T)$, then $C(T(s))=C(s)\ni T(s)$; with
the anchor in $W(T)$ apply~(i), and with the anchor outside $W(T)$ both
applications solve the same problem.
(iii)~For $w\in\{0,1\}$, $\min\{\KL(q\|\pi):q(w=0)=0\}$ is attained at
$\pi w/\E_\pi[w]$, the restriction of $\pi$ to the accepted set,
renormalised; the constraint set does not depend on $\pi$, and~(ii)
applies. For $w>0$, the map is the tilt of $\pi$ by $\log w$ at unit
temperature, hence by Proposition~\ref{prop:iproj} the information
projection of $\pi$ onto $\{q:\E_q[\log w]=\E_{T(\pi)}[\log w]\}$. The
mean of $\log w$ along the tilt family has derivative equal to its
variance, which is positive unless $\log w$ is almost surely constant,
so $\E_{T(T(\pi))}[\log w]>\E_{T(\pi)}[\log w]$ and $T(\pi)\notin
C(T(\pi))$; by~(i), $T\circ T\ne T$ at $\pi$.
(iv)~is the same argument with $r/\beta$ in place of $\log w$.
\qed

\subsection{Proposition~\ref{prop:horizon} and Corollary~\ref{cor:alternate}}

With $c\in\mathcal{A}_a\cap\mathcal{A}_b$, $\nabla L_i(\theta)=H_i(\theta-c)$,
so the flow of $i$ is the linear map $\theta\mapsto c+e^{-\tau G_i}
(\theta-c)$; composing the two maps in both orders and subtracting gives
\eqref{eq:horizon}.
(i)~Expanding the exponentials,
$e^{-tG_b}e^{-sG_a}-e^{-sG_a}e^{-tG_b}=st(G_bG_a-G_aG_b)+O(st(s+t))$;
with $g_i=H_i(\theta_0-c)$,
$P_bH_bP_ag_a-P_aH_aP_bg_b=(G_bG_a-G_aG_b)(\theta_0-c)$.
(ii)~By Proposition~\ref{prop:kernelproj}(i),
$e^{-\tau G_i}=I-P_iJ_i^\top K_i^{-1}(I-e^{-\tau K_i})J_i\to I-Q_i$, and
$(I-Q_b)(I-Q_a)-(I-Q_a)(I-Q_b)=Q_bQ_a-Q_aQ_b$.
(iii)~If $G_aG_b=G_bG_a$, their exponentials commute.
Conversely, if the gap vanishes for all $s,t$ and all $\theta_0$, the
mixed derivative at $s=t=0$ gives $G_bG_a-G_aG_b=0$.
For strictness, take two tasks with the same row space and different
Gram matrices, $J_b=MJ_a$ with $M$ invertible and $M^\top M$ not a
multiple of $I$: then $Q_a=Q_b$ commute, while
$G_aG_b\neq G_bG_a$ in general.
(iv)~$J_a(I-Q_a)=0$ gives
$J_a(I-Q_b)(I-Q_a)(\theta_0-c)=-J_aQ_b(I-Q_a)(\theta_0-c)$, and
$r_b=J_b(I-Q_a)(\theta_0-c)$ gives the second form.
With $P_a=P_b=I$, $J_aQ_b(I-Q_a)=0$ if and only if $Q_b$ maps
$\rng(I-Q_a)$ into $\ker J_a=\rng(I-Q_a)$, that is, if and only if the
symmetric $Q_b$ leaves the range of $Q_a$ invariant, which for
orthogonal projectors is equivalent to $Q_aQ_b=Q_bQ_a$.

For Corollary~\ref{cor:alternate}, translate by $c$: the iteration is
$(I-Q_b)(I-Q_a)$ applied to $\theta_k-c$, a product of orthogonal
projectors onto $\ker J_b$ and $\ker J_a$, which by von Neumann's theorem
converges to the projector onto $\ker J_a\cap\ker J_b
=(\rng J_a^\top+\rng J_b^\top)^\perp$, that is, to $I-Q_{ab}$.
Joint converged training is Proposition~\ref{prop:kernelproj} applied to
the stacked data, whose limit is the Euclidean projection onto
$\mathcal{A}_a\cap\mathcal{A}_b$; this needs the stacked kernel to be
invertible.
The rate is the Kayalar--Weinert equality for the null spaces, and
Friedrichs angle duality transfers the angle to the row spaces.
\qed

\subsection{Proposition~\ref{prop:noncommute} and Corollary~\ref{cor:order}}

Since $L_i\in C^4$, each $V_i\in C^3$, and the flow satisfies, uniformly
for $\theta$ near $\theta_0$,
\[
  \Phi_i^{\tau}(\theta)=\theta+\tau V_i(\theta)
  +\tfrac{\tau^2}{2}DV_i(\theta)V_i(\theta)+O(\tau^3).
\]
Substituting $\Phi_a^{s}(\theta_0)$ into the expansion of $\Phi_b^{t}$
and expanding $V_b$ about $\theta_0$,
\[
  \Phi_b^{t}\Phi_a^{s}(\theta_0)=\theta_0+sV_a+tV_b+st\,DV_b\,V_a
  +\tfrac{s^2}{2}DV_aV_a+\tfrac{t^2}{2}DV_bV_b+O\bigl((s+t)^3\bigr),
\]
with all terms evaluated at $\theta_0$.
Exchanging the roles of $a$ and $b$ and subtracting leaves
$st\,(DV_bV_a-DV_aV_b)$ at second order.
The difference $G(s,t)$ of the two compositions is $C^3$ and vanishes
when $s=0$ or $t=0$; hence $G(s,t)=st\,K(s,t)$ with $K\in C^1$, and
$K(s,t)=K(0,0)+O(s+t)$, which gives the stated remainder.
With $V_i=-P_i\nabla L_i$ we have $DV_i=-P_iH_i$, so
$DV_bV_a-DV_aV_b=P_bH_bP_ag_a-P_aH_aP_bg_b$.

For the behavioural statement, write
$\Delta=\theta_{ba}-\theta_{ab}=O(st)$.
Then
$f_{ba}-f_{ab}=Df(\theta_{ab})\Delta+O(\norm{\Delta}^2)$ and
$Df(\theta_{ab})=J_0+O(s+t)$, so
$f_{ba}-f_{ab}=st\,J_0[V_a,V_b]+O(st(s+t))$.
The corollary is the same argument with $L_\star$ in place of $f$.
For single gradient steps of sizes $s$ and $t$ the second-order
self-terms are absent and the cross term is unchanged.
\qed

\subsection{Proposition~\ref{prop:filter} and Corollary~\ref{cor:verifier}}

(i) Induction on the update rule.
Let $Z_t=\E_{\pi_0}[w^t]$, so $\pi_t=\pi_0w^t/Z_t$.

(ii) $\alpha_t=Z_{t+1}/Z_t$.
By the Cauchy--Schwarz inequality,
$Z_{t+1}=\E_{\pi_0}[w^{t/2}w^{(t+2)/2}]\le\sqrt{Z_tZ_{t+2}}$, so
$Z_{t+1}/Z_t\le Z_{t+2}/Z_{t+1}$.

(iii) For real $\lambda>0$ let
$\Lambda(\lambda)=\log\E_{\pi_0}[w^{\lambda}]$, with $w^\lambda=0$ where
$w=0$.
As in the proof of Lemma~\ref{lem:tilt},
$\KL(\pi_\lambda\|\pi_0)=\lambda\Lambda'(\lambda)-\Lambda(\lambda)$ has
derivative $\lambda\Lambda''(\lambda)\ge0$, and its value at $\lambda=0$
is $0$. If $w$ vanishes on a set of positive mass, the
right limit may be larger than zero. Non-negativity of KL covers
the comparison with $t=0$ in either case.

(iv) $\pi_t(G)/\pi_t(B)=p^t\pi_0(G)/(q^t\pi_0(B))$.

(v) Let $\pi_0(y_0)=0.9$ with $w(y_0)=0.1$, and let one hundred further
outputs each have mass $0.001$ and $w=1$.
Then $H(\pi_0)\approx0.79$ nats and $H(\pi_1)\approx3.12$ nats.
The mass of $y_0$ is $0.9(0.1)^t/(0.1+0.9(0.1)^t)$.
At $t=3$ and $t=4$ the entropies are approximately $4.6151$ and
$4.6082$ nats, respectively. This later decrease establishes
non-monotonicity.

(vi) $\pi_t(E)=\E_{\pi_0}[\mathbf{1}_E\,w^t]/Z_t\le\pi_0(E)/Z_t$, and
$Z_t=\E_{\pi_0}[w^t]\ge(\E_{\pi_0}[w])^t=\alpha_0^t$ by Jensen's
inequality.
$\pi_t$ has density $w^t/Z_t$ with respect to $\pi_0$, which gives the
support statement.

The corollary follows by applying (iv) to the correct and incorrect
sets and using the strict monotonicity of the map from odds to probability.
\qed

\subsection{Proposition~\ref{prop:proxy}}

$|J(\pi)-\hat J(\pi)|\le\E_\pi[e]$.
Let $\bar\pi$ and $\bar\pi_0$ be the joint laws of $(x,y)$ under $\pi$
and $\pi_0$ with $x\sim P_\X$.
Since $0\le e\le e_{\max}$,
$\E_\pi[e]-\E_{\pi_0}[e]\le e_{\max}\,\mathrm{TV}(\bar\pi,\bar\pi_0)$,
and by Pinsker's inequality and the chain rule for KL,
$\mathrm{TV}(\bar\pi,\bar\pi_0)\le\sqrt{D(\pi\|\pi_0)/2}$.
Hence $J(\pi)\ge\hat J(\pi)-\varepsilon_0-e_{\max}d/\sqrt2$.
Combine with $J(\pi_0)\le\hat J(\pi_0)+\varepsilon_0$.

For the expansion along the tilt family, let $\lambda=1/\beta$.
For each $x$, $\KL(\pi_\lambda\|\pi_0)=\tfrac12\lambda^2\sigma_x^2+O(\lambda^3)$
and $\E_{\pi_\lambda}[\hat r]-\E_{\pi_0}[\hat r]=\lambda\sigma_x^2+O(\lambda^2)$
with $\sigma_x^2=\Var_{\pi_0}(\hat r\mid x)$.
Averaging over $x$ gives $d^2=\tfrac12\lambda^2\bar\sigma^2+O(\lambda^3)$
and a gain of $\lambda\bar\sigma^2+O(\lambda^2)=\sqrt2\,\bar\sigma d+O(d^2)$.
\qed

\subsection{Theorem~\ref{thm:kl}}

On $\mathcal{W}$ the objective in~\eqref{eq:loop} is strictly concave in
$\delta$, with first-order condition
$g_0+A\delta_t-(\beta F+H)\delta=0$; this is the stated iteration.

(i) If $\rho(M_\beta)<1$, then $I-M_\beta$ is invertible, the fixed
point is unique, and
$\delta_t-\delta^\star=M_\beta^{t}(\delta_0-\delta^\star)\to0$.
Since $\beta F+H-A=(\beta F+H)(I-M_\beta)$, the fixed point has the
stated form.
Conversely, suppose $\rho(M_\beta)\ge1$.
Two trajectories with the same $g_0$ differ by $M_\beta^{t}e_0$, and
$e_0$ can be chosen so that this does not tend to zero.
If both nevertheless converge, their limits are distinct fixed points,
so $1$ is an eigenvalue of $M_\beta$; then $g_0$ can be chosen with
$(\beta F+H)^{-1}g_0\notin\rng(I-M_\beta)$, for which no fixed point
exists and no trajectory converges.

(ii) With $H=0$, $M_\beta=\beta^{-1}F^{-1}A$ and
$\rho(M_\beta)=\rho(F^{-1}A)/\beta$. The asymptotic factor follows
from the spectral radius formula for matrix powers.

(iii) $\rho(M_\beta)\le\norm{(\beta F+H)^{-1}}_2\norm{A}_2
\le\norm{A}_2/(\beta\lmin(F)+\lmin(H))$.

(iv) $\delta^\star=(I-M_\beta)^{-1}(\beta F+H)^{-1}g_0$, and the Neumann
series bounds $\norm{(I-M_\beta)^{-1}}_2$ by $1/(1-\norm{M_\beta}_2)$.
\qed

\subsection{Proposition~\ref{prop:innerloop}}

By Assumption~\ref{ass:quadratic} the round objective depends on
$(\theta,\theta')$ only through the policies, hence only through
$(Z(\theta),Z(\theta'))$: $\mathcal{R}(\theta;\theta')=\tilde{\mathcal R}(Z(\theta);Z(\theta'))$.
The mixed derivative at $\theta=\theta'=\theta_0$ involves only first
derivatives of $Z$, so $A=S^\top BS$; the Fisher information is a
first-order quantity, so $F=S^\top GS$.
For~(i), $S$ has full row rank and $G\succ0$, so
$(S^\top GS)^{+}=S^{+}G^{-1}(S^{+})^{\top}$ and $SS^{+}=I_m$.
Then $F^{+}A=S^{+}G^{-1}(SS^{+})^{\top}BS=S^{+}G^{-1}BS$, whose non-zero
eigenvalues are those of $G^{-1}BSS^{+}=G^{-1}B$; Theorem~\ref{thm:kl}(ii)
gives the threshold.
For~(ii), replacing $D$ by $\tfrac12\norm{\delta}^2$ replaces $F$ by $I$ in
Theorem~\ref{thm:kl}, so the loop map is $A/\beta$.
At a fixed point of $z=f(z,\theta)$ with $I-\partial_zf$ invertible, the
implicit function theorem gives $S=(I-\partial_zf)^{-1}\partial_\theta f$,
and $\norm{(I-\partial_zf)^{-1}}_2\le1/(1-L)$, so
$\rho(A)\le\norm{A}_2\le\norm{B}_2\norm{S}_2^2$ gives the bound.
When $\partial_zf=LI$, $A=\partial_\theta f^\top B\,\partial_\theta f/(1-L)^2$,
and $\rho(X^\top BX)=\rho(BXX^\top)$.
The ancillary script checks the spectral identity for truncated
linear recurrences with $K=1,3,10$ and the fixed-point bound for
contractive linear maps. It also includes a counterexample to invariance
for a diagonal Fisher penalty.
\qed

\subsection{Propositions~\ref{prop:voi} and~\ref{prop:ceiling}}

\emph{Proposition~\ref{prop:voi}.}
(i) $\mathcal{V}(S)$ is maximised pointwise by retrieving exactly when
$\Delta(x)-\lambda>0$; the two differences follow by subtraction.
(ii) Under the log score with Bayes-optimal predictors,
$U_1(x)=-H(Y\mid C,X=x)$ and $U_0(x)=-H(Y\mid X=x)$.

\emph{Proposition~\ref{prop:ceiling}.}
Conditionally on $X$, $Y\to\theta_0\to\hat Y$ is a Markov chain, so by
the chain rule
$I(Y;\hat Y\mid X)\le I(Y;\theta_0,\hat Y\mid X)
=I(Y;\theta_0\mid X)+I(Y;\hat Y\mid\theta_0,X)=I(Y;\theta_0\mid X)$
\citep{cover2006elements}.
Equivalently $H(Y\mid\hat Y,X)\ge H(Y\mid\theta_0,X)$, and Fano's
inequality gives
$H(Y\mid\hat Y,X)\le\log2+\Pr[\hat Y\neq Y]\log|\Y|$.
With a store, replace $\theta_0$ by $(\theta_0,\mu)$.
\qed

\section{Extended Treatment of the Open Problems}
\label{app:oq}

\subsection{OQ1: Global Fixed-Point Structure}

\textbf{Statement.}
For the map
$T(\theta')=\argmax_\theta\{\mathcal{R}(\theta;\theta')-\beta D(\pi_\theta\|\pi_{\theta_0})\}$,
determine the number of fixed points and the basin that contains
$\theta_0$.

\textbf{Known.}
Theorem~\ref{thm:kl} gives a unique fixed point and linear convergence
in a neighbourhood of $\theta_0$ for $\beta>\beta^\star$.
\citet{perdomo2020performative} give a global result under strong
convexity, which does not hold here.

\textbf{Gap.}
Existence of fixed points can be obtained from Brouwer-type arguments on
compact policy classes; uniqueness cannot, and nothing excludes several
stable fixed points with different behaviour.

\textbf{Approach.}
Work in policy space, where the penalty is strongly convex in $\pi$ even
though it is not in $\theta$, and seek a contraction in a divergence on
policies.
For non-uniqueness, construct a signal with two separated modes and show
that the loop has a stable fixed point near each.

\subsection{OQ2: Optimising the Data Constructor}

\textbf{Statement.}
Minimise $\theta\mapsto\E_{z\sim\mu_\phi(\theta)}[\ell(z;\theta)]$ jointly
over model parameters and constructor parameters $\phi$ (thresholds,
sampling temperature, number of candidates).
In its general form $\phi$ also selects which interventions are applied
and in what order, as when an agent runs post-training
itself~\citep{rank2026posttrainbench}.

\textbf{Known.}
Influence functions~\citep{koh2017influence} and
LESS~\citep{xia2024less} give first-order sensitivities of the trained
model to the data for a single round.
Dataset distillation~\citep{zhao2021dataset} optimises a synthetic set
for a fixed target.

\textbf{Gap.}
Across rounds the outer objective changes with each inner solution, and
hard filters are not differentiable.

\textbf{Approach.}
Replace the hard acceptance rule by a smooth $w_\phi$; by
Proposition~\ref{prop:filter} the idealised policy is then an explicit
function of $\phi$ and $t$, which gives a tractable surrogate for the
outer gradient.

\subsection{OQ3: Trajectory-Level Alignment}

\textbf{Statement.}
Define alignment for the law of reasoning trajectories $z_{1:T}$ and
give conditions under which a criterion on the final output implies it.

\textbf{Known.}
Process reward models score individual steps~\citep{lightman2023prm}.
\citet{hubinger2019deceptive} describe how output-level behaviour can
mask different internal objectives.

\textbf{Gap.}
No definition of the set of trajectory-aligned policies exists that is
both checkable and closed under the interventions of
Table~\ref{tab:interventions}.

\textbf{Approach.}
Require the criterion on the continuation law after every prefix.
This is an intersection of prefix-indexed constraint sets; when each is
convex in the policy, alternating information projections converge to
the intersection~\citep{csiszar1975divergence}, with a step-level
verifier supplying each constraint.

\subsection{OQ4: Adversarial Stores}

\textbf{Statement.}
When an adversary controls part of the store, characterise the selector
and fusion map that maximise worst-case value.

\textbf{Known.}
Injected instructions in retrieved text can redirect a
model~\citep{perez2022ignore}.
Proposition~\ref{prop:voi} assumes a store chosen independently of the
system.

\textbf{Approach.}
Treat $\Delta(x)$ as chosen by the adversary within a budget on the fraction of corrupted passages.
The selector's problem becomes a
zero-sum game whose value bounds the loss from retrieval, and the
closed-book utility $U_0$ is the guaranteed fallback.

\subsection{OQ5: The Joint Performance Surface}

\textbf{Statement.}
Determine the sign and magnitude of
$\partial^2P/\partial c_i\partial c_j$ for each pair of coordinates of
$\cvec$.

\textbf{Known.}
The pre-training frontier~\citep{hoffmann2022training}; partial
substitution between pre-training and inference
compute~\citep{snell2024scaling,muennighoff2025s1}; saturation in
fine-tuning data~\citep{yuan2023scaling}.

\textbf{Approach.}
A fractional factorial design at one model family and two or three
scales, with performance measured at matched $C_{\mathrm{tot}}$ for
several volumes $Q$.

\subsection{OQ6: Beyond the Local and Infinite-Sample Regimes}

\textbf{Statement.}
Extend Theorem~\ref{thm:kl} to large displacements,
Proposition~\ref{prop:filter} to finite samples, and
Proposition~\ref{prop:horizon} beyond the kernel regime.

\textbf{Known.}
Global convergence of policy gradient holds for linear-quadratic
control~\citep{fazel2018global} and for tabular softmax
policies~\citep{mei2020global}; neither covers function approximation
with endogenous data.
Finite-sample tail loss is analysed for recursive generative training
\citep{shumailov2024collapse,bertrand2024stability}.
The kernel description often holds for prompt-based
fine-tuning~\citep{malladi2023kernel}, and forgetting is characterised
exactly in the linear model~\citep{evron2022catastrophic}.

\textbf{Approach.}
Use $D(\pi_t\|\pi_0)$ as a Lyapunov candidate for anchored loops, with
Proposition~\ref{prop:proxy} bounding the signal error as a function of
the same quantity; add a per-round variance term for sampling.
For composition, compare the measured order gap at checkpoints with
the closed form~\eqref{eq:horizon} computed from the empirical tangent
kernel, as P12 proposes for forgetting; the departure measures where the
kernel description ends.

\subsection{OQ7: Larger State Spaces}

\textbf{Statement.}
Extend the state to multimodal encoders, tools, memory, and
environments, and identify which results persist.

\textbf{Known.}
Preference optimisation and instruction tuning have been applied to
vision--language models~\citep{sun2023llava,dai2023instructblip}.

\textbf{Approach.}
Propositions~\ref{prop:noncommute} and~\ref{prop:proxy} and
Lemma~\ref{lem:tilt} do not depend on modality and carry over.
Theorem~\ref{thm:kl} carries over with $A$ enlarged to include the new
edges; the new cycles need their own analysis.

\section{Intervention Definitions}
\label{app:defns}

Each entry states what the intervention reads and writes and its
mechanism, at the level used in Table~\ref{tab:interventions}.

\begin{tcolorbox}[defnbox={1. Supervised / Instruction Fine-Tuning (SFT / IFT)}]
\small
\textbf{Reads} $\Da$; \textbf{writes} $\Th$. Minimises
$-\sum_t\log p_\theta(y_t\mid x,y_{<t})$ on fixed demonstrations.
Exogenous; a retraction when trained to convergence.\\
\textbf{Sources:} \citet{ouyang2022training}; \citet{wei2022finetuned}.
\end{tcolorbox}

\begin{tcolorbox}[defnbox={2. Reinforcement Learning from Human Feedback (RLHF)}]
\small
\textbf{Reads} $\Da,\Th$; \textbf{writes} $\Th$. A reward model is
fitted to human comparisons of policy samples; the policy maximises it
under a KL penalty to a reference, with optimum~\eqref{eq:tilt}.
Endogenous when comparisons are refreshed from the current policy.\\
\textbf{Sources:} \citet{ziegler2019fine}; \citet{stiennon2020learning};
\citet{ouyang2022training}.
\end{tcolorbox}

\begin{tcolorbox}[defnbox={3. Direct Preference Optimisation (DPO)}]
\small
\textbf{Reads} $\Da$; \textbf{writes} $\Th$. Fits the
tilt~\eqref{eq:tilt} directly from offline pairs:
$\mathcal{L}=-\log\sigma\bigl(\beta\log\tfrac{\pi_\theta(y_w\mid x)}{\pi_0(y_w\mid x)}
-\beta\log\tfrac{\pi_\theta(y_l\mid x)}{\pi_0(y_l\mid x)}\bigr)$.
No reward model and no sampling loop; anchored to $\pi_0$.\\
\textbf{Source:} \citet{rafailov2023direct}.
\end{tcolorbox}

\begin{tcolorbox}[defnbox={4. Kahneman--Tversky Optimisation (KTO)}]
\small
\textbf{Reads} $\Da$; \textbf{writes} $\Th$. Maximises a
prospect-theoretic utility of the log-ratio to the reference, from
unpaired desirable / undesirable labels. Anchored to $\pi_0$.\\
\textbf{Source:} \citet{ethayarajh2024kto}.
\end{tcolorbox}

\begin{tcolorbox}[defnbox={5. Simple Preference Optimisation (SimPO)}]
\small
\textbf{Reads} $\Da$; \textbf{writes} $\Th$. Uses length-normalised
log-likelihood as the implicit reward with a target margin between
preferred and dispreferred responses; no reference policy, hence no
anchor.\\
\textbf{Source:} \citet{meng2024simpo}.
\end{tcolorbox}

\begin{tcolorbox}[defnbox={6. Constitutional AI (CAI)}]
\small
\textbf{Reads} $\Th$; \textbf{writes} $\Da$, then $\Th$. The model
critiques and revises its own responses against written principles and
is fine-tuned on the revisions; a second phase trains on preferences
that the model itself generates from the principles. Endogenous;
Cycle~1.\\
\textbf{Source:} \citet{bai2022constitutional}.
\end{tcolorbox}

\begin{tcolorbox}[defnbox={7. Low-Rank Adaptation (LoRA)}]
\small
\textbf{Parametrisation of} $\Th$. Freezes $W\in\R^{m\times n}$ and
trains $\Delta W=BA$ with $B\in\R^{m\times r}$, $A\in\R^{r\times n}$,
$r\ll\min(m,n)$: $r(m+n)$ parameters per adapted matrix. Combines with
any objective.\\
\textbf{Source:} \citet{hu2022lora}.
\end{tcolorbox}

\begin{tcolorbox}[defnbox={8. Prefix Tuning}]
\small
\textbf{Parametrisation of} $\Th$. Freezes all weights and trains $L$
prefix vectors that enter the attention of every layer as additional
keys and values. Interacts with LoRA through attention scores
(Example~\ref{ex:lora-prefix}).\\
\textbf{Source:} \citet{li2021prefix}.
\end{tcolorbox}

\begin{tcolorbox}[defnbox={9. Prompt Tuning}]
\small
\textbf{Parametrisation of} $\Th$. Trains soft embeddings prepended to
the input only. Approaches full fine-tuning as the base model
grows.\\
\textbf{Source:} \citet{lester2021power}.
\end{tcolorbox}

\begin{tcolorbox}[defnbox={10. Rejection-Sampling Fine-Tuning (RFT)}]
\small
\textbf{Reads} $\Th$; \textbf{writes} $\Da$. Samples several reasoning
paths per problem from a fine-tuned model, keeps the correct and
distinct ones, and fine-tunes on the enlarged set. Endogenous; Cycle~1
when repeated (Proposition~\ref{prop:filter}).\\
\textbf{Source:} \citet{yuan2023scaling}.
\end{tcolorbox}

\begin{tcolorbox}[defnbox={11. Self-Play Fine-Tuning (SPIN)}]
\small
\textbf{Reads} $\Th$; \textbf{writes} $\Da$, then $\Th$. The previous
iterate generates responses to the prompts of a fixed human dataset;
the new iterate is trained to prefer the human response to the
generated one. Endogenous; Cycle~1, with restoring feedback.\\
\textbf{Source:} \citet{chen2024self}.
\end{tcolorbox}

\begin{tcolorbox}[defnbox={12. Self-Taught Reasoner (STaR)}]
\small
\textbf{Reads} $\Th$; \textbf{writes} $\Da$. The model generates
rationales; those whose final answer matches the label are kept, and
the base model is fine-tuned on them; the loop repeats with the new
model as generator. Endogenous; Cycle~1.\\
\textbf{Source:} \citet{zelikman2022star}.
\end{tcolorbox}

\begin{tcolorbox}[defnbox={13. Representation Engineering (RepE)}]
\small
\textbf{Reads} $\Th,\Da$; \textbf{writes} $\Ac$. Extracts directions in
hidden-state space from contrasting prompts and adds a scaled direction
to activations at inference. Weights unchanged.\\
\textbf{Sources:} \citet{turner2023activation}; \citet{zou2023repeng}.
\end{tcolorbox}

\begin{tcolorbox}[defnbox={14. Retrieval-Augmented Generation (RAG)}]
\small
\textbf{Reads} $\Da$ (store); \textbf{writes} $\In$. Selector constant;
retriever returns passages for the query; generation conditions on
them. Raises the ceiling of Proposition~\ref{prop:ceiling}.\\
\textbf{Source:} \citet{lewis2020retrieval}.
\end{tcolorbox}

\begin{tcolorbox}[defnbox={15. Selective Retrieval: FLARE and Self-RAG}]
\small
\textbf{Reads} $\Th,\Da$; \textbf{writes} $\In$ (Self-RAG also $\Th$).
FLARE retrieves when upcoming-token confidence is low. Self-RAG trains
the generator to emit tokens that request retrieval and grade
passages. Both change $S$ (Proposition~\ref{prop:voi}).\\
\textbf{Sources:} \citet{jiang2023flare}; \citet{asai2024selfrag}.
\end{tcolorbox}

\begin{tcolorbox}[defnbox={16. Verifier-Guided Search (PRM + chain of thought)}]
\small
\textbf{Reads} $\Th,\Da$; \textbf{writes} $\In$. The model produces
step-by-step solutions; a process reward model scores steps and ranks
or prunes candidate trajectories. Closed-book, hence subject to
Proposition~\ref{prop:ceiling}.\\
\textbf{Sources:} \citet{wei2022chain}; \citet{lightman2023prm};
\citet{snell2024scaling}.
\end{tcolorbox}

\begin{tcolorbox}[defnbox={17. Reinforcement Learning with Verifiable Rewards (RLVR)}]
\small
\textbf{Reads} $\Th$ and a checker; \textbf{writes} $\Da$, then $\Th$.
The policy's samples are scored by an automatic correctness check and
the policy is updated by policy gradient, typically group relative
policy optimisation. Endogenous; Cycle~1; a tilt in the idealisation of
Proposition~\ref{prop:filter}.\\
\textbf{Sources:} \citet{shao2024deepseekmath};
\citet{guo2025deepseek}.
\end{tcolorbox}

\begin{tcolorbox}[defnbox={18. Reasoning Distillation}]
\small
\textbf{Reads} teacher $\Th,\In$; \textbf{writes} $\Da$, then student
$\Th$. Reasoning traces of a stronger or RL-trained model become
supervised data for another model. Exogenous for the student; reads
information outside the student's parameters.\\
\textbf{Source:} \citet{guo2025deepseek}.
\end{tcolorbox}

\begin{tcolorbox}[defnbox={19. Test-Time Reinforcement Learning (TTRL)}]
\small
\textbf{Reads} $\In,\Th$; \textbf{writes} $\Th$. On unlabelled test
prompts, the majority answer among the model's samples serves as the
reward for RL. Endogenous; Cycle~4; closed-book.\\
\textbf{Source:} \citet{zuo2025ttrl}.
\end{tcolorbox}

\begin{tcolorbox}[defnbox={20. Self-Adapting Models (SEAL)}]
\small
\textbf{Reads} $\Th,\In$; \textbf{writes} $\Da$, then $\Th$. The model
generates self-edits (fine-tuning data and update directives) that are applied as persistent weight updates; the generation of self-edits
is trained by RL on the updated model's downstream performance.
Endogenous; Cycles~1 and~4; a learned data constructor.\\
\textbf{Source:} \citet{zweiger2025seal}.
\end{tcolorbox}

\begin{tcolorbox}[defnbox={21. Retrofitted Recurrence}]
\small
\textbf{Reads} $\Da$ and pretrained $\Th$; \textbf{writes} $\Th$ and the
loop budget in $\In$. A block of a pretrained model is looped, feeding
its output back as its input, and the model is trained with a curriculum
of recurrence counts. Exogenous; no cycle.\\
\textbf{Source:} \citet{mcleish2025retrofitted}.
\end{tcolorbox}

\begin{tcolorbox}[defnbox={22. Scaffold Self-Modification (Darwin G\"odel Machine)}]
\small
\textbf{Reads} $\Th,\In$; \textbf{writes} $\In$. With the foundation
model frozen, agents sampled from an archive modify their own code (tools and workflows), and each modification is kept or discarded on
empirical benchmark evidence. Self-loop on $\In$.\\
\textbf{Source:} \citet{zhang2025darwin}.
\end{tcolorbox}

\section{Summary of Formal Results}
\label{app:claims}

Table~\ref{tab:claims} lists each formal result in one line, with its
regime and its closest precedent.
Where the precedent covers the whole result, the result is stated here
for use in a common framework and not as new.

\begin{table*}[tp]
\centering
\caption{Formal results, their regimes, and their closest precedents.}
\label{tab:claims}
\scriptsize
\renewcommand{\arraystretch}{1.15}
\begin{tabularx}{\textwidth}{@{}>{\raggedright\arraybackslash}p{1.5cm}>{\raggedright\arraybackslash}X>{\raggedright\arraybackslash}p{2.9cm}>{\raggedright\arraybackslash}p{4.3cm}@{}}
\toprule
\textbf{Result} & \textbf{Claim} & \textbf{Regime} & \textbf{Closest precedent; what is added}\\
\midrule
Prop.~\ref{prop:kernelproj} & converged training is a projection in the tangent-kernel geometry; first-order LoRA is a preconditioned case; early stopping is not a retraction & kernel regime & kernel description of fine-tuning~\citep{jacot2018ntk,malladi2023kernel}; the projection interpretation and the LoRA case \\
Lemma~\ref{lem:tilt} & the KL-regularised optimum is an exponential tilt of the reference & exact optimum & standard, as in the derivation of DPO~\citep{rafailov2023direct} \\
Prop.~\ref{prop:iproj} & anchored preference optimisation is an information projection, with the Pythagorean identity & fixed reward and reference & \citet{csiszar1975divergence}; its interpretation for RLHF and DPO \\
Cor.~\ref{cor:erosion} & $k$ re-anchored rounds at $\beta$ equal one round at $\beta/k$ & exact rounds & direction observed in iterated RLHF~\citep{wolf2025iterated}; the equivalence \\
Cor.~\ref{cor:amplification} & a tilt raises the probability of any output by at most a bounded factor & per prompt & none known \\
Prop.~\ref{prop:movingtarget} & an intervention stops being idempotent only when its target depends on what it writes; a cycle is necessary, not sufficient & general & none known \\
Prop.~\ref{prop:noncommute} & the order gap is $st$ times the Lie bracket of the two training fields & short stages & \citet{rukhovich2025commute,sweeney2026geometry}; the preconditioner for adapters and the logit-space form \\
Cor.~\ref{cor:order} & the sign of one inner product selects the better order & short stages & \citet{sweeney2026geometry} \\
Prop.~\ref{prop:horizon} & the gap at every horizon, its long-run limit as a commutator of projections, and the forgetting residual & kernel regime & forgetting in linear regression~\citep{evron2022catastrophic}; identification with tangent features of post-training data, and the adapter case \\
Cor.~\ref{cor:alternate} & alternation converges to joint training at rate $c^{2k-1}$ & kernel regime & \citet{vonneumann1950functional,kayalar1988error,evron2022catastrophic} \\
Prop.~\ref{prop:filter} & $t$ rounds of filtering are a tilt at $\beta=1/t$; acceptance and divergence are monotone, entropy is not & per prompt; exact imitation & sharpening~\citep{huang2025sharpening}; curated retraining~\citep{ferbach2024curated}; the exact iterate and the entropy counterexample \\
Cor.~\ref{cor:verifier} & self-training improves the model exactly when the verifier's likelihood ratio exceeds one & per prompt & generation--verification gap~\citep{song2025mind}; the likelihood-ratio form \\
Prop.~\ref{prop:proxy} & the true gain is at least the proxy gain minus a penalty linear in $\sqrt{\KL}$ & bounded reward & empirical forms of \citet{gao2022scaling}; the bound \\
Thm~\ref{thm:kl} & an anchored loop converges if and only if $\beta>\rho(F^{+}A)$ when $H=0$, with a small-gain sufficient condition otherwise & local quadratic & small-gain theorem~\citep{khalil2002nonlinear}; performative stability~\citep{perdomo2020performative}; policy-space analyses~\citep{chen2026sampling,fu2026selfrewarding}; the Fisher-anchored threshold \\
Prop.~\ref{prop:innerloop} & the KL threshold is invariant to inner computation; a parameter-space threshold is not & KL anchor; contractive inner map & reparametrisation invariance of Fisher geometry~\citep{amari1998natural}; its application to looped depth \\
Prop.~\ref{prop:voi} & optimal selective retrieval is a threshold rule with value $\E[(\lambda-\Delta)_+]$ & Bayes-optimal fusion for part~(ii) & value of information~\citep{howard1966information} \\
Prop.~\ref{prop:ceiling} & closed-book test-time compute cannot exceed the information in the weights & closed-book & data-processing inequality~\citep{cover2006elements} \\
\bottomrule
\end{tabularx}
\end{table*}

\section{Glossary}
\label{app:glossary}

\paragraph{Anchor.}
The fixed reference policy $\pi_0$ (the reference model) against which
a KL penalty is measured. An \emph{anchored} procedure keeps it fixed across rounds; a
\emph{re-anchored} one resets it to the latest iterate
(Corollary~\ref{cor:erosion}, Remark~\ref{rem:reanchor}).

\paragraph{Behaviour map ($B$).}
The map from a system state to its deployed policy
(Definition~\ref{def:state}).

\paragraph{Bounded amplification.}
The property that a tilt or filter raises the probability of any output
by at most a fixed factor (Corollary~\ref{cor:amplification},
Proposition~\ref{prop:filter}(vi)).

\paragraph{Closed-book procedure.}
An inference or adaptation procedure whose output is a function of the
parameters and the test prompts only (Proposition~\ref{prop:ceiling},
Remark~\ref{rem:closedbook}).

\paragraph{Composition.}
The first component of the theory: what an intervention does as a map,
and what chaining two does (Section~\ref{sec:projection}).

\paragraph{Compute-interaction vector ($\cvec$).}
Three one-time and two per-query compute coordinates,
Eq.~\eqref{eq:cvec}; total cost is Eq.~\eqref{eq:ctot}.

\paragraph{Coupled operator graph ($\gm$).}
The read/write dependency graph of a set of interventions
(Definition~\ref{def:graph}); the \emph{coupled graph} of the title.

\paragraph{Endogenous data.}
Training data whose distribution depends on the current parameters;
Eq.~\eqref{eq:endogenous}.

\paragraph{Exponential tilt.}
The policy $\pi_0e^{r/\beta}/Z$, which is the optimum of
KL-regularised reward maximisation (Lemma~\ref{lem:tilt}).

\paragraph{Feedback Jacobian ($A$).}
The mixed derivative
$\partial^2\mathcal{R}/\partial\theta\,\partial\theta'$ of the round
objective; zero for exogenous data (Assumption~\ref{ass:quadratic}).

\paragraph{Fisher information ($F$).}
$\E_{x\sim P_\X,\,y\sim\pi_\theta}[\nabla_\theta\log\pi_\theta(y\mid x)
\nabla_\theta\log\pi_\theta(y\mid x)^\top]$; the Hessian of
$D(\pi_\theta\|\pi_{\theta_0})$ at $\theta_0$.

\paragraph{Friedrichs angle.}
The angle between two subspaces after their intersection is removed; it
sets the rate at which alternating projections converge
(Corollary~\ref{cor:alternate}).

\paragraph{Goodhart effect.}
Divergence between a proxy and the quantity it stands for under
optimisation of the proxy~\citep{goodhart1984}; bounded in open loop by
Proposition~\ref{prop:proxy}.

\paragraph{Identifiable subspace ($\mathcal{W}$).}
$\rng(F)$: the parameter directions that change the policy to first
order.

\paragraph{Inference (component).}
The third component: interventions that write the inference
configuration, leave the weights fixed, and are paid per query
(Sections~\ref{sec:augmentation}--\ref{sec:compute}).

\paragraph{Information projection.}
The minimiser of $\KL(\cdot\|\pi_0)$ over a set of distributions; for a
level set of expected reward it is the exponential tilt
(Proposition~\ref{prop:iproj}).

\paragraph{Intervention.}
A map on system states with a read set and a write set
(Definition~\ref{def:intervention}).

\paragraph{Kernel regime.}
Training in which the network equals its first-order expansion in the
parameters and the loss is squared (Assumption~\ref{ass:kernel}).

\paragraph{Lie bracket.}
$[V_a,V_b]=DV_bV_a-DV_aV_b$; the leading coefficient of the order gap
(Proposition~\ref{prop:noncommute}).

\paragraph{Loop gain.}
The spectral radius of the linearised loop map; for an anchored loop,
$\rho(M_\beta)$ (Theorem~\ref{thm:kl}).

\paragraph{Moving target.}
A target set that depends on a component the intervention writes; the
only way an intervention of projection form fails to be a retraction
(Proposition~\ref{prop:movingtarget}).

\paragraph{Projection.}
An intervention whose output is the unique nearest point, in a stated
divergence, of a fixed target set to the component it anchors to
(Definition~\ref{def:projection}, Table~\ref{tab:projection}).

\paragraph{Retraction.}
An idempotent intervention, $T\circ T=T$
(Definition~\ref{def:projection}). Every projection is one; the converse
fails.

\paragraph{Self-loop.}
An edge $v\to v$ of $\gm$: an intervention that constructs its update of
$v$ from the current value of $v$, as re-anchoring and scaffold
self-modification do (Definition~\ref{def:graph}).

\paragraph{Self-training.}
The second component: any intervention whose training data has a
distribution that depends on the current model (Section~\ref{sec:data});
broader than retraining on pseudo-labels.

\paragraph{Stable point.}
A fixed point of repeated risk minimisation~\eqref{eq:endogenous}.

\paragraph{System state ($s$).}
The tuple $(\theta,\mu,a,\kappa)$ of parameters, data, activation
interventions, and inference configuration
(Definition~\ref{def:state}).

\paragraph{Value of retrieval ($\Delta$).}
Expected utility with retrieval minus expected utility without, at a
given prompt (Proposition~\ref{prop:voi}).

\end{document}